\documentclass{article}

\makeatletter
\def\input@path{{template/}}
\makeatother

\usepackage{microtype}
\usepackage{graphicx}
\usepackage{subcaption}
\usepackage{booktabs}
\usepackage{multirow}
\usepackage{placeins,flafter}

\usepackage{xurl}
\usepackage{hyperref}

\usepackage[preprint]{icml2027}

\ifdefined\ispreprint
  \makeatletter
  \renewcommand{\printAffiliationsAndNotice}[1]{\global\icml@noticeprintedtrue%
    \stepcounter{@affiliationcounter}%
    {\let\thefootnote\relax\footnotetext{\hspace*{-\footnotesep}\ificmlshowauthors #1\fi%
        \forloop{@affilnum}{1}{\value{@affilnum} < \value{@affiliationcounter}}{
          \textsuperscript{\arabic{@affilnum}}\ifcsname @affilname\the@affilnum\endcsname%
            \csname @affilname\the@affilnum\endcsname%
          \else
            {\bf AUTHORERR: Missing \textbackslash{}icmlaffiliation.}
          \fi
        }.%
        \ \\
        \Notice@String
      }
    }
  }
  \makeatother
\fi

\usepackage{amsmath}
\usepackage{amssymb}
\usepackage{mathtools}
\usepackage{amsthm}

\newcommand{\doi}[1]{\href{https://doi.org/#1}{doi:#1}}

\newcommand{\meanstd}[2]{\mbox{#1\,{\scriptsize $\pm$\,#2}}}
\newcommand{\meanstdstacked}[2]{%
  \shortstack{#1\\[-1pt]{\tiny $\pm$\,#2}}%
}
\newcommand{\tablebest}[1]{\textbf{#1}}
\newcommand{\tablesecond}[1]{\underline{#1}}

\newcommand{\tablebody}{%
  \centering
  \small
  \setlength{\tabcolsep}{5pt}%
  \renewcommand{\arraystretch}{1.08}%
}

\newcommand{\fulltablebody}{%
  \centering
  \fontsize{8.5}{10}\selectfont
  \setlength{\tabcolsep}{1.5pt}%
  \renewcommand{\arraystretch}{1.04}%
  \renewcommand{\meanstdstacked}[2]{%
    \shortstack{##1\\[-1pt]{\fontsize{6.5}{7}\selectfont $\pm$\,##2}}}%
}

\theoremstyle{plain}

\newtheorem{proposition}{Proposition}

\icmltitlerunning{Equivalent Geometry Does Not Imply Equivalent Distillation Targets}

\begin{document}

\twocolumn[
  \icmltitle{Equivalent Geometry Does Not Imply Equivalent Distillation Targets}

  \icmlsetsymbol{equal}{*}

  \begin{icmlauthorlist}
    \icmlauthor{Dung Nguyen Quang}{equal,hust}
    \icmlauthor{An Nguyen Phu}{equal,hust,viettel}
    \icmlauthor{Duong Do Tung}{equal,fpt}
    \\
    \icmlauthor{Hung Ho Xuan}{viettel}
    \icmlauthor{Ha Luu Manh}{viettel}
    \icmlauthor{Toan Nguyen Manh}{fpt}
  \end{icmlauthorlist}

  \icmlaffiliation{hust}{Hanoi University of Science and Technology, Hanoi, Vietnam}
  \icmlaffiliation{viettel}{Viettel Group, Hanoi, Vietnam}
  \icmlaffiliation{fpt}{Swinburne Vietnam, FPT University, Hanoi, Vietnam}

  \icmlkeywords{Knowledge Distillation, Sentence Embeddings, Representation Learning, Orthogonal Procrustes, ICML}

  \vskip 0.3in
]

\printAffiliationsAndNotice{\icmlEqualContribution}

\begin{abstract}
Two distillation targets can preserve identical relational geometry yet train the same student to markedly different outcomes. We trace this discrepancy to two distinct decisions in cross-dimensional embedding distillation: \emph{representation reduction} determines what teacher information survives at the student's width, whereas \emph{coordinate resolution} selects which orthogonal rotation of that reduced target supervises the student. Existing objectives leave coordinate resolution unresolved: relational losses are rotation-invariant by design, while learned projectors fail to recover an effective frame during training and can absorb supervision instead of moving the student toward the teacher. Using \textbf{ORBIT-KD} to resolve the frame in closed form via one corpus-level orthogonal Procrustes rotation with no extra parameters, we show that merely rotating one PCA target---without changing any pairwise similarity---improves a 22M student's nine-task average by $2.25$ points, whereas a closer least-squares target distorts teacher geometry and falls $4.43$ points behind. Extensive experiments show that this coordinate-resolved supervision outperforms the strongest baseline in every setting by up to $1.60$ points while training $1.7$--$3.2\times$ faster end to end than the leading projector-based baseline.\ifdefined\ispreprint\ Code can be found \href{https://github.com/Savoxism/ORBIT-KD-Code}{here}.\fi
\end{abstract}

\section{Introduction}
\label{sec:introduction}

Knowledge distillation transfers the behavior of a strong teacher to a compact student. For text embedding models, the distilled vector is the deployed output itself, used directly for retrieval and semantic matching \citep{li2025ese,truong2025emo,talas,leaf}. Usually, the teacher is wider than the student, so a method that supervises this output directly must first bring the teacher down to the student's width, for example with PCA.

\begin{figure*}[t]
    \centering
    \includegraphics[width=0.77\linewidth]{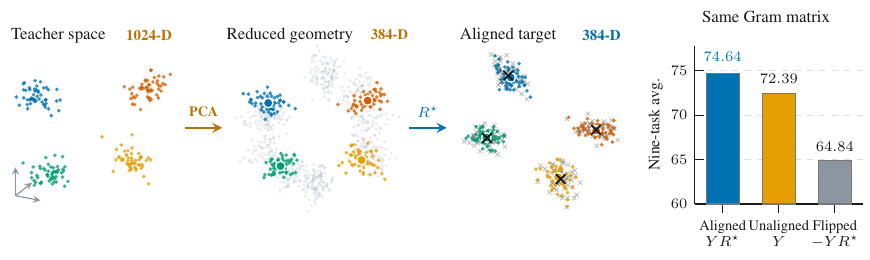}
    \caption{Three targets with identical pairwise geometry train three different students. \textbf{Left to right:} teacher embeddings ($d_T=1024$) are reduced to the student's width ($d_S=384$; PCA keeps $92.8\%$ of the teacher energy), and the reduced target is rotated to align with the student embeddings (crosses). A rotation leaves every pairwise similarity, and hence the Gram matrix, unchanged. \textbf{Right:} nine-task average of the student trained on three rotations of the same target: aligned, as returned by PCA (unaligned), and flipped (details in Appendices~\ref{sec:appendix-reference-controls} and~\ref{sec:appendix-mechanism}).}
    \label{fig:two-decisions}
\end{figure*}

Reduction, however, does not fix the target completely: it decides which teacher information survives, but not the coordinates, or frame, in which the student receives it. The basis returned by PCA is only one option, since any rotation of the reduced embeddings preserves every pairwise similarity, distance, and retained variance; hence, all rotations are equally faithful copies of the teacher geometry. Yet the student is trained toward concrete vectors, and these differ from one rotation to the next. Figure~\ref{fig:two-decisions} shows the effect: three rotations of the same reduced target, with identical Gram matrices, train students that differ by $2.25$ points of nine-task average, and by almost $10$ points for the worst rotation.

Existing objectives do not make this choice for the student. Relational losses compare similarities or distances \citep{park2019rkd,tian2020crd,truong2025emo}, so they are invariant to the rotation by design. This invariance is intended, but it costs supervision: the unaligned PCA target trains a student to $69.29$, below the $71.44$ of RKD, whereas the same target rotated into the student's frame, with an identical Gram matrix, reaches $74.25$, above the $73.20$ of TALAS (Tables~\ref{tab:main-results} and~\ref{tab:component-ablation-full}). Learned projectors \citep{zhang2024dskd,talas} could, in principle, learn the student's frame themselves, but in practice they do not: starting the same projectors at the right frame raises them by $3.8$--$11.1$ points (Table~\ref{tab:learned-projectors}). A projector can even absorb the supervision itself, moving the target toward the student instead of the student toward the teacher.

We therefore separate two decisions: \emph{representation reduction} decides which teacher information survives at the student's width, and \emph{coordinate resolution} decides which rotation of the reduced target the student is trained toward. To operationalize this distinction, we introduce \emph{Orthogonal Resolution of Basis-Indeterminate Targets for Knowledge Distillation} (ORBIT-KD), which reduces cached teacher embeddings with PCA, aligns them to the pretrained student with one corpus-level orthogonal Procrustes rotation refreshed between epochs, and trains the student's own output directly with a cosine endpoint loss and an $H_0$ connectivity loss. We use the Procrustes rotation because it attains the lowest initial endpoint loss among all rotations, removes dependence on the arbitrary PCA basis, and preserves every pairwise similarity of the reduced teacher.

ORBIT-KD outperforms the strongest baseline in all six teacher--student--corpus settings, by up to $1.60$ points, while achieving a $1.7$--$3.2\times$ end-to-end training speedup over TALAS. Our contributions are:
\begin{enumerate}
    \item \textbf{Identifying coordinate resolution as a separate design axis.} We demonstrate that geometry-equivalent reduced targets train substantially different students, and show why existing objectives leave this frame unresolved: relational losses are invariant to it by design, while learned projectors fail to recover it and can absorb supervision instead.

    \item \textbf{Closed-form coordinate resolution.} We instantiate coordinate resolution in closed form via PCA reduction and one corpus-level orthogonal Procrustes rotation conditioned on the student, enabling direct supervision of the deployed embedding with no extra parameters.

    \item \textbf{Controlled analysis and broad evaluation.} Across six model--data settings, teachers above 7B parameters, a task-independent Wikipedia corpus, and zero-shot retrieval, ORBIT-KD delivers consistent gains while training faster end to end; controlled ablations confirm that resolving the frame---not proximity to the student---drives the improvement.
\end{enumerate}

\section{Related Work}
\label{sec:related-work}

\paragraph{Cross-Dimensional Embedding Distillation.} Representation distillation commonly uses bottlenecks or learned projections to connect teacher and student features of different architectures and widths \citep{sun2020mobilebert,hpd,zhang2024dskd}. Sentence-embedding methods have transferred direct embedding targets, contrastive signals, intra-model relations, and teacher-compatible representations \citep{reimers2020multilingual,xu2023distillcse,truong2025emo,talas,leaf}. A related line learns representations that support multiple output dimensions for resource-adaptive deployment \citep{kusupati2022mrl,li2025ese}. These approaches address complementary aspects of representation compression. A learned projector could, in principle, absorb the rotation between teacher and student coordinates, but in practice it does not recover the student's frame during training (Table~\ref{tab:learned-projectors}). ORBIT-KD instead resolves this frame in closed form and uses no projector.

\paragraph{Relational and Contrastive Distillation.} A different strategy avoids coordinate-wise matching by transferring attention relations, pairwise similarities, contrastive structure, or global topology \citep{wang2020minilm,wang2021minilmv2,tian2020crd,xu2023distillcse,truong2025emo,topkd2024}. Objectives built from these relational quantities can preserve geometry across heterogeneous spaces without fixing coordinate-wise correspondence. However, when supervision depends only on pairwise inner products, distances, or a Gram matrix, it is invariant to a shared orthogonal transformation and therefore cannot tell apart two rotated copies of the same representation. Relational supervision and coordinate resolution thus serve complementary roles: the former specifies the structure to preserve, while the latter chooses the concrete target vectors that supervise the student.

\paragraph{Representation Equivalence and Coordinate Alignment.} Representation equivalence motivates CKA and shape metrics \citep{kornblith2019cka,williams2021shape}, studies of geometric convergence across models \citep{huh2024platonic}, and orthogonal alignment of independently trained embedding spaces \citep{smith2017offline}. Orthogonality has also been imposed on learned maps, as a soft penalty on the feature transform of PointNet \citep{qi2017pointnet} and, in distillation, as an exact constraint on the projector of V$k$D \citep{vkd2024}. \citet{bhattarai2025knowledge} minimize the Procrustes distance between teacher and student features, and EdgePoint2 \citep{yao2025edgepoint2} distils compact local descriptors with an orthogonal Procrustes loss after low-rank reduction of the teacher. In both, Procrustes is a loss minimized over rotations, so the student is never committed to a frame. ORBIT-KD instead uses Procrustes to choose that frame: one rotation, matched to the pretrained student and shared by the whole corpus, defines the target the student is trained toward.
\section{Why Equivalent Targets Differ}
\label{sec:formulation}

Figure~\ref{fig:two-decisions} shows that rotated copies of one reduced target, with identical pairwise geometry, train different students. To understand why, we analyze how the coordinates of the target enter the student's training objective, in three steps. We first show that reduction and existing objectives leave these coordinates unresolved (Section~\ref{sec:two-decisions}). We then analyze the endpoint loss and its gradient, which show that the coordinates matter once the student is supervised directly (Section~\ref{sec:coordinates-as-targets}). Finally, we derive a student-conditioned rotation that minimizes endpoint mismatch while preserving the retained teacher geometry (Section~\ref{sec:resolution-requirements}).

\subsection{The Coordinates Are Left Unresolved}
\label{sec:two-decisions}
\label{sec:coordinate-identifiability}

Let $T\in\mathbb{R}^{N\times d_T}$ and $Z\in\mathbb{R}^{N\times d_S}$ be the teacher and student embeddings of the same $N$ examples, with row-normalized $Z$. Throughout this analysis, $Z$ is the student at one point in training, such as the pretrained student, and both $T$ and $Z$ are held fixed. Because the teacher is wider than the student, a direct target must first be brought to width $d_S$ by a reduction operator $\rho$, such as PCA:
\begin{equation}
    Y=\operatorname{norm}_{\mathrm{row}}\!\left(\rho(T)\right)
    \in\mathbb{R}^{N\times d_S}.
    \label{eq:reduced-representation}
\end{equation}
This step decides which teacher information survives, but not the coordinates, or frame, in which it is expressed. Rotating $Y$ by any orthogonal matrix $R$ gives another target with exactly the same Gram matrix,
\begin{equation}
    [Y]=\{YR:R\in O(d_S)\},\qquad (YR)(YR)^\top=YY^\top.
    \label{eq:target-orbit}
\end{equation}
We call $[Y]$ the \emph{orthogonal orbit} of $Y$. All its members share the same pairwise inner products, cosine similarities, and Euclidean distances. With PCA, this freedom is concrete. Any orthonormal basis of the retained subspace is an equally valid output, so the basis that PCA happens to return is just one arbitrary rotation (Appendix~\ref{sec:proof-basis-nonuniqueness}). Reduction therefore fixes the geometry of the target, but not which rotation the student is trained toward. Choosing this rotation is the second decision, \emph{coordinate resolution}.

Two families of existing objectives transfer teacher knowledge across widths without choosing a rotation explicitly. Relational losses compare a statistic $\mathcal S$ of the two embedding sets, such as their Gram matrices, pairwise cosines, or distances \citep{park2019rkd}:
\begin{equation}
    \begin{aligned}
    \mathcal L_{\mathrm{rel}}(Y,Z)
    &=\Phi\!\left(\mathcal S(Y),\mathcal S(Z)\right),\\
    \mathcal S(YR)&=\mathcal S(Y)\quad \text{for all } R\in O(d_S).
    \end{aligned}
    \label{eq:relational-objective}
\end{equation}
Learned projectors instead map one embedding space into the other \citep{talas}. For a student-to-teacher linear projector $W\in\mathbb R^{d_S\times d_T}$, let $\mathcal J(Z,W)$ be any objective in which the student embedding enters only through its projection $ZW$ and through statistics that rotations leave unchanged, such as its Gram matrix. Both leave the choice open, for different reasons.
\begin{proposition}[Relational invariance and projector reparameterization]
\label{prop:relational-invariance}
For all $R,Q\in O(d_S)$:

\textup{(a)} relational losses cannot distinguish rotations of $Y$, since $\mathcal L_{\mathrm{rel}}(YR,Z)=\mathcal L_{\mathrm{rel}}(Y,Z)$;

\textup{(b)} a learned projector can absorb any rotation of the student, since $\mathcal J(ZQ,Q^\top W)=\mathcal J(Z,W)$.
\end{proposition}
Both parts follow from the orthogonal invariance of inner products (Appendix~\ref{sec:proof-relational-invariance}). By part~(a), relational supervision constrains the geometry of $[Y]$ but cannot prefer one rotation over another. This invariance is intended, because relational losses aim to transfer structure, not coordinates. Relational supervision thus specifies the structure, and coordinate resolution chooses the target vectors.

By part~(b), a projector objective does not fix the coordinates either, and in practice this freedom is costly. A learned projector can reach a very low endpoint loss yet give a poor student, because it moves the target toward the student instead of the student toward the teacher, whereas starting it at the Procrustes rotation of Section~\ref{sec:resolution-requirements}, which supplies the coordinates, improves it substantially. These results show that the deficit is not explained simply by failure to optimize the endpoint objective; the unresolved coordinate frame is a major contributor. The evidence can be found in Section~\ref{sec:understanding-coordinate-resolution}.

\subsection{The Coordinates Matter for Direct Supervision}
\label{sec:coordinates-as-targets}

Unlike relational losses and learned projectors, direct supervision trains the student's embedding toward one concrete rotated target $YR$, so it cannot leave the choice open. For row-normalized $Y$ and $Z$, the mean cosine endpoint loss of a rotation $R$ is
\begin{equation}
    \mathcal L_Z(R)=1-\frac{1}{N}\operatorname{tr}\!\left(R^\top Y^\top Z\right),
    \qquad C=Y^\top Z.
    \label{eq:orientation-loss}
\end{equation}
Let $R^\star$ be the rotation that minimizes $\mathcal L_Z$, given in closed form by orthogonal Procrustes and unique when $C$ is nonsingular, so that $C=R^\star H$ with $H=(C^\top C)^{1/2}\succeq0$; let $\|\cdot\|_*$ denote the nuclear norm, i.e., the sum of singular values. Two questions follow: how much initial endpoint loss the best rotation recovers relative to the basis that the reducer returns, $R=I$, and whether that best rotation could be chosen from the teacher alone.

\begin{proposition}[Endpoint gain]
\label{thm:endpoint-supervision}
Let $Y$ and $Z$ be row-normalized. Moving the returned (unaligned) target $Y$ to the best rotation lowers the initial endpoint loss by
\begin{equation}
    \begin{aligned}
    \Delta_{\mathrm{init}}(Y,Z)
    &:=\mathcal L_Z(I)-\min_{R\in O(d_S)}\mathcal L_Z(R)\\
    &=\frac{\|C\|_*-\operatorname{tr}(C)}{N}
     =\frac{\operatorname{tr}((I-R^\star)H)}{N}\geq0,
    \end{aligned}
    \label{eq:orientation-headroom}
\end{equation}
with equality if and only if $C$ is symmetric positive semidefinite.
\end{proposition}
Proposition~\ref{thm:endpoint-supervision} follows directly from the classical orthogonal Procrustes optimum (Appendix~\ref{sec:proof-endpoint-orbit}). It shows that this gain depends on the basis that the reducer happens to return: replacing $Y$ by $YQ$ keeps $YY^\top$ but generally changes $\Delta_{\mathrm{init}}$, and the gain is zero only when the returned basis is already the best one for this $Z$. Appendix~\ref{sec:proof-endpoint-orbit} gives the full range of endpoint loss, from the best to the worst rotation. Moreover, different rotations produce different initial gradient directions because the endpoint target vector itself changes.

The preferred rotation cannot, in general, be chosen from the teacher alone. For any two distinct rotated targets $YR_1\neq YR_2$, each gives the lower endpoint loss for some student (Appendix~\ref{sec:proof-endpoint-orbit}). Under direct supervision, the choice of coordinates therefore matters, as Figure~\ref{fig:two-decisions} shows; minimizing endpoint mismatch requires conditioning that choice on the receiving student.

\subsection{Choosing a Student-Conditioned Coordinate Frame}
\label{sec:resolution-requirements}

Sections~\ref{sec:two-decisions} and~\ref{sec:coordinates-as-targets} leave three requirements for the choice of coordinates. It should not depend on the arbitrary basis that the reducer returns, it should depend on the student (Section~\ref{sec:coordinates-as-targets}), and it should keep the teacher geometry that reduction retained, so the target may be rotated but not stretched. The simplest choice that meets all three is to rotate the reduced teacher onto the student as closely as possible. This is the rotation $R^\star$ of Section~\ref{sec:coordinates-as-targets}. Because $Y$ and $Z$ have unit-norm rows, $\|YR-Z\|_F^2=2N\,\mathcal L_Z(R)$, so the rotation with the lowest endpoint loss is also the one that brings $Y$ closest to the student. We call the result the \emph{aligned target},
\begin{equation}
    \Psi(Y,Z):=Y R^\star(Y,Z).
    \label{eq:resolution-rule}
\end{equation}
\begin{proposition}[Basis invariance, student equivariance, and geometry preservation]
\label{prop:resolution-equivariance}
Suppose $Y^\top Z$ is nonsingular. For all $Q\in O(d_S)$,
\begin{equation}
\begin{aligned}
    \Psi(YQ,Z)&=\Psi(Y,Z),\\
    \Psi(Y,ZQ)&=\Psi(Y,Z)Q,\\
    \Psi(Y,Z)\Psi(Y,Z)^\top&=YY^\top.
\end{aligned}
\label{eq:resolution-properties}
\end{equation}
\end{proposition}
The three identities are exactly the three requirements; the second makes the target follow the student when the student rotates. When $Y^\top Z$ is singular, the optimal rotation is not unique; the set of aligned targets keeps these properties, and every choice still preserves $YY^\top$ exactly.

The third identity relies on one rotation being applied to every example. Separate rotations per example or per minibatch may keep the geometry inside each group but change inner products across groups, since for rows $y_i$ and $y_j$ of $Y$, $\langle y_iR_i,y_jR_j\rangle=y_iR_iR_j^\top y_j^\top$ need not equal $y_iy_j^\top$. One common $R$, in contrast, preserves the Gram matrix of the whole corpus. A minibatch fit is also weakly constrained. With batch size $B$, $C_{\mathcal B}=Y_{\mathcal B}^\top Z_{\mathcal B}$ has rank at most $B$, so for $B=128<d_S$ the rotation is fitted with fewer examples than dimensions and can bend each batch toward its student rather than recover a frame shared by the corpus. More details can be found in Appendix~\ref{sec:appendix-proofs}.

In short, ORBIT-KD trains the student toward the reduced teacher, rotated into the student's frame by one Procrustes rotation shared by the whole corpus. This analysis concerns the student at one point in training, and Section~\ref{sec:experiments} tests whether the resulting gain persists as the student is trained.

\section{ORBIT-KD: Closed-Form Coordinate Resolution}
\label{sec:gate-kd}

\begin{figure*}[t]
    \centering
    \includegraphics[width=0.82\linewidth]{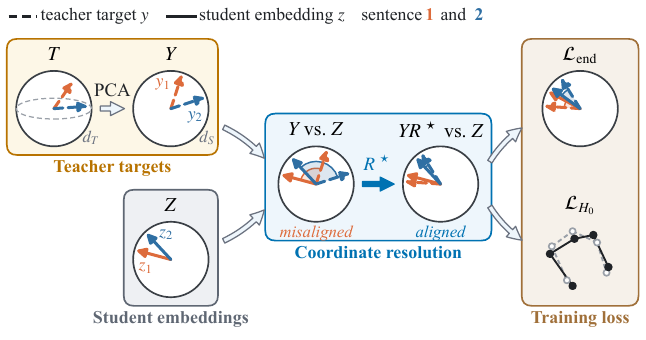}
    \caption{ORBIT-KD. Each unit circle shows the embeddings of two sentences (orange and blue); dashed arrows are teacher targets and solid arrows are student embeddings. \textbf{Teacher targets:} the cached teacher embeddings $T$ are reduced to the student's width with PCA, giving $Y$. \textbf{Coordinate resolution:} $Y$ is misaligned with the student embeddings $Z$; one corpus-level Procrustes rotation $R^\star$ aligns every target with its student without changing the angle between sentences. \textbf{Training loss:} the student's own output is trained toward the aligned target $YR^\star$ with the endpoint loss and the $H_0$ connectivity loss; no learned projector is used.}
    \label{fig:pipeline}
\end{figure*}

\paragraph{Overview} To operationalize the formulation of Section~\ref{sec:formulation}, ORBIT-KD trains the student's own output toward the student-conditioned target in three stages (Figure~\ref{fig:pipeline}). It reduces the cached teacher embeddings $T$ to width $d_S$ with PCA, aligns them to the student embeddings $Z$ with one corpus-level Procrustes rotation, and trains the student with a cosine endpoint loss and an $H_0$ connectivity loss, without a learned projector.

\paragraph{Teacher Representation Reduction}
\label{sec:target-construction}
The first stage selects a student-width teacher subspace independently of the student. We fit rank-$d_S$ PCA to the centered teacher cache:
\begin{equation}
    \bar{\mathbf{t}}=\frac{1}{N}T^\top\mathbf{1}, \qquad \widetilde{T}=T-\mathbf{1}\bar{\mathbf{t}}^\top.
    \label{eq:method-teacher-centering}
\end{equation}
With $\widetilde{T}=U_T\Sigma_TV_T^\top$, the leading $d_S$ right singular vectors maximize projected variance \citep{hotelling1933pca}:
\begin{equation}
    P_{\mathrm{PCA}}\in\underset{P^\top P=I_{d_S}}{\arg\max}\,\lVert\widetilde{T}P\rVert_F^2, \qquad P_{\mathrm{PCA}}=[\mathbf{v}_1,\ldots,\mathbf{v}_{d_S}].
    \label{eq:method-pca-basis}
\end{equation}
We apply this basis to the original uncentered embeddings, without whitening, and row-normalize:
\begin{equation}
    Y=\operatorname{norm}_{\mathrm{row}}(TP_{\mathrm{PCA}})
    \in\mathbb{R}^{N\times d_S}.
    \label{eq:method-reduced-representation}
\end{equation}
PCA is the default reducer; the identity can be used when $d_T=d_S$, and other fixed reducers are compatible. For every $R\in O(d_S)$,
\begin{equation}
    (YR)(YR)^\top=YY^\top.
    \label{eq:method-gram-invariance}
\end{equation}
The next stage chooses one rotation relative to the student.

\paragraph{Student-Conditioned Coordinate Resolution}
\label{sec:coordinate-resolution}
The second stage computes the aligned target of Equation~\ref{eq:resolution-rule}, with the pretrained student as the reference. The classical orthogonal Procrustes problem finds the rotation that best maps one matrix onto another \citep{schonemann1966procrustes}. For matrices $A$ and $B$, its objective and closed-form solution are
\begin{equation}
    \begin{aligned}
        R_{\mathrm{Proc}}(A,B)&\in\underset{R\in O(d_S)}{\arg\min}\,\lVert AR-B\rVert_F^2,\\
        A^\top B=U\Sigma V^\top&\quad\Longrightarrow\quad R_{\mathrm{Proc}}(A,B):=UV^\top.
    \end{aligned}
    \label{eq:procrustes-objective}
\end{equation}
Because both matrices have unit-norm rows, this is equivalent to minimizing their mean cosine endpoint loss. ORBIT-KD solves it on a fixed fit set $\mathcal{G}$ of corpus examples, with reduced teacher embeddings $Y_{\mathcal{G}}$ and current student embeddings $Z_{\mathcal{G}}$; on this set the solution attains the gain of Proposition~\ref{thm:endpoint-supervision}. The fit is made first with the pretrained student and then refreshed with the current student after every epoch except the last (Algorithm~\ref{alg:gate-kd}). The rotation is shared by the whole corpus and defines one target per example, with $\mathbf y_i$ the $i$-th row of $Y$:
\begin{equation}
    R^\star=R_{\mathrm{Proc}}(Y_{\mathcal{G}},Z_{\mathcal{G}}), \qquad
    \boldsymbol{\tau}_i=(\mathbf{y}_iR^\star)^\top.
    \label{eq:procrustes-solution}
\end{equation}
Because one rotation is shared by all examples, the targets keep the whole corpus geometry $YY^\top$ exactly, and by Proposition~\ref{prop:resolution-equivariance} they do not depend on the basis that PCA returns. The aligned target $\boldsymbol{\tau}_i$ supervises the student's own embedding directly, without a learned projector. With $\mathbf z_i$ the column-vector form of row $i$ of $Z$, the cosine endpoint loss for a minibatch $\mathcal B$ is
\begin{equation}
    \mathcal{L}_{\mathrm{end}}
    =\frac{1}{\lvert\mathcal{B}\rvert}
      \sum_{i\in\mathcal{B}}
      \left(1-\left\langle
      \mathbf{z}_i,\boldsymbol{\tau}_i
      \right\rangle\right).
    \label{eq:endpoint-loss}
\end{equation}

\begin{table*}[t]
    \caption{Overall performance across nine sentence benchmarks. Scores are the unweighted mean of task-appropriate macro-F1, average precision, and Spearman correlation, scaled by 100. \textbf{Bold} and \underline{underlined} values denote the best and second-best distilled methods.}
    \label{tab:main-results}
    \tablebody
    \begin{tabular}{@{}lcccccc@{}}
        \toprule
        & \multicolumn{3}{c}{15K corpus}
        & \multicolumn{3}{c}{100K corpus} \\
        \cmidrule(lr){2-4}\cmidrule(lr){5-7}
        Method & (a) 109M & (b) 66M & (c) 22M
        & (a) 109M & (b) 66M & (c) 22M \\
        \midrule
        Teacher
        & 81.07 & 79.80 & 79.14 & 81.07 & 79.80 & 79.14 \\
        Student (pre-KD)
        & 54.20 & 56.36 & 52.62 & 54.20 & 56.36 & 52.62 \\
        \midrule
        RKD
        & \meanstd{73.52}{0.06} & \meanstd{73.66}{0.04}
        & \meanstd{71.44}{0.10} & \meanstd{76.48}{0.04}
        & \meanstd{75.54}{0.10} & \meanstd{73.56}{0.09} \\
        Jasper
        & \meanstd{71.95}{0.06} & \meanstd{71.13}{0.11}
        & \meanstd{68.57}{0.10} & \meanstd{75.59}{0.10}
        & \meanstd{73.95}{0.04} & \meanstd{70.34}{0.02} \\
        CDM
        & \meanstd{71.12}{0.18} & \meanstd{70.77}{0.02}
        & \meanstd{68.69}{0.27} & \meanstd{72.36}{0.13}
        & \meanstd{71.27}{0.10} & \meanstd{69.36}{0.08} \\
        DSKD
        & \meanstd{71.14}{0.10} & \meanstd{70.83}{0.11}
        & \meanstd{68.59}{0.04} & \meanstd{72.07}{0.03}
        & \meanstd{70.58}{0.10} & \meanstd{69.29}{0.09} \\
        EMO
        & \meanstd{69.17}{0.24} & \meanstd{69.59}{0.12}
        & \meanstd{67.62}{0.02} & \meanstd{69.07}{0.89}
        & \meanstd{70.40}{0.35} & \meanstd{68.47}{0.15} \\
        Bhattarai et al.
        & \meanstd{75.66}{0.34} & \meanstd{74.82}{0.02}
        & \meanstd{\tablesecond{73.26}}{0.03} & \meanstd{78.71}{0.28}
        & \meanstd{76.95}{0.09} & \meanstd{76.22}{0.18} \\
        TALAS
        & \meanstd{\tablesecond{77.29}}{0.04}
        & \meanstd{\tablesecond{75.55}}{0.06}
        & \meanstd{73.20}{0.06}
        & \meanstd{\tablesecond{79.95}}{0.08}
        & \meanstd{\tablesecond{77.97}}{0.03}
        & \meanstd{\tablesecond{76.35}}{0.08} \\
        \midrule
        \tablebest{ORBIT-KD}
        & \meanstd{\tablebest{77.67}}{0.03}
        & \meanstd{\tablebest{76.03}}{0.11}
        & \meanstd{\tablebest{74.86}}{0.06}
        & \meanstd{\tablebest{80.02}}{0.03}
        & \meanstd{\tablebest{78.24}}{0.05}
        & \meanstd{\tablebest{77.48}}{0.04} \\
        \bottomrule
    \end{tabular}
\end{table*}

\paragraph{$H_0$ Connectivity Loss}
The endpoint loss sees the teacher only through the reduced target, one example at a time. The $H_0$ connectivity loss complements it in three ways. It is computed in the teacher's and student's own spaces, so it also uses the teacher information that reduction discards. It needs no shared width or coordinate frame, so it does not compete with the aligned endpoint. It constrains only the multiscale connectivity of a minibatch, the scales at which examples merge into clusters, rather than the position of every pair, a structure that the per-example endpoint does not supervise.

We take inspiration from the topological regularizer of \citet{hofer2020topologically}. For a minibatch split into $n$ sub-batches, let $\dagger(\mathcal{B}_i)$ be the $H_0$ persistence barcode of $\mathcal{B}_i$ without its infinite interval; its finite death times are the scales at which connected components merge. Their penalty pulls every death time toward a fixed scale $\beta$,
\begin{equation}
    \mathcal{L}_{\mathrm{topo}}(\mathcal{B};\beta)=\sum_{i=1}^{n}\sum_{d\in\dagger(\mathcal{B}_i)}\lvert d-\beta\rvert.
    \label{eq:hofer-connectivity-penalty}
\end{equation}
For distillation, a fixed $\beta$ would impose a generic scale instead of transferring the teacher's structure, so we replace it with the teacher's own death times. Within a minibatch of size $B$, we compute chord distances $d(\mathbf{u},\mathbf{v})=\sqrt{2-2\langle\mathbf{u},\mathbf{v}\rangle}$ and build a minimum spanning tree in each of the teacher's and student's own spaces. Their sorted edge weights $q_{(j)}^T$ and $q_{(j)}^S$ are exactly the finite $H_0$ death times, and the loss is the mean squared difference between the two sorted barcodes,
\begin{equation}
    \mathcal{L}_{H_0}
    =\frac{1}{B-1}\sum_{j=1}^{B-1}
      \left(q_{(j)}^S-q_{(j)}^T\right)^2.
    \label{eq:h0-loss}
\end{equation}

\paragraph{Overall Optimization Objective.} With the aligned targets held fixed between refreshes, we optimize the student parameters $\theta$ over minibatches $\mathcal B$:
\label{sec:global-objective}
\begin{equation}
    \min_{\theta}\;
    \mathbb E_{\mathcal B\sim\mathcal P_{\mathrm{batch}}}
    \left[
        \mathcal L_{\mathrm{end}}(\theta;\mathcal B)
        +\lambda_{H_0}\mathcal L_{H_0}(\theta;\mathcal B)
    \right].
    \label{eq:complete-objective}
\end{equation}
Here, $\mathcal P_{\mathrm{batch}}$ is the training minibatch distribution, and $\lambda_{H_0}$ weights the $H_0$ connectivity loss relative to direct endpoint supervision.

\section{Experiments}
\label{sec:experiments}

\begin{figure*}[t]
    \centering
    \begin{minipage}[b]{0.52\linewidth}
        \centering
        \includegraphics[width=\linewidth]{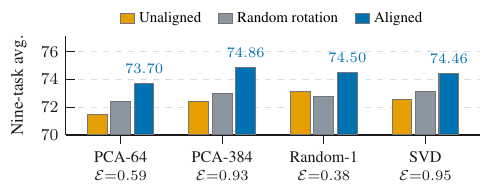}

        {\small\textbf{(a)} Reduction operators $\times$ coordinate treatments}
    \end{minipage}
    \hspace{0.03\linewidth}
    \begin{minipage}[b]{0.41\linewidth}
        \centering
        \includegraphics[width=\linewidth]{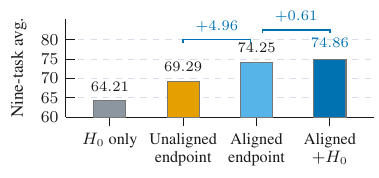}

        {\small\textbf{(b)} Objective decomposition}
    \end{minipage}
    \caption{Alignment, not the reducer or $H_0$, drives the gain. \textbf{(a)} Reduction operators crossed with coordinate treatments (retained energy $\mathcal{E}$ shown below); even a random 384-D subspace ($\mathcal{E}=0.38$) reaches $74.50$ once aligned. \textbf{(b)} Aligning the endpoint adds $4.96$ points and $H_0$ $0.61$ more. All eight reducers and full ablations are in Appendices~\ref{sec:appendix-reduction-analysis} and~\ref{sec:appendix-objective-analysis}.}
    \label{fig:coordinate-objective}
\end{figure*}

\begin{table*}[tb]
    \caption{Learned projectors do not find the student's frame on their own. All rows use the endpoint loss only (no $H_0$). Learned maps start from PyTorch's default or from the Procrustes solution $P_{\mathrm{PCA}}R^\star$, which supplies the frame. The last column is the final endpoint loss from the default start.}
    \label{tab:learned-projectors}
    \tablebody
    \begin{tabular}{@{}lccc@{}}
        \toprule
        Endpoint supervision & Default init & Procrustes init & Final $\mathcal L_{\mathrm{end}}$ \\
        \midrule
        Learned projector, teacher$\rightarrow$student & \meanstd{61.46}{0.39} & \meanstd{72.53}{0.07} & 0.03 \\
        Learned projector, student$\rightarrow$teacher & \meanstd{69.33}{0.32} & \meanstd{73.86}{0.03} & 0.31 \\
        Learned orthogonal map (exact constraint) & \meanstd{69.94}{0.10} & \meanstd{73.70}{0.05} & 0.27 \\
        Linear map + soft orthogonality penalty \citep{qi2017pointnet} & \meanstd{67.89}{0.15} & -- & 0.12 \\
        \midrule
        Unaligned target $Y$ & \meanstd{69.29}{0.07} & -- & 0.35 \\
        Aligned target $YR^\star$ (ORBIT-KD without $H_0$) & -- & \meanstd{\tablebest{74.25}}{0.01} & 0.22 \\
        \bottomrule
    \end{tabular}
\end{table*}

\subsection{Setup}
\label{sec:experimental-setup}

\paragraph{Baselines.} We re-implement RKD \citep{park2019rkd}, Jasper \citep{zhang2024jasper}, CDM \citep{chen2025cdm}, DSKD \citep{zhang2024dskd}, EMO \citep{truong2025emo}, TALAS \citep{talas}, and the Procrustes-distance loss of \citet{bhattarai2025knowledge}. For the last, we use only its feature term for a fair comparison, since our setting has no labels or logits (Appendix~\ref{sec:appendix-implementation}).

\paragraph{Training Data.} The main corpus contains 14{,}760 unlabeled texts drawn roughly equally from the training splits of Emotion, WiC, and STS-B; we repeat the comparison on approximately 100K unlabeled texts from all nine task training splits. No labels or evaluation examples enter distillation. We treat both corpora as task-adapted.

\paragraph{Evaluation.} We evaluate frozen embeddings on Banking77, Tweet, and Emotion using macro-F1; MRPC, SciTail, and WiC using average precision from cosine similarity; and SICK, STS12, and STS-B using Spearman correlation. Metrics are multiplied by 100, and their unweighted mean is reported as the overall score.

\paragraph{Implementation Details.} We test three teacher--student pairs: (a) Qwen3-Embedding-4B $\rightarrow$ BERT-base, (b) BGE-M3 $\rightarrow$ MiniLMv2-L6-H768, and (c) Qwen3-Embedding-0.6B $\rightarrow$ MiniLMv2-L6-H384 \citep{zhang2025qwen3embedding,devlin2019bert,chen2024m3,wang2021minilmv2}. All methods share these pairs, the data, the evaluation, batch size 128, and a five-epoch budget, and keep their original objectives and optimizers; learning rates are selected on validation data. ORBIT-KD fits its rotation on all training texts (a 16{,}384-row subset on the 100K corpus), refreshes it after every non-final epoch, and uses $\lambda_{H_0}=0.5$ (Appendices~\ref{sec:appendix-implementation} and~\ref{sec:appendix-sensitivity-analysis}); no gradient passes through the fit. We report the mean $\pm$ standard deviation over seeds 42, 43, and 44.

\subsection{Main Results}
\label{sec:main-results}

\begin{figure*}[t]
    \centering
    \includegraphics[width=0.76\linewidth]{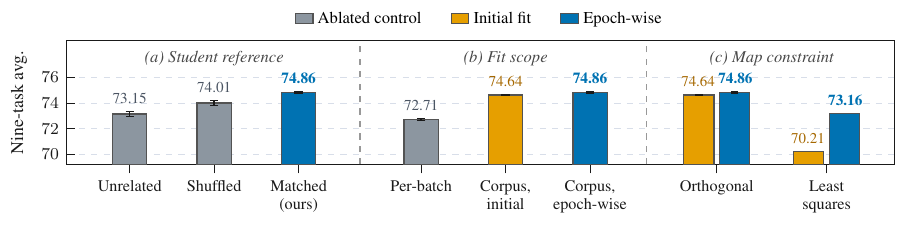}
    \caption{Fit one rotation to the matched student. \textbf{(a)} Student reference. \textbf{(b)} Fit scope. \textbf{(c)} Orthogonal versus least-squares map. Details in Appendices~\ref{sec:appendix-reference-controls} and~\ref{sec:appendix-interface-controls}.}
    \label{fig:coordinate-selection-controls}
\end{figure*}

\paragraph{ORBIT-KD establishes a new performance frontier.} Table~\ref{tab:main-results} shows the highest overall average for ORBIT-KD in all six model--data settings. It leads the strongest baseline of each setting by up to $1.60$ points, TALAS by up to $1.66$, the Procrustes-distance loss of \citet{bhattarai2025knowledge} by $1.21$--$2.01$, and RKD by $2.37$--$4.15$. The advantage grows as the student shrinks: over TALAS, it rises from $0.38$ to $1.66$ points on the 15K corpus and from $0.07$ to $1.13$ on the 100K corpus, from the 109M to the 22M student. All margins over TALAS are significant (Welch test, $p<0.01$) except the $0.07$ points in configuration~(a) on the 100K corpus.

\subsection{Ablation Study}
\label{sec:understanding-coordinate-resolution}

\begin{figure*}[t]
    \centering
    \includegraphics[width=0.77\linewidth]{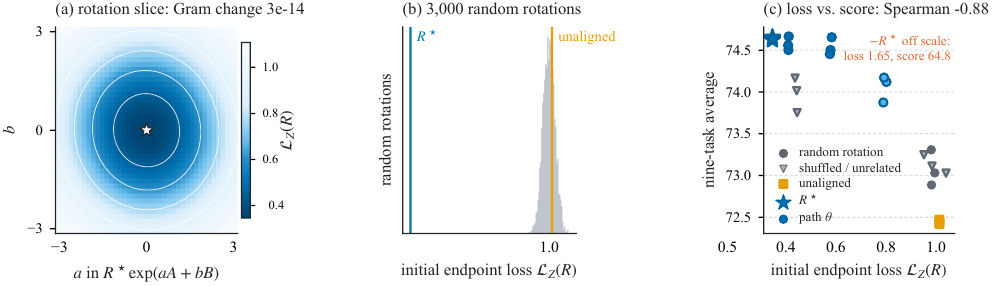}
    \caption{Initial loss and trained outcomes across rotations of one PCA target. \textbf{(a)} Loss along a two-dimensional slice of rotations around $R^\star$; the Gram matrix changes by less than $4\times10^{-14}$. \textbf{(b)} Loss of $3{,}000$ random rotations versus the unaligned target and $R^\star$. \textbf{(c)} Initial loss versus final nine-task average for targets at different rotations, including a path of rotations from $R^\star$ to a random rotation (Appendix~\ref{sec:appendix-mechanism}).}
    \label{fig:orbit-dose-response}
\end{figure*}

Unless otherwise stated, all experiments in this section use configuration~(c) on the 15K corpus, with the settings of Section~\ref{sec:experimental-setup}.

\paragraph{Alignment, not the reducer or $H_0$, drives the gain.} Figure~\ref{fig:coordinate-objective}(a) crosses reduction operators with coordinate treatments. On rank-384 PCA, epoch-wise alignment adds $2.47$ points over the unaligned target ($2.25$ with a single fit, Figure~\ref{fig:two-decisions}) without changing its Gram matrix. Across all eight reducers (Appendix~\ref{sec:appendix-reduction-analysis}), alignment adds $1.40$--$2.47$ points---lifting a random 384-D subspace ($\mathcal{E}=0.38$) to $74.50$, above unaligned PCA-384 ($72.39$)---whereas aligned full-width reducers differ by at most $0.40$. Figure~\ref{fig:coordinate-objective}(b) isolates $4.96$ points from aligning the endpoint and $0.61$ more from $H_0$: direct supervision in the student's frame drives the gain, while $H_0$ plays a secondary role.

\paragraph{Learned projectors do not find the frame on their own.} Table~\ref{tab:learned-projectors} trains learned projectors with the endpoint loss alone, from a default start and, for the three plain maps, from the Procrustes solution. From the default start, the teacher-to-student projector drives the endpoint loss to $0.03$, below the $0.22$ of the aligned target, yet gives the worst student, $61.46$, because it moves the target toward the student instead of the student toward the teacher. Supplying the frame is the only change between the two starts, yet it raises the projectors by $3.8$--$11.1$ points. The deficit is therefore not explained simply by a failure to optimize the endpoint objective; the unresolved coordinate frame is a major contributor. Finally, even from the right frame, no projector reaches the aligned target ($72.53$--$73.86$ versus $74.25$), which is why ORBIT-KD computes the target in closed form and uses no projector.

\paragraph{Fit one rotation to the matched student.}
\label{sec:what-resolves-coordinate-freedom}
Figure~\ref{fig:coordinate-selection-controls} shows $74.86$ with the matched student versus $73.15$ with an unrelated reference and $74.01$ with shuffled pairings. One corpus-level fit reaches $74.64$ versus $72.71$ for independent minibatch fits; refreshing adds $0.22$. ORBIT-KD needs paired student information and a shared frame, not just a rotation.

\paragraph{A closer target can be worse if it changes geometry.} In Figure~\ref{fig:coordinate-selection-controls}(c), a least-squares map raises initial cosine agreement from $0.65$ to $0.99$ yet trails the Procrustes rotation, both fitted once, by $4.43$ points. It changes the target Gram matrix by $186\%$ and collapses each minibatch of targets onto far fewer directions (effective rank $104.6\rightarrow18.8$) (Appendix~\ref{sec:appendix-interface-controls}).

\subsection{Analysis}
\label{sec:analysis}

\paragraph{Equal geometry does not mean equally useful starting targets.} In Figure~\ref{fig:orbit-dose-response}(a--b), initial loss spans $0.35$ at $R^\star$ to $1.65$ at $-R^\star$ without changing geometry, and even the best of $3{,}000$ random rotations incurs $2.6\times$ the loss of $R^\star$. This initial advantage survives training (Figure~\ref{fig:orbit-dose-response}c): initial loss and final score correlate at Spearman $-0.88$ (excluding $-R^\star$), and along a path from $R^\star$ to a random rotation the nine-task average falls from $74.64$ to $73.08$.

\paragraph{The head start lasts beyond early training.} With endpoint loss alone, the aligned student reaches the unaligned student's epoch-20 score by epoch~3.6 and still leads by $1.76$ points at epoch~20, across all three task families. With the complete objective, a single initial fit already gives most of the gain at epoch~20 (Figures~\ref{fig:long-horizon-resolution} and~\ref{fig:endpoint-long-horizon}).

\begin{figure}[t]
    \centering
    \includegraphics[width=0.78\linewidth]{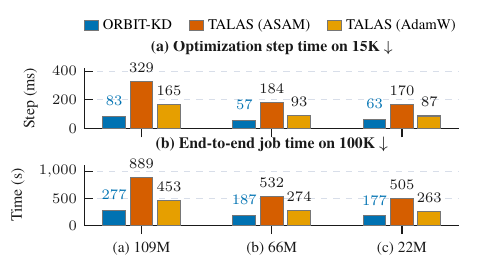}
    \caption{Training cost on one NVIDIA H200 GPU. \textbf{(a)} Optimization-step time. \textbf{(b)} End-to-end time per job, including ORBIT-KD's PCA, Procrustes fit, and refreshes. Full measurements are in Appendix~\ref{sec:appendix-efficiency}.}
    \label{fig:training-efficiency}
\end{figure}

\paragraph{ORBIT-KD is faster per step and end to end.} Per optimization step, ORBIT-KD is $3.9\times$, $3.3\times$, and $2.7\times$ faster than TALAS as published (Figure~\ref{fig:training-efficiency}a). Most of this gap comes from the adaptive SAM optimizer of TALAS, which needs two forward--backward passes per step. End to end, including its PCA, Procrustes fit, and refreshes, ORBIT-KD is $1.7$--$3.2\times$ faster than TALAS (Appendix~\ref{sec:appendix-efficiency}), and on the 100K corpus also $1.5$--$1.6\times$ faster than TALAS with AdamW (Figure~\ref{fig:training-efficiency}b).

\section{Conclusion}
\label{sec:conclusion}

ORBIT-KD resolves the student's coordinate frame after reducing teacher representations, enabling direct supervision without a learned projector. It achieves the highest nine-task average in all six main settings with a $1.7$--$3.2\times$ end-to-end training speedup over TALAS. Controlled studies isolate a $4.96$-point gain from aligned endpoints and show that learned projectors do not find the student's frame on their own. Coordinate resolution is therefore a distinct design decision for embedding distillation.

\FloatBarrier
\section*{AI Use Statement}

Generative AI tools were used to improve the clarity and readability of the manuscript and to survey related literature for potential overlap. All AI-assisted suggestions were reviewed by the authors, who take full responsibility for the theoretical claims, experimental results, code, and written content of this work.

\section*{Impact Statement}

This paper presents work whose goal is to advance the field of Machine Learning through more efficient and accurate distillation of text embedding models. All experiments use existing public research datasets and do not collect new human-subject data. As with other knowledge distillation approaches, compact student models may inherit biases present in the teacher representations and training corpora; we therefore encourage further evaluation of fairness and robustness before deployment in sensitive applications.

\bibliography{references}
\bibliographystyle{template/icml2027}

\newpage
\appendix
\onecolumn
\setlength{\belowcaptionskip}{4pt}
\raggedbottom
\numberwithin{equation}{section}

\section{Theoretical Proofs}
\label{sec:appendix-proofs}

This appendix proves the results of Section~\ref{sec:formulation}, in the same order. Throughout, $Y,Z\in\mathbb{R}^{N\times d_S}$ are the row-normalized reduced teacher and student embeddings, $C=Y^\top Z$, and
\begin{equation}
    [Y]=\{YR:R\in O(d_S)\}
    \label{eq:app-target-orbit}
\end{equation}
is the orthogonal orbit of $Y$. As in Section~\ref{sec:formulation}, $Z$ is the student at one point in training, and both matrices are held fixed. The results therefore describe the targets and the endpoint loss at that point; they are not guarantees about the solution reached by non-convex training, which Section~\ref{sec:experiments} evaluates empirically.

\subsection{Rotations of the Reduced Target}
\label{sec:proof-basis-nonuniqueness}

Reduction keeps a teacher subspace but does not single out a basis for it. Let $P,P'\in\mathbb{R}^{d_T\times d_S}$ have orthonormal columns that span the same subspace, and let $R=P^\top P'$. Because every column of $P'$ lies in $\operatorname{span}(P)$,
\begin{equation}
    PR=PP^\top P'=P',
    \qquad
    R^\top R={P'}^\top PP^\top P'={P'}^\top P'=I,
    \label{eq:app-basis-transformation}
\end{equation}
so $R\in O(d_S)$: two orthonormal bases of the same subspace differ by a rotation. Row normalization commutes with this rotation, since $\lVert xR\rVert_2=\lVert x\rVert_2$ for every row vector $x$. Assuming the projected rows are nonzero,
\begin{equation}
    Y'=\operatorname{norm}_{\mathrm{row}}(TP')
    =\operatorname{norm}_{\mathrm{row}}(TPR)
    =\operatorname{norm}_{\mathrm{row}}(TP)R
    =YR.
    \label{eq:app-normalization-equivariance}
\end{equation}
The basis that a reducer returns is therefore one arbitrary element of $[Y]$, and the retained subspace gives no reason to prefer it. All elements of $[Y]$ share the Gram matrix, row norms, pairwise distances, and singular values, since $(YR)^\top(YR)=R^\top(Y^\top Y)R$; before normalization, $\lVert TPR\rVert_F=\lVert TP\rVert_F$, so the retained energy is unchanged as well. Choosing a rotation thus changes only the coordinates of the target, not which teacher information survives.

\subsection{Proof of Proposition~\ref{prop:relational-invariance}}
\label{sec:proof-relational-invariance}
\label{sec:proof-interface-reparameterization}

\paragraph{Part (a).} For every $R\in O(d_S)$, $(YR)(YR)^\top=YRR^\top Y^\top=YY^\top$, and a rotation preserves row norms and differences, $\lVert(y_i-y_j)R\rVert_2=\lVert y_i-y_j\rVert_2$. Pairwise inner products, cosine similarities, and distances are therefore unchanged, and so is any statistic built from them, $\mathcal S(YR)=\mathcal S(Y)$. For $\mathcal L_{\mathrm{rel}}(Y,Z)=\Phi(\mathcal S(Y),\mathcal S(Z))$ it follows that
\begin{equation}
    \mathcal L_{\mathrm{rel}}(YR,Z)
    =\Phi\!\left(\mathcal S(Y),\mathcal S(Z)\right)
    =\mathcal L_{\mathrm{rel}}(Y,Z).
    \label{eq:app-relational-loss-invariance}
\end{equation}

\paragraph{Part (b).} Consider a linear student-to-teacher projector $W\in\mathbb{R}^{d_S\times d_T}$ and an objective
\begin{equation}
    \mathcal{J}(Z,W)
    =F\!\left(ZW,T,\mathcal{S}(Z),\mathcal{S}(T)\right),
    \label{eq:app-interface-objective}
\end{equation}
in which the student enters outside $ZW$ only through a rotation-invariant statistic $\mathcal S$. For every $Q\in O(d_S)$, the pair $(ZQ,Q^\top W)$ gives the same projection, $ZQQ^\top W=ZW$, and the same statistic, $\mathcal S(ZQ)=\mathcal S(Z)$, so $\mathcal J(ZQ,Q^\top W)=\mathcal J(Z,W)$.

Part~(b) concerns the linear projector and the objective class of Equation~\ref{eq:app-interface-objective}; it does not extend automatically to nonlinear, biased, or coordinate-wise projectors. It shows that, in this common formulation, a rotation of the student can be absorbed by the projector, so the choice of coordinates is left to training rather than made when the target is built.

\subsection{Proof of Proposition~\ref{thm:endpoint-supervision}}
\label{sec:proof-endpoint-orbit}
\label{sec:proof-endpoint-gradients}

\paragraph{Proof.} For $R\in O(d_S)$, the mean cosine endpoint loss is $\mathcal L_Z(R)=1-\operatorname{tr}(R^\top C)/N$. Let $C=U\Sigma V^\top$ be a full singular-value decomposition. For any orthogonal $R$, put $Q=U^\top RV\in O(d_S)$; then
\begin{equation}
    \operatorname{tr}(R^\top C)
    =\operatorname{tr}(Q^\top\Sigma)
    =\sum_{j=1}^{d_S}\sigma_jQ_{jj}
    \leq\sum_{j=1}^{d_S}\sigma_j=\|C\|_*,
    \label{eq:app-trace-upper-bound}
\end{equation}
because every diagonal entry of an orthogonal matrix is at most one. The bound is attained by $R^\star=UV^\top$, the classical orthogonal Procrustes solution \citep{schonemann1966procrustes}. Hence $\min_R\mathcal L_Z(R)=1-\|C\|_*/N$, and subtracting this from the loss of the returned basis $R=I$ gives
\begin{equation}
    \Delta_{\mathrm{init}}(Y,Z)
    =\mathcal L_Z(I)-\min_R\mathcal L_Z(R)
    =\frac{\|C\|_*-\operatorname{tr}(C)}{N}\geq 0.
    \label{eq:app-headroom}
\end{equation}
For a polar decomposition $C=R^\star H$ with $H=(C^\top C)^{1/2}\succeq0$, where $R^\star$ is any orthogonal extension of the polar factor when $C$ is singular, $\|C\|_*=\operatorname{tr}(H)$ and $\operatorname{tr}(C)=\operatorname{tr}(R^\star H)$, which gives the second form $\operatorname{tr}((I-R^\star)H)/N$; the product $R^\star H=C$ makes it independent of the extension.

\emph{Equality.} If $C$ is symmetric positive semidefinite, its nuclear norm equals its trace and $\Delta_{\mathrm{init}}=0$. Conversely, if $\Delta_{\mathrm{init}}=0$, then $\operatorname{tr}(C)=\sum_j\sigma_j(V^\top U)_{jj}=\sum_j\sigma_j$, so $(V^\top U)_{jj}=1$ for every $j$ with $\sigma_j>0$. The corresponding basis vectors are then fixed by $V^\top U$, so $U\Sigma V^\top=V\Sigma V^\top$, which is symmetric positive semidefinite. The argument covers the rank-deficient case.

\emph{Worst rotation.} Since $-R\in O(d_S)$ whenever $R\in O(d_S)$, the worst rotation is $-R^\star$, the flipped target of Figure~\ref{fig:two-decisions}, and
\begin{equation}
    \max_R\mathcal L_Z(R)=1+\frac{\|C\|_*}{N},
    \qquad
    \max_R\mathcal L_Z(R)-\min_R\mathcal L_Z(R)=\frac{2}{N}\|C\|_*.
    \label{eq:orientation-extrema}
\end{equation}
This is the full range of endpoint loss over the orbit, whereas $\Delta_{\mathrm{init}}$ measures the gain relative to the basis that the reducer actually returns.

\paragraph{Gradient.} Let $h_i\in\mathbb R^{d_S}$ be the student's output for example $i$ before normalization, $z_i=h_i/\lVert h_i\rVert_2$ its embedding, and $\tau_i$ its target, the $i$-th row of $YR$ written as a column vector. With per-example loss $\ell_i(R)=1-z_i^\top\tau_i$, the Jacobian of normalization, $\partial z_i/\partial h_i=(I-z_iz_i^\top)/\lVert h_i\rVert_2$, and $\nabla_{z_i}\ell_i=-\tau_i$ give
\begin{equation}
    \nabla_{h_i}\ell_i(R)
    =-\frac{1}{\lVert h_i\rVert_2}(I-z_iz_i^\top)\tau_i.
    \label{eq:endpoint-gradient}
\end{equation}
The descent direction is the part of the target orthogonal to the current embedding. Different rotations generally give different targets $\tau_i$, and hence different update directions, even though $(YR)(YR)^\top=YY^\top$; special configurations of target and student can still give the same projected gradient.

\paragraph{Student dependence.} We show that for any two distinct rotated targets $YR_1\neq YR_2$, each has strictly lower endpoint loss than the other for some row-normalized student $Z$. Let $YR_1\neq YR_2$. The rotated target $Z_1=YR_1$ is itself a valid row-normalized student, and $\mathcal L_{Z_1}(R_1)=0$. Some row satisfies $y_iR_1\neq y_iR_2$; both rows have unit norm, so $\langle y_iR_1,y_iR_2\rangle<1$ and $\mathcal L_{Z_1}(R_2)>0$. Symmetrically, the student $Z_2=YR_2$ gives $\mathcal L_{Z_2}(R_2)=0<\mathcal L_{Z_2}(R_1)$. Neither rotated target is therefore best for every student. The statement is narrower than claiming that the student defines the coordinates uniquely: it says only that, when the coordinates are chosen by endpoint loss, the best choice depends on the student.

\subsection{Proof of Proposition~\ref{prop:resolution-equivariance}}
\label{sec:proof-resolution-equivariance}

Assume $C=Y^\top Z$ is nonsingular. Its orthogonal polar factor is unique:
\begin{equation}
    R^\star=\operatorname{polar}(C)=C(C^\top C)^{-1/2}.
    \label{eq:app-polar-factor}
\end{equation}
For an orthogonal $Q$, the cross-covariance of $(YQ,Z)$ equals $Q^\top C$, and uniqueness of the polar factor implies $\operatorname{polar}(Q^\top C)=Q^\top R^\star$. Similarly, $\operatorname{polar}(CQ)=R^\star Q$ because $CQ=(R^\star Q)(Q^\top H Q)$ with $Q^\top H Q\succeq0$. Thus
\begin{equation}
\begin{aligned}
    \Psi(YQ,Z)
    &=YQ\operatorname{polar}(Q^\top C)=YR^\star=\Psi(Y,Z),\\
    \Psi(Y,ZQ)
    &=Y\operatorname{polar}(CQ)=YR^\star Q=\Psi(Y,Z)Q,
\end{aligned}
\label{eq:app-resolution-equivariance}
\end{equation}
and, as $R^\star$ is orthogonal, $\Psi(Y,Z)\Psi(Y,Z)^\top=YR^\star(R^\star)^\top Y^\top=YY^\top$.

If $C$ is singular, define the \emph{set} of optimal rotations $\mathcal R(Y,Z)=\arg\min_{R\in O(d_S)}\|YR-Z\|_F^2$ and of aligned targets $\mathfrak P(Y,Z)=\{YR:R\in\mathcal R(Y,Z)\}$. Multiplication by $Q$ maps the optimal sets onto each other,
\begin{equation}
    \mathcal R(YQ,Z)=Q^\top\mathcal R(Y,Z),\qquad
    \mathcal R(Y,ZQ)=\mathcal R(Y,Z)Q,
    \label{eq:app-resolution-sets}
\end{equation}
so $\mathfrak P(YQ,Z)=\mathfrak P(Y,Z)$ and $\mathfrak P(Y,ZQ)=\{PQ:P\in\mathfrak P(Y,Z)\}$, and every $R\in\mathcal R(Y,Z)$ still preserves $YY^\top$. An arbitrary numerical completion of the null singular directions need not respect the two equivariances, which hold as stated only when the polar factor is unique.

\subsection{One Rotation for the Corpus versus One per Minibatch}
\label{sec:proof-corpus-level}

Partition $Y$ into blocks $Y_1,\ldots,Y_K$, for example minibatches, and rotate each block independently by $R_k\in O(d_S)$, giving $\widetilde Y$ with blocks $Y_kR_k$. Within each block the Gram matrix is unchanged, $(Y_kR_k)(Y_kR_k)^\top=Y_kY_k^\top$. Across two blocks $a\neq b$, however,
\begin{equation}
    (\widetilde{Y}\widetilde{Y}^\top)_{ab}-(YY^\top)_{ab}
    =Y_a\left(R_aR_b^\top-I\right)Y_b^\top,
    \label{eq:app-cross-block-difference}
\end{equation}
and since the diagonal blocks of the difference vanish,
\begin{equation}
    \left\lVert
      \widetilde{Y}\widetilde{Y}^\top-YY^\top
    \right\rVert_F^2
    =
    2\sum_{a<b}
    \left\lVert
      Y_a\left(R_aR_b^\top-I\right)Y_b^\top
    \right\rVert_F^2.
    \label{eq:app-cross-block-frobenius}
\end{equation}
Independent rotations thus keep the geometry inside each block but generally change the relations between examples of different blocks. One rotation $R$ shared by all blocks gives $\widetilde Y=YR$ and keeps the Gram matrix of the whole corpus.

A minibatch fit is also weakly constrained. For a minibatch $\mathcal B$, the cross-covariance $C_{\mathcal{B}}=Y_{\mathcal{B}}^\top Z_{\mathcal{B}}\in\mathbb{R}^{d_S\times d_S}$ satisfies
\begin{equation}
    \operatorname{rank}(C_{\mathcal{B}})
    \leq |\mathcal{B}|.
    \label{eq:app-minibatch-rank}
\end{equation}
With $|\mathcal B|=128$, below the student width $d_S\in\{384,768\}$ in all our settings, the rotation is fitted from fewer examples than dimensions. When $C_{\mathcal B}$ has the same rank as $Y_{\mathcal B}$, the directions it leaves unconstrained do not change the targets of the batch itself. The problem is rather that the rotation has more freedom than the batch can pin down, so it can fit each batch toward its own student instead of recovering a frame shared by the corpus. Section~\ref{sec:what-resolves-coordinate-freedom} compares the two choices empirically.

\FloatBarrier

\section{Reproducibility Details}
\label{sec:appendix-implementation}

This appendix gives the settings needed to reproduce the reported runs: the distillation corpora and evaluation benchmarks, the training configuration shared by all methods, and the pseudo-algorithm of ORBIT-KD.

\subsection{Training Data}
\label{sec:appendix-training-data}

Table~\ref{tab:training-data} summarizes the three unlabeled distillation corpora: 15K and 100K use training-split texts from three and nine benchmarks, respectively, while Wiki20K uses Wikipedia sentences only. Pair datasets contribute both sentences and repeated strings are retained; labels and evaluation examples never enter distillation.

\begin{table}[!htbp]
    \caption{Distillation corpora. Source counts include both sentences from pair datasets.}
    \label{tab:training-data}
    \tablebody
    \begin{tabular}{@{}lp{0.55\linewidth}rr@{}}
        \toprule
        Corpus & Source contributions & Total & Distinct \\
        \midrule
        15K (main) & Emotion 5{,}000; WiC 5{,}000; STS-B 4{,}760 & 14{,}760 & 13{,}553 \\
        100K & Banking77 9{,}003; Tweet 23{,}726; Emotion 15{,}956; MRPC 7{,}052; SciTail 23{,}795; WiC 6{,}333; SICK 4{,}802; STS12 2{,}498; STS-B 9{,}196 & 102{,}361 & 102{,}361 \\
        Wiki20K & Wikipedia 20{,}000 & 20{,}000 & 19{,}882 \\
        \bottomrule
    \end{tabular}
\end{table}

\subsection{Benchmarks}
\label{sec:appendix-benchmarks}

Table~\ref{tab:benchmarks} lists nine benchmarks evaluated with frozen student embeddings. Classification uses a logistic-regression probe (scikit-learn, \texttt{max\_iter}~200, fixed random state) fitted on training embeddings and scored by test macro-F1; pair classification uses cosine-similarity average precision, and STS uses cosine-similarity Spearman correlation. Scores are scaled by 100 and averaged without weighting. \emph{Source} averages Emotion, WiC, and STS-B (marked $^\ast$); \emph{non-source} averages the other six. These names indicate 15K corpus membership, not distribution shift.

\begin{table}[H]
    \caption{Evaluation benchmarks. Sizes count examples for classification and sentence pairs otherwise. Validation splits select learning rates, and all reported scores use the test splits.}
    \label{tab:benchmarks}
    \tablebody
    \begin{tabular}{@{}llllrrr@{}}
        \toprule
        Benchmark & Family & Metric & Labels & Train & Validation & Test \\
        \midrule
        Banking77 & Classification & Macro-F1 & 77 intents & 9{,}003 & 1{,}000 & 3{,}076 \\
        Tweet & Classification & Macro-F1 & 3 sentiments & 23{,}726 & 3{,}006 & 3{,}432 \\
        Emotion$^\ast$ & Classification & Macro-F1 & 6 emotions & 15{,}956 & 1{,}988 & 1{,}986 \\
        \midrule
        MRPC & Pair classification & AP & paraphrase & --- & 408 & 1{,}725 \\
        SciTail & Pair classification & AP & entailment & --- & 1{,}304 & 2{,}126 \\
        WiC$^\ast$ & Pair classification & AP & same sense & --- & 638 & 1{,}400 \\
        \midrule
        SICK & STS & Spearman & relatedness & --- & 500 & 4{,}927 \\
        STS12 & STS & Spearman & similarity & --- & 734 & 3{,}108 \\
        STS-B$^\ast$ & STS & Spearman & similarity & --- & 1{,}500 & 1{,}379 \\
        \bottomrule
    \end{tabular}
\end{table}

\subsection{Training Configuration}
\label{sec:appendix-data-models}
\label{sec:appendix-training-protocol}

\paragraph{Models.} The three teacher--student pairs (Hugging Face checkpoints) are (a) Qwen/Qwen3-Embedding-4B $\rightarrow$ google-bert/bert-base-uncased ($2560\rightarrow768$; 109M-parameter student), (b) BAAI/bge-m3 $\rightarrow$ nreimers/MiniLMv2-L6-H768-distilled-from-BERT-Base ($1024\rightarrow768$; 66M), and (c) Qwen/Qwen3-Embedding-0.6B $\rightarrow$ nreimers/MiniLMv2-L6-H384-distilled-from-BERT-Base ($1024\rightarrow384$; 22M). The Qwen teachers use last-token pooling and BGE-M3 uses \texttt{[CLS]}; every student uses its final-layer \texttt{[CLS]} state for training and evaluation. Inputs are truncated to 256 tokens, and all sentence embeddings are row-normalized before target construction or cosine-based evaluation.

\paragraph{Optimization.} All main comparisons use seeds 42, 43, and 44, batch size 128, and five epochs. Students are loaded in float32 and trained with CUDA automatic mixed precision. Except for TALAS, every method uses AdamW with a cosine schedule, a method-specific warm-up ratio, and a minimum learning rate of $2\times10^{-6}$; TALAS uses adaptive SAM ($\rho=0.05$) over AdamW, and Jasper keeps its two-stage schedule of two plus three epochs. Learning rates are selected on validation data from one grid shared by all methods, $\{1,2,5,7\}\times10^{-5}$, and then held fixed across the three configurations (Table~\ref{tab:training-hyperparameters}). For ORBIT-KD, $\lambda_{H_0}$, the fit-set size, and the refresh schedule are selected on the same validation split (Appendix~\ref{sec:appendix-sensitivity-analysis}).

\begin{table}[H]
    \caption{Training hyperparameters of the main experiments.}
    \label{tab:training-hyperparameters}
    \tablebody
    \begin{tabular}{@{}lccccc@{}}
        \toprule
        Method & Epochs & Batch size & Learning rate & Optimizer & Warm-up \\
        \midrule
        RKD     & 5     & 128 & $7\times10^{-5}$ & AdamW & 0.06 \\
        Jasper  & $2+3$ & 128 & $5\times10^{-5}$ & AdamW & 0.06 \\
        CDM     & 5     & 128 & $2\times10^{-5}$ & AdamW & 0.06 \\
        DSKD    & 5     & 128 & $2\times10^{-5}$ & AdamW & 0.06 \\
        EMO     & 5     & 128 & $1\times10^{-5}$ & AdamW & 0.10 \\
        Bhattarai et al. & 5 & 128 & $7\times10^{-5}$ & AdamW & 0.06 \\
        TALAS   & 5     & 128 & $2\times10^{-5}$ & AdamW + adaptive SAM & 0.06 \\
        ORBIT-KD & 5     & 128 & $7\times10^{-5}$ & AdamW & 0.06 \\
        \bottomrule
    \end{tabular}
\end{table}

\paragraph{Procrustes-distance baseline.} For the baseline of \citet{bhattarai2025knowledge}, let $A$ and $B$ be the minibatch teacher and student sentence embeddings after mean centring. The loss is the squared Procrustes distance
\begin{equation}
    \mathcal D_P^2(A,B)=\operatorname{tr}(AA^\top)+\operatorname{tr}(BB^\top)-2\,\lVert A^\top B\rVert_*,
    \label{eq:procrustes-distance}
\end{equation}
which depends on the embeddings only through their Gram matrices. The teacher enters at its full width, the student is trained with AdamW, and no $H_0$ term is added.

\subsection{Pseudo-Algorithm}
\label{sec:appendix-algorithm}

Algorithm~\ref{alg:gate-kd} states the complete procedure of Section~\ref{sec:gate-kd}. Target construction and refreshes lie outside the differentiated update, and only the student encoder is kept after training.

\begin{algorithm}[tb]
\caption{ORBIT-KD training}
\label{alg:gate-kd}
\begin{algorithmic}[1]
\STATE {\bfseries Input:} corpus $\mathcal C$ of size $N$, frozen teacher $f_T$, student $f_S(\cdot;\theta)$, fit set $\mathcal G\subseteq\mathcal C$, epochs $E$, weight $\lambda_{H_0}$
\STATE $T\gets\operatorname{norm}_{\mathrm{row}}(f_T(\mathcal C))$ \COMMENT{cached once}
\STATE $\bar{\mathbf t}\gets\frac1N T^\top\mathbf 1$;\; $\widetilde T\gets T-\mathbf 1\bar{\mathbf t}^\top$ \COMMENT{Eq.~\ref{eq:method-teacher-centering}}
\STATE $P_{\mathrm{PCA}}\gets$ leading $d_S$ right singular vectors of $\widetilde T$ \COMMENT{Eq.~\ref{eq:method-pca-basis}}
\STATE $Y\gets\operatorname{norm}_{\mathrm{row}}(TP_{\mathrm{PCA}})$ \COMMENT{Eq.~\ref{eq:method-reduced-representation}}
\STATE \textbf{Procedure} \textsc{Resolve}($\theta$):
\STATE \quad $Z_{\mathcal G}\gets\operatorname{norm}_{\mathrm{row}}(f_S(\mathcal G;\theta))$ \COMMENT{no gradient}
\STATE \quad $U\Sigma V^\top\gets Y_{\mathcal G}^\top Z_{\mathcal G}$;\; $R^\star\gets UV^\top$ \COMMENT{Eq.~\ref{eq:procrustes-solution}}
\STATE \quad $\boldsymbol\tau_i\gets(\mathbf y_iR^\star)^\top$ for all $i\in\mathcal C$
\STATE \textsc{Resolve}($\theta$) \COMMENT{pretrained student}
\FOR{$e=1,\ldots,E$}
    \FOR{minibatch $\mathcal B\subset\mathcal C$ of size $B$}
        \STATE $\mathbf z_i\gets\operatorname{norm}(f_S(x_i;\theta))$ for $i\in\mathcal B$
        \STATE $\mathcal L_{\mathrm{end}}\gets\frac{1}{B}\sum_{i\in\mathcal B}(1-\langle\mathbf z_i,\boldsymbol\tau_i\rangle)$ \COMMENT{Eq.~\ref{eq:endpoint-loss}}
        \STATE $q^T\gets\textsc{SortedMSTWeights}(\{\mathbf t_i\}_{i\in\mathcal B})$;\; $q^S\gets\textsc{SortedMSTWeights}(\{\mathbf z_i\}_{i\in\mathcal B})$
        \STATE $\mathcal L_{H_0}\gets\frac{1}{B-1}\sum_{j=1}^{B-1}(q^S_{(j)}-q^T_{(j)})^2$ \COMMENT{Eq.~\ref{eq:h0-loss}}
        \STATE Update $\theta$ with AdamW on $\mathcal L_{\mathrm{end}}+\lambda_{H_0}\mathcal L_{H_0}$ \COMMENT{Eq.~\ref{eq:complete-objective}}
    \ENDFOR
    \IF{$e<E$}
        \STATE \textsc{Resolve}($\theta$) \COMMENT{refresh with the current student}
    \ENDIF
\ENDFOR
\STATE {\bfseries Return:} $f_S(\cdot;\theta)$
\end{algorithmic}
\end{algorithm}

\textsc{SortedMSTWeights} builds a minimum spanning tree over chord distances $d(\mathbf u,\mathbf v)=\sqrt{2-2\langle\mathbf u,\mathbf v\rangle}$ in the original space of its input and returns the $B-1$ edge weights in ascending order. Every minimum spanning tree has the same sorted weights, so ties do not change the loss.

\FloatBarrier

\section{Additional Coordinate-Resolution Analysis}
\label{sec:appendix-coordinate-analysis}

This appendix expands the controlled evidence of Section~\ref{sec:understanding-coordinate-resolution} with six experiments. We cross reduction operators with coordinate treatments (Appendix~\ref{sec:appendix-reduction-analysis}); vary the student reference and the scope of the coordinate fit (Appendix~\ref{sec:appendix-reference-controls}); replace the aligned target with learned projectors or unconstrained maps (Appendix~\ref{sec:appendix-interface-controls}); decompose the objective into endpoint and structural terms (Appendix~\ref{sec:appendix-objective-analysis}); sweep the structural weight and fit-set size (Appendix~\ref{sec:appendix-sensitivity-analysis}); and probe the mechanism behind the gain (Appendix~\ref{sec:appendix-mechanism}).

Unless stated otherwise, every run uses configuration~(c), the 15K corpus, batch size 128, five epochs, a rank-384 PCA reduction, the default objective with $\lambda_{H_0}=0.5$, and seeds 42, 43, and 44. We report the nine-task overall average together with the source and non-source averages defined in Appendix~\ref{sec:appendix-benchmarks}; error bars and $\pm$ give the standard deviation over seeds.

\subsection{Reduction and Coordinates}
\label{sec:appendix-reduction-analysis}

\begin{figure}[H]
    \centering
    \includegraphics{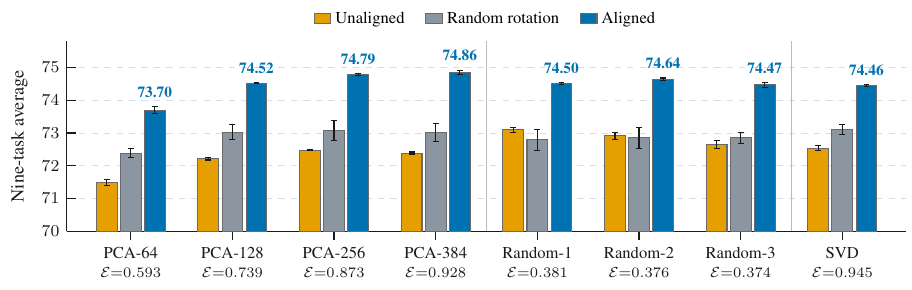}
    \caption{Reduction operators crossed with coordinate treatments. Tick labels give each reducer's retained energy $\mathcal E$; values are printed for aligned targets. Separators group the PCA ranks, the random subspaces, and uncentered SVD.}
    \label{fig:reduction-coordinates-full}
\end{figure}

\paragraph{Implementation Details.} Figure~\ref{fig:reduction-coordinates-full} crosses the two decisions isolated in Section~\ref{sec:formulation}. The reduction operator is rank-$k$ PCA with $k\in\{64,128,256,384\}$, one of three independent random 384-dimensional subspaces, or rank-384 uncentered SVD; rank-$k$ targets are zero-padded to width 384. Each reduction is then left unaligned, rotated by a fixed random rotation drawn uniformly from $O(d_S)$, or aligned to the student by the Procrustes fit with epoch-wise refresh. Retained energy is measured on the uncentered normalized cache as $\mathcal E(P)=\lVert TB\rVert_F^2/\lVert T\rVert_F^2$, where $B$ is an orthonormal basis of $\operatorname{span}(P)$.

\paragraph{Coordinates matter more than the reducer.} Aligned targets are best for every reducer and add $1.40$--$2.47$ points over the unaligned target. Once the targets are aligned, the five full-width reducers span only $0.40$ points ($74.46$--$74.86$). A random rotation, by contrast, is not a reliable improvement: it helps the PCA targets by up to $0.90$ points but lowers Random-1 by $0.31$. The gain therefore comes from the student-matched frame, not from rotating the reduced basis as such.

\paragraph{Retained energy does not predict the aligned score.} The random subspaces retain only $0.374$--$0.381$ of teacher energy yet reach $74.47$--$74.64$ after alignment, while uncentered SVD retains $0.945$ and reaches $74.46$. Within PCA, lowering the rank from $384$ to $64$ costs $1.16$ points after alignment. Rank-$d_S$ PCA remains the default because it leads the aligned column, but its $0.22$-point margin over the next-best full-width reducer is far smaller than the coordinate effect.

\subsection{Coordinate Reference and Scope}
\label{sec:appendix-reference-controls}
\label{sec:appendix-global-local-analysis}

\begin{figure}[H]
    \centering
    \includegraphics[width=\linewidth]{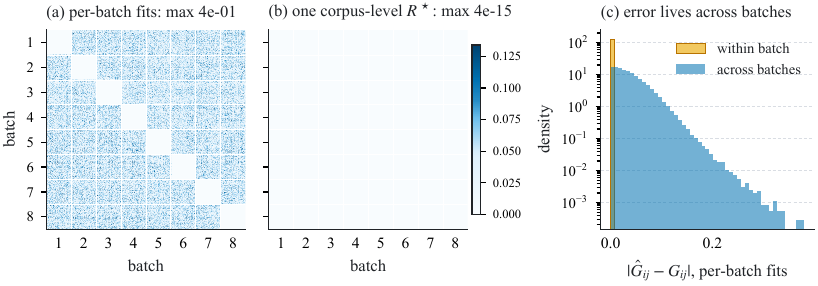}
    \caption{Gram-matrix change $|\hat G_{ij}-G_{ij}|$ on eight random minibatches of 128 examples. \textbf{(a)} Each minibatch receives its own Procrustes fit. \textbf{(b)} One corpus-level $R^\star$ is shared by all examples. \textbf{(c)} Distribution of the per-minibatch errors within and across minibatches.}
    \label{fig:mechanism-blockwise}
\end{figure}

\paragraph{Implementation Details.} Table~\ref{tab:coordinate-selection-controls-full} holds the rank-384 PCA representation fixed. Panel~(a) changes only the student embeddings used as the Procrustes reference: the matched student being trained, the matched student with its rows randomly permuted against the targets (shuffled correspondence), or an isotropic random point cloud of the same shape that carries no student information (unrelated). Panel~(b) keeps the matched reference and varies the scope and schedule of the fit: an independent fit on every minibatch, one corpus-level fit before training, the same fit with one refresh, or the default epoch-wise refresh. Figure~\ref{fig:mechanism-blockwise} measures how each scope changes the target Gram matrix on eight random minibatches of the pre-KD student.

\begin{table}[!ht]
    \caption{Coordinate-reference and fit-scope controls. $\Delta$ is the overall gain over the unaligned target in points. $^\dagger$The matched-student and epoch-wise rows are the same ORBIT-KD run. $^\ddagger$The initial-only row comes from the initial-fit sweep of Appendix~\ref{sec:appendix-mechanism}, which reports only the overall average.}
    \label{tab:coordinate-selection-controls-full}
    \tablebody
    \begin{tabular}{@{}lcccc@{}}
        \toprule
        Treatment & Source $\uparrow$ & Non-source $\uparrow$ & Overall $\uparrow$ & $\Delta$ \\
        \midrule
        \multicolumn{5}{@{}l}{\textit{Reference-free baselines}} \\
        \quad Unaligned
        & \meanstd{65.64}{0.04} & \meanstd{75.77}{0.06} & \meanstd{72.39}{0.03} & --- \\
        \quad Random rotation
        & \meanstd{66.82}{0.44} & \meanstd{76.11}{0.18} & \meanstd{73.01}{0.27} & $+0.62$ \\
        \midrule
        \multicolumn{5}{@{}l}{\textit{(a) Coordinate reference} {\footnotesize(corpus-level, epoch-wise)}} \\
        \quad Unrelated student
        & \meanstd{67.28}{0.47} & \meanstd{76.08}{0.06} & \meanstd{73.15}{0.20} & $+0.76$ \\
        \quad Shuffled correspondence
        & \meanstd{67.57}{0.36} & \meanstd{77.23}{0.20} & \meanstd{74.01}{0.21} & $+1.62$ \\
        \quad Matched student$^\dagger$
        & \meanstd{\tablebest{68.80}}{0.16} & \meanstd{\tablebest{77.89}}{0.01}
        & \meanstd{\tablebest{74.86}}{0.06} & $\mathbf{+2.47}$ \\
        \midrule
        \multicolumn{5}{@{}l}{\textit{(b) Fit scope and schedule} {\footnotesize(matched student)}} \\
        \quad Per-minibatch fits
        & \meanstd{65.75}{0.20} & \meanstd{76.19}{0.09} & \meanstd{72.71}{0.07} & $+0.32$ \\
        \quad Corpus-level, initial only
        & --$^\ddagger$ & --$^\ddagger$ & \meanstd{74.64}{0.02} & $+2.25$ \\
        \quad Corpus-level, one refresh
        & \meanstd{68.34}{0.02} & \meanstd{77.85}{0.03} & \meanstd{74.68}{0.01} & $+2.29$ \\
        \quad Corpus-level, epoch-wise$^\dagger$
        & \meanstd{\tablebest{68.80}}{0.16} & \meanstd{\tablebest{77.89}}{0.01}
        & \meanstd{\tablebest{74.86}}{0.06} & $\mathbf{+2.47}$ \\
        \bottomrule
    \end{tabular}
\end{table}

\paragraph{A matched reference gives the largest gain.} The matched student adds $2.47$ points over the unaligned target, shuffled correspondence adds $1.62$, and the unrelated reference adds $0.76$, barely above the $0.62$ of a random rotation: a Procrustes fit without student information is just another arbitrary orientation. Shuffling keeps the student's population-level statistics but breaks example pairing, so its intermediate score indicates that both population structure and example-level correspondence contribute. The gain is larger on source tasks ($+3.16$) than on non-source tasks ($+2.12$), but it is positive on both.

\paragraph{One global frame matters more than frequent refresh.} Independent minibatch fits reach only $72.71$, $1.93$ points below a single corpus-level fit ($74.64$); one refresh and the epoch-wise schedule add $0.04$ and $0.22$ over the initial fit. Figure~\ref{fig:mechanism-blockwise} shows why scope matters, as proved in Appendix~\ref{sec:proof-corpus-level}: minibatch fits preserve within-minibatch similarities to rounding error ($4\times10^{-15}$) but rotate minibatches differently, changing cross-minibatch similarities by a median of $0.03$ and up to $0.38$, whereas one shared $R^\star$ leaves the whole Gram matrix unchanged. Because later training minibatches mix examples across these boundaries, this inconsistency is a plausible cause of the deficit.

\begin{figure}[H]
    \centering
    \includegraphics[width=0.74\linewidth]{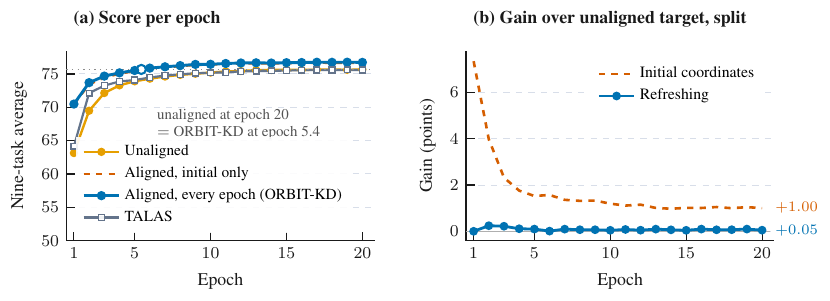}
    \caption{Twenty-epoch training with the complete ORBIT-KD objective. \textbf{(a)} Nine-task averages for unaligned, initial-only aligned, and epoch-wise aligned targets, and for TALAS. \textbf{(b)} Gains from the initial fit and epoch-wise refreshes.}
    \label{fig:long-horizon-resolution}
\end{figure}

\paragraph{The first fit does most of the work over longer training.} Figure~\ref{fig:long-horizon-resolution} trains each method for 20 epochs with its Table~\ref{tab:main-results} recipe and learning rate ($7\times10^{-5}$ for ORBIT-KD, $2\times10^{-5}$ for TALAS) and a cosine schedule over all 20 epochs, so its epoch-5 points differ from the five-epoch scores of Table~\ref{tab:main-results}. Under the complete objective, a single initial fit raises the epoch-20 score by $1.00$ point over the unaligned PCA target, whereas epoch-wise refreshes add only about $0.05$ more (Figure~\ref{fig:long-horizon-resolution}). Most of the benefit therefore comes from choosing the student's frame before training.

\begin{figure}[H]
    \centering
    \includegraphics[width=0.74\linewidth]{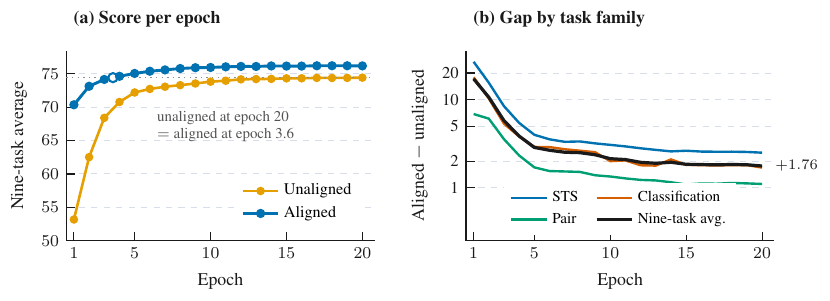}
    \caption{Twenty-epoch training with endpoint loss only. \textbf{(a)} Nine-task averages for unaligned and aligned targets. \textbf{(b)} Aligned-minus-unaligned gains by task family.}
    \label{fig:endpoint-long-horizon}
\end{figure}

\paragraph{The head start does not need $H_0$.} Figure~\ref{fig:endpoint-long-horizon} repeats the twenty-epoch comparison with the endpoint loss alone. The aligned student reaches the unaligned student's epoch-20 score by epoch~3.6 and still leads by $1.76$ points at epoch~20, with a positive gain in all three task families.

\label{sec:long-horizon-resolution}

\subsection{Learned Projectors and Map Constraints}
\label{sec:appendix-interface-controls}

\begin{figure}[H]
    \centering
    \begin{minipage}[b]{0.53\linewidth}
        \centering
        \includegraphics{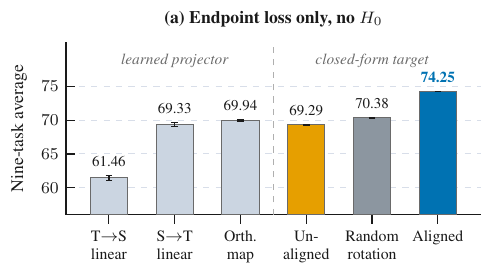}
    \end{minipage}\hfill
    \begin{minipage}[b]{0.45\linewidth}
        \centering
        {\footnotesize (b) Map constraint\par}
        \vspace{4pt}
        \footnotesize
        \setlength{\tabcolsep}{4pt}
        \begin{tabular}{@{}lcc@{}}
            \toprule
            & Orthogonal & Least squares \\
            \midrule
            Initial cosine & 0.65 & \textbf{0.99} \\
            Gram change & \textbf{0} & 1.86\,$\rightarrow$\,0.98 \\
            10-NN overlap & \textbf{100\%} & 24\%\,$\rightarrow$\,43\% \\
            Effective rank & \textbf{104.6} & 18.8 \\
            \midrule
            Overall, initial fit & \textbf{74.64} & 70.21 \\
            Overall, epoch-wise & \textbf{74.86} & 73.16 \\
            \bottomrule
        \end{tabular}
        \vspace{6pt}
    \end{minipage}
    \caption{Learned projectors and map constraints. \textbf{(a)} Learned projectors versus endpoint targets, all trained with the endpoint loss only (no $H_0$). \textbf{(b)} Orthogonal versus least-squares maps fitted to the matched student, with the complete objective; arrows give the value before and after epoch-wise refreshes.}
    \label{fig:interface-controls}
\end{figure}

\paragraph{Implementation Details.} Figure~\ref{fig:interface-controls} replaces the aligned target with less constrained maps. In panel~(a), every bar uses the endpoint loss only (no $H_0$), so learned maps and targets share one objective. The learned maps are bias-free and trained jointly with the student by AdamW at its learning rate and schedule: a teacher-to-student projector on the full-width teacher, a student-to-teacher projector, and an exactly orthogonal $d_S\times d_S$ map on the PCA target, each from PyTorch's default initialization (the identity for the orthogonal map). Table~\ref{tab:learned-projectors} also starts each map at $P_{\mathrm{PCA}}R^\star$ and adds a linear map with the soft orthogonality penalty $\lVert I-WW^\top\rVert_F^2$ of PointNet \citep{qi2017pointnet}. The targets are the unaligned PCA target, a random rotation of it, and the aligned target. Panel~(b) fits either an orthogonal Procrustes rotation or an unconstrained least-squares map to the matched student, once or every epoch, with the complete objective. Initial cosine is the mean cosine between targets and pre-KD student embeddings, Gram change the relative Frobenius change of the target Gram matrix, 10-NN overlap the fraction of ten-nearest-neighbor sets preserved, and effective rank is measured on training minibatches. The learned-projector and least-squares rows come from separate sweeps with the same settings.

\paragraph{Learned projectors underperform the aligned target.} Under the same endpoint-only objective, the teacher-to-student projector reaches only $61.46$, falling even below the unaligned PCA target ($69.29$). Meanwhile, the student-to-teacher projector ($69.33$) and the learned orthogonal map ($69.94$) are merely on par with it. Altogether, the three learned maps fall $4.31$--$12.79$ points below the aligned target ($74.25$). Table~\ref{tab:learned-projectors} shows why: starting the same maps at the Procrustes solution raises them by $3.8$--$11.1$ points, to $72.53$--$73.86$, so most of the deficit comes from the frame that training fails to find, not from the width mapping. Even then, however, every learned map still stays below the aligned target. A plausible reason is that a learned map lets the target drift with the student and thus absorbs part of the supervision, as the near-zero final endpoint loss of the teacher-to-student map indicates. A target computed in closed form, in contrast, supervises the student's own output directly.

\paragraph{Geometry preservation matters more than proximity.} Least squares starts much closer to the student (initial cosine $0.99$ versus $0.65$), yet trails the orthogonal map by $4.43$ points with an initial fit and $1.70$ after epoch-wise refreshes. It achieves that proximity by distorting the target: the Gram matrix changes by $1.86$ in relative norm, only $24\%$ of ten-nearest-neighbor sets survive, and effective minibatch rank falls from $104.6$ to $18.8$. Refreshing partly restores the geometry but not the score, which supports the design choice of aligning the frame while keeping the retained teacher geometry exact.

\subsection{Objective Decomposition}
\label{sec:appendix-objective-analysis}

\paragraph{Implementation Details.} Table~\ref{tab:component-ablation-full} crosses the endpoint target (none, unaligned PCA, or aligned) with a structural objective: the default $H_0$ loss, Gram matching (mean squared error between the off-diagonal within-batch cosine Gram matrices, in each model's own space or against the reduced target), the distance and angle terms of RKD \citep{park2019rkd}, or linear CKA \citep{kornblith2019cka}. Each structural term uses weight $0.5$, and all other settings follow the default configuration. The row without any loss keeps the training loop but provides no distillation signal, so it essentially recovers the pre-KD student.

\begin{table}[!ht]
    \caption{Endpoint-target and structural-objective ablation. $\Delta$ is the overall change in points relative to the aligned endpoint without a structural term (marked ref.). The default ORBIT-KD objective is marked $^\ast$.}
    \label{tab:component-ablation-full}
    \tablebody
    \begin{tabular}{@{}llcccc@{}}
        \toprule
        Endpoint target & Structural objective & Source $\uparrow$ & Non-source $\uparrow$
        & Overall $\uparrow$ & $\Delta$ \\
        \midrule
        \multirow{3}{*}{None}
        & None
        & \meanstd{41.61}{0.00} & \meanstd{58.19}{0.03} & \meanstd{52.66}{0.02} & $-21.59$ \\
        & Gram matching
        & \meanstd{59.58}{0.26} & \meanstd{70.53}{0.24} & \meanstd{66.88}{0.24} & $-7.37$ \\
        & $H_0$ connectivity
        & \meanstd{57.55}{0.47} & \meanstd{67.53}{0.60} & \meanstd{64.21}{0.48} & $-10.04$ \\
        \midrule
        \multirow{3}{*}{Unaligned PCA}
        & None
        & \meanstd{62.35}{0.22} & \meanstd{72.76}{0.04} & \meanstd{69.29}{0.07} & $-4.96$ \\
        & Gram matching
        & \meanstd{63.11}{0.16} & \meanstd{72.77}{0.03} & \meanstd{69.55}{0.05} & $-4.70$ \\
        & $H_0$ connectivity
        & \meanstd{65.64}{0.04} & \meanstd{75.77}{0.06} & \meanstd{72.39}{0.03} & $-1.86$ \\
        \midrule
        \multirow{6}{*}{Aligned PCA}
        & None
        & \meanstd{67.61}{0.09} & \meanstd{77.57}{0.06} & \meanstd{74.25}{0.01} & ref. \\
        & Gram matching, own spaces
        & \meanstd{67.64}{0.15} & \meanstd{76.94}{0.05} & \meanstd{73.84}{0.03} & $-0.41$ \\
        & Gram matching, reduced target
        & \meanstd{67.68}{0.10} & \meanstd{76.95}{0.04} & \meanstd{73.86}{0.02} & $-0.39$ \\
        & RKD distance + angle
        & \meanstd{67.96}{0.20} & \meanstd{77.41}{0.06} & \meanstd{74.26}{0.04} & $+0.01$ \\
        & Linear CKA
        & \meanstd{67.82}{0.25} & \meanstd{77.40}{0.07} & \meanstd{74.21}{0.11} & $-0.04$ \\
        & $H_0$ connectivity$^\ast$
        & \meanstd{\tablebest{68.80}}{0.16} & \meanstd{\tablebest{77.89}}{0.01} & \meanstd{\tablebest{74.86}}{0.06} & $\mathbf{+0.61}$ \\
        \bottomrule
    \end{tabular}
\end{table}

\paragraph{The aligned endpoint carries most of the gain.} $H_0$ alone reaches $64.21$, and the unaligned PCA endpoint reaches $69.29$. Aligning the same endpoint raises the score to $74.25$ without a structural term, a $4.96$-point gain, and adding the $H_0$ connectivity loss contributes a further $0.61$. The dominant improvement therefore comes from aligned endpoint supervision rather than from the auxiliary term.

\paragraph{$H_0$ is the only structural term that adds to the aligned endpoint.} The aligned targets already have the pairwise geometry of the reduced teacher (Proposition~\ref{prop:resolution-equivariance}), so Gram matching, RKD, and CKA, which prescribe pairwise relations, may add largely overlapping supervision; empirically, they do not improve on the endpoint-only score ($73.84$--$74.26$ versus $74.25$). $H_0$ constrains only the sorted merge scales of the minimum spanning tree, a coarser summary that does not compete with the endpoint, and adds $0.61$ points; it also helps the unaligned target ($+3.10$), but not enough to replace alignment ($72.39$ versus $74.25$ for the aligned endpoint alone).

\subsection{Sensitivity Analysis}
\label{sec:appendix-sensitivity-analysis}

\begin{figure}[H]
    \centering
    \includegraphics{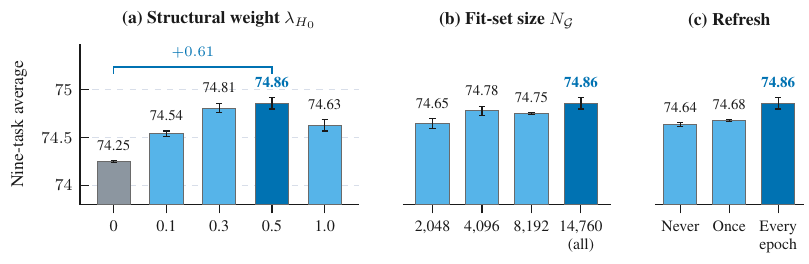}
    \caption{Sensitivity to \textbf{(a)} the structural weight $\lambda_{H_0}$, \textbf{(b)} the coordinate fit-set size $N_{\mathcal G}$, and \textbf{(c)} the refresh schedule. Dark bars mark the default; $\lambda_{H_0}=0$ is the endpoint-only objective.}
    \label{fig:sensitivity}
\end{figure}

\paragraph{Implementation Details.} Figure~\ref{fig:sensitivity} varies one factor at a time around the default. Panel~(a) sweeps the structural weight $\lambda_{H_0}\in\{0,0.1,0.3,0.5,1.0\}$. Panel~(b) fits the coordinate transformation on 2{,}048, 4{,}096, or 8{,}192 rows evenly spaced over the corpus, or on all 14{,}760; the same fit rows are reused by every refresh. Panel~(c) refreshes the fit never, once after epoch~3, or after every epoch. The default $\lambda_{H_0}$, fit-set size, and refresh schedule were selected on a validation split held out from the 15K corpus; the figure reports test scores.

\paragraph{ORBIT-KD is stable across practical settings.} Every positive structural weight from $0.1$ to $1.0$ improves over the endpoint-only objective, giving $74.54$--$74.86$, with the default $0.5$ at the top. The largest weight costs $0.23$ points, with the larger drop on source tasks ($-0.42$ versus $-0.14$), so the $H_0$ connectivity loss helps as a complement but should not dominate the endpoint loss.

\subsection{Mechanism Diagnostics}
\label{sec:appendix-mechanism}

\begin{figure}[!ht]
    \centering
    \includegraphics[width=\linewidth]{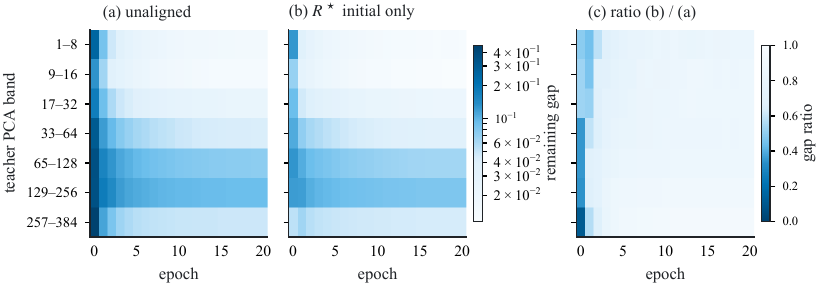}
    \caption{Remaining endpoint gap by teacher-PCA band over twenty epochs, with each student measured against the targets it was trained on. The residual $\boldsymbol{\tau}_i-\mathbf z_i$ is expressed in the teacher's PCA coordinates and its squared norm summed within each band. \textbf{(a)} Unaligned targets. \textbf{(b)} Targets aligned once by $R^\star$. \textbf{(c)} Ratio of (b) to (a); values below one mean that the aligned student is closer to its own targets in that band.}
    \label{fig:mechanism-spectral}
\end{figure}

\begin{figure}[H]
    \centering
    \includegraphics[width=\linewidth]{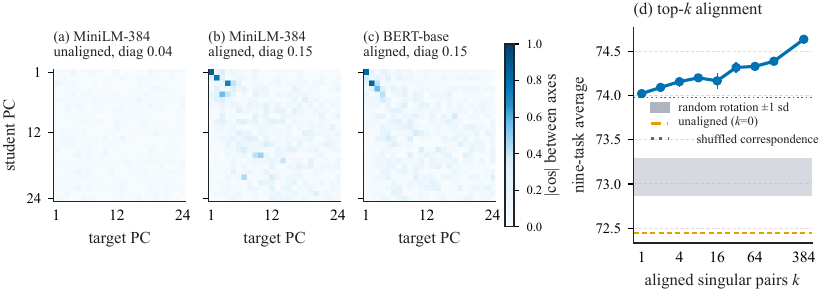}
    \caption{Principal-axis and partial alignment. \textbf{(a--c)} Absolute cosine between the top 24 principal axes of the pre-KD student and of its targets; titles give the mean diagonal. \textbf{(d)} Score when only the top $k$ singular pairs of $C$ are aligned ($k=0$: unaligned; $k=384$: $R^\star$).}
    \label{fig:mechanism-axes}
\end{figure}

\paragraph{Implementation Details.} Figure~\ref{fig:orbit-dose-response} in Section~\ref{sec:understanding-coordinate-resolution} and Figures~\ref{fig:mechanism-spectral} and~\ref{fig:mechanism-axes} probe why coordinate resolution helps, using the rank-384 PCA representation $Y$ and the pre-KD student embeddings $Z$ of the fit corpus. Panels computed from $Y$ and $Z$ alone involve no training. Panels reporting nine-task averages come from a separate five-epoch sweep in which every orthogonal target is fitted once at initialization (no refresh), with seeds 42, 43, and 44; its anchors were retrained for this analysis and agree with retrained copies to within $0.04$ points, so they may differ from the tables above by run-to-run noise. Figure~\ref{fig:mechanism-spectral} uses a twenty-epoch run with the complete objective and seed~42, and Figure~\ref{fig:mechanism-axes} adds BERT-base from configuration~(a).

\paragraph{The head start is spread across the spectrum.} Alignment lowers the initial gap in every band, by factors of $0.12$ to $0.53$, and most strongly in the low-variance bands where the unaligned target is furthest from the student (Figure~\ref{fig:mechanism-spectral}). Training closes much of both gaps within the first few epochs, but the aligned student stays closer to its targets in every band through epoch~20, with ratios between $0.83$ and $0.93$; its total gap falls from $0.69$ to $0.27$, compared with $2.03$ to $0.31$ without alignment. For both targets, the largest remaining residual lies in bands 65--256, so neither schedule fits the mid-spectrum completely within this budget.

\paragraph{Alignment matches the dominant axes first.} Before alignment, the target's principal axes are essentially unrelated to the student's; after alignment, the leading axes line up, raising the mean diagonal cosine from $0.04$ to $0.15$ for MiniLM-384 and from $0.03$ to $0.15$ for BERT-base (Figure~\ref{fig:mechanism-axes}). In the rank-$k$ sweep, which aligns only the top $k$ singular pairs of $C=Y^\top Z$ and keeps the complement as close to the unaligned target as orthogonality allows, aligning a single singular pair already raises the score from $72.44$ to $74.02$, matching shuffled correspondence ($73.98$), which likewise retains only population-level structure; the remaining $0.62$ points accumulate gradually up to full rank. On this anisotropic student the leading singular pair is close to the shared mean direction, so the largest single gain comes from matching that dominant direction, while the example-level correspondence exploited by the full $R^\star$ adds a smaller, distributed improvement.

\paragraph{Matching the mean direction recovers most of the gain, but not all.} Table~\ref{tab:mean-direction} replaces $R^\star$ with simpler treatments of the mean direction. With $\bar y$ and $\bar z$ the normalized mean rows of $Y$ and $Z$, the Householder reflection $I-2vv^\top/\lVert v\rVert^2$ with $v=\bar y-\bar z$ maps the mean target direction onto the mean student direction and, like $R^\star$, preserves $YY^\top$, whereas centering subtracts the teacher mean before projection without any rotation. The reflection matches rank-1 alignment and recovers most of the gain, but the full $R^\star$ adds a further $0.61$ points, and centering alone falls below the unaligned target.

\begin{table}[!ht]
    \caption{Simpler treatments of the mean direction (overall nine-task average). Every fitted alignment except the epoch-wise $R^\star$ is computed once at initialization.}
    \label{tab:mean-direction}
    \tablebody
    \begin{tabular}{@{}cccccc@{}}
        \toprule
        Unaligned & Centering & Mean direction & Rank-1 & $R^\star$, initial & $R^\star$, epoch-wise \\
        \midrule
        \meanstd{72.39}{0.03} & \meanstd{70.96}{0.07} & \meanstd{74.03}{0.05}
        & \meanstd{74.02}{0.03} & \meanstd{74.64}{0.02} & \meanstd{\tablebest{74.86}}{0.06} \\
        \bottomrule
    \end{tabular}
\end{table}

\paragraph{Student anisotropy alone does not explain the gain.} Table~\ref{tab:student-anisotropy} measures the anisotropy of each pretrained student. All four students exhibit substantial anisotropy, but none of these measures orders the alignment gains consistently. BERT-base and MiniLMv2-H768 have the same top-eigenvalue share ($0.153$) despite very different gains ($+2.96$ vs.\ $+0.77$). MiniLMv2-H384 and TinyBERT, which have similar widths, also have similar top shares and normalized participation ratios, yet their gains again differ substantially ($+2.47$ vs.\ $+4.69$). Thus, anisotropy by itself is insufficient to predict the benefit of alignment; we do not claim that anisotropy has no effect.

\begin{table}[!ht]
    \caption{Anisotropy of the pretrained students on the 15K corpus, computed from the embeddings used for the coordinate fit, and the gain from alignment (overall points, 15K). With $\lambda_i$ the eigenvalues of the covariance of the centered embeddings, the top share is $\lambda_1/\sum_i\lambda_i$, and the participation ratio $\mathrm{PR}=(\sum_i\lambda_i)^2/\sum_i\lambda_i^2$ is divided by $d_S$ so that students of different widths are comparable. TinyBERT-4L-312 is distilled from the configuration-(c) teacher.}
    \label{tab:student-anisotropy}
    \tablebody
    \begin{tabular}{@{}lccccc@{}}
        \toprule
        Student & $d_S$ & $\lVert\mathbb E[z]\rVert$ & Top share & PR$/d_S$ (\%) & Gain \\
        \midrule
        (a) BERT-base & 768 & 0.866 & 0.153 & 3.28 & $+2.96$ \\
        (b) MiniLMv2-H768 & 768 & 0.962 & 0.153 & 2.92 & $+0.77$ \\
        (c) MiniLMv2-H384 & 384 & 0.973 & 0.211 & 3.75 & $+2.47$ \\
        TinyBERT-4L-312 & 312 & 0.932 & 0.228 & 3.53 & $+4.69$ \\
        \bottomrule
    \end{tabular}
\end{table}

\FloatBarrier

\section{Additional Evaluation}
\label{sec:appendix-additional-evaluation}

\makeatletter
\setlength{\@fptop}{0pt}
\setlength{\@fpbot}{0pt plus 1fil}
\makeatother

This appendix reports six sets of experiments beyond the compact main-paper summaries. We give the full task-level results behind Table~\ref{tab:main-results} for the 15K corpus (Appendix~\ref{sec:appendix-full-results}) and the 100K corpus (Appendix~\ref{sec:appendix-full-results-100k}); distill multi-billion-parameter teachers into a much smaller student (Appendix~\ref{sec:appendix-large-capacity-gap}); replace the task-adapted corpus with general Wikipedia text (Appendix~\ref{sec:appendix-general-purpose-transfer}); evaluate retrieval (Appendix~\ref{sec:appendix-retrieval}); and give the complete per-step and end-to-end cost measurements (Appendix~\ref{sec:appendix-efficiency}). All experiments use the frozen-embedding protocol and metrics of Appendix~\ref{sec:appendix-benchmarks} and report mean $\pm$ standard deviation over seeds 42, 43, and 44.

\subsection{Task-Level Results on the 15K Corpus}
\label{sec:appendix-full-results}

\paragraph{Implementation Details.} Table~\ref{tab:main-results-15k-full} reports all nine metrics for the three teacher--student pairs specified in Appendix~\ref{sec:appendix-training-protocol}, trained on the 14{,}760-text corpus with the same settings. Each block also lists the undistilled teacher and the pre-KD student as reference points; source, non-source, and overall averages follow Appendix~\ref{sec:appendix-benchmarks}.

\begin{table}[!htbp]
    \caption{Nine-task results on the 15K distillation corpus. Distilled students report mean $\pm$ standard deviation over three seeds; best and second-best results are bold and underlined. ORBIT-KD uses $\lambda_{H_0}=0.5$.}
    \label{tab:main-results-15k-full}
    \fulltablebody
    \begin{tabular*}{\linewidth}{@{\extracolsep{\fill}}lcccccccccccc@{}}
        \toprule
        & \multicolumn{3}{c}{Classification (F1)}
        & \multicolumn{3}{c}{Pair Classification (AP)}
        & \multicolumn{3}{c}{STS (Spearman)}
        & \multicolumn{3}{c}{Averages} \\
        \cmidrule(lr){2-4}\cmidrule(lr){5-7}\cmidrule(lr){8-10}\cmidrule(lr){11-13}
        Method & Banking77 & Tweet & Emotion & MRPC & SciTail & WiC
        & SICK & STS12 & STS-B & Src & Non-src & All \\
        \midrule
        \multicolumn{13}{@{}c}{\textit{(a) Qwen3-Embedding-4B $\rightarrow$ BERT-base (109M)}} \\
        \midrule
        Teacher
        & 93.26 & 71.04 & 69.08 & 84.80 & 91.77 & 66.79
        & 83.43 & 82.55 & 86.87 & 74.25 & 84.48 & 81.07 \\
        Student (pre-KD)
        & 84.33 & 67.08 & 47.79 & 77.36 & 67.74 & 59.22
        & 42.43 & 21.54 & 20.29 & 42.43 & 60.08 & 54.20 \\
        \midrule
        RKD
        & \meanstdstacked{89.76}{0.11} & \meanstdstacked{70.90}{0.31} & \meanstdstacked{59.98}{0.05}
        & \meanstdstacked{81.94}{0.26} & \meanstdstacked{75.59}{0.13} & \meanstdstacked{69.02}{0.18}
        & \meanstdstacked{72.93}{0.07} & \meanstdstacked{67.84}{0.18} & \meanstdstacked{73.72}{0.08}
        & \meanstdstacked{67.57}{0.05} & \meanstdstacked{76.49}{0.07} & \meanstdstacked{73.52}{0.06} \\
        Jasper
        & \meanstdstacked{88.48}{0.30} & \meanstdstacked{68.94}{0.17} & \meanstdstacked{53.69}{0.50}
        & \meanstdstacked{83.95}{0.10} & \meanstdstacked{75.39}{0.54} & \meanstdstacked{\tablebest{71.93}}{0.09}
        & \meanstdstacked{69.87}{0.64} & \meanstdstacked{64.39}{0.21} & \meanstdstacked{70.86}{0.36}
        & \meanstdstacked{65.49}{0.17} & \meanstdstacked{75.17}{0.13} & \meanstdstacked{71.95}{0.06} \\
        CDM
        & \meanstdstacked{88.13}{0.23} & \meanstdstacked{69.03}{0.20} & \meanstdstacked{52.83}{0.50}
        & \meanstdstacked{83.00}{0.06} & \meanstdstacked{77.10}{0.27} & \meanstdstacked{71.84}{0.09}
        & \meanstdstacked{67.89}{0.37} & \meanstdstacked{61.06}{0.37} & \meanstdstacked{69.19}{0.42}
        & \meanstdstacked{64.62}{0.28} & \meanstdstacked{74.37}{0.12} & \meanstdstacked{71.12}{0.18} \\
        DSKD
        & \meanstdstacked{87.97}{0.16} & \meanstdstacked{68.90}{0.28} & \meanstdstacked{53.07}{0.31}
        & \meanstdstacked{83.03}{0.15} & \meanstdstacked{76.98}{0.59} & \meanstdstacked{\tablesecond{71.86}}{0.08}
        & \meanstdstacked{67.77}{0.66} & \meanstdstacked{61.11}{0.26} & \meanstdstacked{69.55}{0.12}
        & \meanstdstacked{64.83}{0.12} & \meanstdstacked{74.29}{0.14} & \meanstdstacked{71.14}{0.10} \\
        EMO
        & \meanstdstacked{86.89}{0.07} & \meanstdstacked{68.99}{0.11} & \meanstdstacked{52.02}{1.09}
        & \meanstdstacked{79.74}{0.12} & \meanstdstacked{76.37}{0.35} & \meanstdstacked{69.62}{0.16}
        & \meanstdstacked{67.89}{0.09} & \meanstdstacked{56.46}{0.47} & \meanstdstacked{64.54}{0.50}
        & \meanstdstacked{62.06}{0.49} & \meanstdstacked{72.72}{0.15} & \meanstdstacked{69.17}{0.24} \\
        Bhattarai et al.
        & \meanstdstacked{\tablebest{90.74}}{0.05} & \meanstdstacked{72.52}{0.52} & \meanstdstacked{67.46}{0.95}
        & \meanstdstacked{83.76}{0.35} & \meanstdstacked{76.56}{0.47} & \meanstdstacked{66.41}{0.06}
        & \meanstdstacked{76.59}{0.40} & \meanstdstacked{\tablesecond{72.22}}{0.52} & \meanstdstacked{74.72}{0.23}
        & \meanstdstacked{69.53}{0.38} & \meanstdstacked{78.73}{0.34} & \meanstdstacked{75.66}{0.34} \\
        TALAS
        & \meanstdstacked{90.53}{0.09} & \meanstdstacked{\tablesecond{73.77}}{0.21} & \meanstdstacked{\tablesecond{68.47}}{0.34}
        & \meanstdstacked{\tablebest{85.38}}{0.05} & \meanstdstacked{\tablebest{81.83}}{0.21} & \meanstdstacked{69.59}{0.14}
        & \meanstdstacked{\tablesecond{76.79}}{0.06} & \meanstdstacked{70.79}{0.19} & \meanstdstacked{\tablebest{78.50}}{0.08}
        & \meanstdstacked{\tablebest{72.19}}{0.07} & \meanstdstacked{\tablesecond{79.85}}{0.07} & \meanstdstacked{\tablesecond{77.29}}{0.04} \\
        \midrule
        \tablebest{ORBIT-KD}
        & \meanstdstacked{\tablesecond{90.60}}{0.21} & \meanstdstacked{\tablebest{73.86}}{0.10} & \meanstdstacked{\tablebest{69.48}}{0.22}
        & \meanstdstacked{\tablesecond{85.31}}{0.11} & \meanstdstacked{\tablesecond{80.23}}{0.13} & \meanstdstacked{68.19}{0.12}
        & \meanstdstacked{\tablebest{77.80}}{0.14} & \meanstdstacked{\tablebest{75.15}}{0.07} & \meanstdstacked{\tablesecond{78.44}}{0.16}
        & \meanstdstacked{\tablesecond{72.04}}{0.08} & \meanstdstacked{\tablebest{80.49}}{0.03} & \meanstdstacked{\tablebest{77.67}}{0.03} \\
        \midrule
        \multicolumn{13}{@{}c}{\textit{(b) BGE-M3 $\rightarrow$ MiniLMv2-H768 (66M)}} \\
        \midrule
        Teacher
        & 93.49 & 73.75 & 69.03 & 85.80 & 91.87 & 61.46
        & 79.18 & 78.74 & 84.86 & 71.78 & 83.81 & 79.80 \\
        Student (pre-KD)
        & 81.18 & 71.30 & 48.85 & 79.66 & 65.06 & 60.89
        & 49.46 & 26.76 & 24.12 & 44.62 & 62.24 & 56.36 \\
        \midrule
        RKD
        & \meanstdstacked{89.14}{0.09} & \meanstdstacked{73.29}{0.09} & \meanstdstacked{62.23}{0.27}
        & \meanstdstacked{84.35}{0.06} & \meanstdstacked{78.74}{0.11} & \meanstdstacked{65.02}{0.10}
        & \meanstdstacked{73.20}{0.19} & \meanstdstacked{65.02}{0.29} & \meanstdstacked{71.97}{0.38}
        & \meanstdstacked{66.41}{0.07} & \meanstdstacked{77.29}{0.06} & \meanstdstacked{73.66}{0.04} \\
        Jasper
        & \meanstdstacked{86.82}{0.28} & \meanstdstacked{70.06}{0.12} & \meanstdstacked{56.61}{0.74}
        & \meanstdstacked{83.02}{0.12} & \meanstdstacked{74.63}{0.12} & \meanstdstacked{\tablebest{69.72}}{0.05}
        & \meanstdstacked{69.08}{0.20} & \meanstdstacked{63.14}{0.28} & \meanstdstacked{67.10}{0.10}
        & \meanstdstacked{64.47}{0.27} & \meanstdstacked{74.46}{0.05} & \meanstdstacked{71.13}{0.11} \\
        CDM
        & \meanstdstacked{87.82}{0.19} & \meanstdstacked{69.99}{0.09} & \meanstdstacked{58.32}{0.51}
        & \meanstdstacked{83.44}{0.07} & \meanstdstacked{75.56}{0.40} & \meanstdstacked{\tablesecond{69.70}}{0.02}
        & \meanstdstacked{65.93}{0.16} & \meanstdstacked{60.84}{0.34} & \meanstdstacked{65.31}{0.15}
        & \meanstdstacked{64.45}{0.13} & \meanstdstacked{73.93}{0.06} & \meanstdstacked{70.77}{0.02} \\
        DSKD
        & \meanstdstacked{87.70}{0.16} & \meanstdstacked{70.35}{0.32} & \meanstdstacked{59.71}{0.61}
        & \meanstdstacked{82.99}{0.18} & \meanstdstacked{75.58}{0.12} & \meanstdstacked{69.59}{0.04}
        & \meanstdstacked{65.36}{0.37} & \meanstdstacked{61.21}{0.31} & \meanstdstacked{65.02}{0.18}
        & \meanstdstacked{64.77}{0.27} & \meanstdstacked{73.87}{0.10} & \meanstdstacked{70.83}{0.11} \\
        EMO
        & \meanstdstacked{87.54}{0.18} & \meanstdstacked{71.03}{0.14} & \meanstdstacked{58.52}{0.30}
        & \meanstdstacked{82.46}{0.18} & \meanstdstacked{74.73}{0.58} & \meanstdstacked{69.20}{0.22}
        & \meanstdstacked{64.71}{0.55} & \meanstdstacked{56.89}{0.27} & \meanstdstacked{61.25}{0.03}
        & \meanstdstacked{62.99}{0.19} & \meanstdstacked{72.89}{0.10} & \meanstdstacked{69.59}{0.12} \\
        Bhattarai et al.
        & \meanstdstacked{\tablesecond{90.12}}{0.17} & \meanstdstacked{\tablesecond{74.26}}{0.18} & \meanstdstacked{\tablesecond{64.39}}{0.34}
        & \meanstdstacked{85.53}{0.08} & \meanstdstacked{80.07}{0.13} & \meanstdstacked{63.54}{0.09}
        & \meanstdstacked{\tablesecond{75.50}}{0.07} & \meanstdstacked{66.62}{0.03} & \meanstdstacked{73.32}{0.14}
        & \meanstdstacked{67.08}{0.12} & \meanstdstacked{78.68}{0.03} & \meanstdstacked{74.82}{0.02} \\
        TALAS
        & \meanstdstacked{89.83}{0.09} & \meanstdstacked{\tablebest{74.70}}{0.09} & \meanstdstacked{61.65}{0.23}
        & \meanstdstacked{\tablebest{86.62}}{0.05} & \meanstdstacked{\tablesecond{80.85}}{0.22} & \meanstdstacked{66.72}{0.07}
        & \meanstdstacked{75.40}{0.10} & \meanstdstacked{\tablesecond{67.08}}{0.31} & \meanstdstacked{\tablesecond{77.08}}{0.01}
        & \meanstdstacked{\tablesecond{68.48}}{0.07} & \meanstdstacked{\tablesecond{79.08}}{0.08} & \meanstdstacked{\tablesecond{75.55}}{0.06} \\
        \midrule
        \tablebest{ORBIT-KD}
        & \meanstdstacked{\tablebest{90.17}}{0.05} & \meanstdstacked{73.74}{0.24} & \meanstdstacked{\tablebest{64.83}}{0.72}
        & \meanstdstacked{\tablesecond{86.42}}{0.09} & \meanstdstacked{\tablebest{80.97}}{0.08} & \meanstdstacked{65.47}{0.09}
        & \meanstdstacked{\tablebest{76.77}}{0.03} & \meanstdstacked{\tablebest{68.27}}{0.04} & \meanstdstacked{\tablebest{77.63}}{0.12}
        & \meanstdstacked{\tablebest{69.31}}{0.21} & \meanstdstacked{\tablebest{79.39}}{0.06} & \meanstdstacked{\tablebest{76.03}}{0.11} \\
        \midrule
        \multicolumn{13}{@{}c}{\textit{(c) Qwen3-Embedding-0.6B $\rightarrow$ MiniLMv2-H384 (22M)}} \\
        \midrule
        Teacher
        & 92.51 & 71.28 & 65.80 & 83.38 & 90.09 & 66.84
        & 80.65 & 77.11 & 84.59 & 72.41 & 82.50 & 79.14 \\
        Student (pre-KD)
        & 67.03 & 69.45 & 42.90 & 78.39 & 64.55 & 59.58
        & 47.60 & 21.96 & 22.08 & 41.52 & 58.16 & 52.62 \\
        \midrule
        RKD
        & \meanstdstacked{86.76}{0.07} & \meanstdstacked{69.87}{0.21} & \meanstdstacked{56.31}{0.35}
        & \meanstdstacked{81.70}{0.03} & \meanstdstacked{76.03}{0.20} & \meanstdstacked{\tablesecond{68.56}}{0.22}
        & \meanstdstacked{69.21}{0.18} & \meanstdstacked{64.26}{0.19} & \meanstdstacked{70.25}{0.21}
        & \meanstdstacked{65.04}{0.20} & \meanstdstacked{74.64}{0.09} & \meanstdstacked{71.44}{0.10} \\
        Jasper
        & \meanstdstacked{84.04}{0.04} & \meanstdstacked{68.73}{0.44} & \meanstdstacked{52.41}{0.28}
        & \meanstdstacked{81.50}{0.12} & \meanstdstacked{72.26}{0.32} & \meanstdstacked{\tablebest{68.65}}{0.16}
        & \meanstdstacked{64.64}{0.19} & \meanstdstacked{60.59}{0.12} & \meanstdstacked{64.27}{0.20}
        & \meanstdstacked{61.78}{0.13} & \meanstdstacked{71.96}{0.13} & \meanstdstacked{68.57}{0.10} \\
        CDM
        & \meanstdstacked{84.74}{0.21} & \meanstdstacked{69.52}{0.20} & \meanstdstacked{53.76}{0.95}
        & \meanstdstacked{81.15}{0.14} & \meanstdstacked{72.86}{0.30} & \meanstdstacked{68.29}{0.11}
        & \meanstdstacked{63.98}{0.36} & \meanstdstacked{60.43}{0.22} & \meanstdstacked{63.52}{0.24}
        & \meanstdstacked{61.86}{0.43} & \meanstdstacked{72.11}{0.19} & \meanstdstacked{68.69}{0.27} \\
        DSKD
        & \meanstdstacked{84.76}{0.10} & \meanstdstacked{69.56}{0.20} & \meanstdstacked{53.14}{0.29}
        & \meanstdstacked{81.15}{0.01} & \meanstdstacked{72.81}{0.09} & \meanstdstacked{68.33}{0.04}
        & \meanstdstacked{63.78}{0.06} & \meanstdstacked{60.24}{0.19} & \meanstdstacked{63.53}{0.18}
        & \meanstdstacked{61.67}{0.03} & \meanstdstacked{72.05}{0.06} & \meanstdstacked{68.59}{0.04} \\
        EMO
        & \meanstdstacked{83.54}{0.31} & \meanstdstacked{69.31}{0.06} & \meanstdstacked{54.48}{0.27}
        & \meanstdstacked{80.87}{0.13} & \meanstdstacked{72.00}{0.16} & \meanstdstacked{67.89}{0.09}
        & \meanstdstacked{62.19}{0.16} & \meanstdstacked{57.04}{0.17} & \meanstdstacked{61.24}{0.23}
        & \meanstdstacked{61.20}{0.09} & \meanstdstacked{70.82}{0.07} & \meanstdstacked{67.62}{0.02} \\
        Bhattarai et al.
        & \meanstdstacked{\tablebest{87.97}}{0.02} & \meanstdstacked{\tablesecond{72.00}}{0.22} & \meanstdstacked{\tablesecond{61.54}}{0.17}
        & \meanstdstacked{83.26}{0.16} & \meanstdstacked{\tablesecond{79.41}}{0.19} & \meanstdstacked{66.80}{0.11}
        & \meanstdstacked{70.06}{0.04} & \meanstdstacked{67.16}{0.19} & \meanstdstacked{71.12}{0.09}
        & \meanstdstacked{\tablesecond{66.49}}{0.09} & \meanstdstacked{76.64}{0.06} & \meanstdstacked{\tablesecond{73.26}}{0.03} \\
        TALAS
        & \meanstdstacked{86.39}{0.13} & \meanstdstacked{71.81}{0.11} & \meanstdstacked{58.40}{0.30}
        & \meanstdstacked{\tablebest{84.25}}{0.03} & \meanstdstacked{79.29}{0.11} & \meanstdstacked{66.82}{0.02}
        & \meanstdstacked{\tablesecond{70.42}}{0.10} & \meanstdstacked{\tablesecond{68.08}}{0.22} & \meanstdstacked{\tablesecond{73.34}}{0.10}
        & \meanstdstacked{66.19}{0.11} & \meanstdstacked{\tablesecond{76.71}}{0.04} & \meanstdstacked{73.20}{0.06} \\
        \midrule
        \tablebest{ORBIT-KD}
        & \meanstdstacked{\tablesecond{87.77}}{0.07} & \meanstdstacked{\tablebest{72.30}}{0.19} & \meanstdstacked{\tablebest{63.45}}{0.43}
        & \meanstdstacked{\tablesecond{84.19}}{0.03} & \meanstdstacked{\tablebest{81.56}}{0.16} & \meanstdstacked{68.17}{0.05}
        & \meanstdstacked{\tablebest{72.59}}{0.03} & \meanstdstacked{\tablebest{68.91}}{0.03} & \meanstdstacked{\tablebest{74.79}}{0.05}
        & \meanstdstacked{\tablebest{68.80}}{0.16} & \meanstdstacked{\tablebest{77.89}}{0.01} & \meanstdstacked{\tablebest{74.86}}{0.06} \\
        \bottomrule
    \end{tabular*}
\end{table}

\paragraph{The tightest bottleneck shows the broadest gain.} For the 22M student in configuration (c), ORBIT-KD outperforms TALAS on eight of nine tasks; TALAS is higher only on MRPC. The task-level ordering varies for the other pairs: TALAS is higher on MRPC, SciTail, WiC, and STS-B in configuration (a), and on Tweet, MRPC, and WiC in configuration (b). Nevertheless, ORBIT-KD has the highest nine-task average in all three configurations. The Procrustes-distance loss of \citet{bhattarai2025knowledge} is the closest baseline for the 22M student: it leads on Banking77, while ORBIT-KD is higher on the other eight tasks and $1.60$ points higher overall.

\subsection{Task-Level Results on the 100K Corpus}
\label{sec:appendix-full-results-100k}

\paragraph{Implementation Details.} Table~\ref{tab:main-results-100k} repeats the comparison on the 102{,}361-text corpus drawn from the training splits of all nine benchmarks (Table~\ref{tab:training-data}). Models, hyperparameters, and evaluation are unchanged; ORBIT-KD fits its rotation on a fixed subset of 16{,}384 evenly spaced rows. Because this corpus changes both size and task coverage, it is not an isolated data-scaling test.

\begin{table}[!htbp]
    \caption{Nine-task results with the 100K distillation corpus. Distilled students report mean $\pm$ standard deviation over three seeds; best and second-best results are bold and underlined.}
    \label{tab:main-results-100k}
    \fulltablebody
    \begin{tabular*}{\linewidth}{@{\extracolsep{\fill}}lcccccccccc@{}}
        \toprule
        & \multicolumn{3}{c}{Classification (F1)}
        & \multicolumn{3}{c}{Pair Classification (AP)}
        & \multicolumn{3}{c}{STS (Spearman)}
        & \\
        \cmidrule(lr){2-4}\cmidrule(lr){5-7}\cmidrule(lr){8-10}
        Method
        & Banking77
        & Tweet
        & Emotion
        & MRPC
        & SciTail
        & WiC
        & SICK
        & STS12
        & STS-B
        & Avg. \\
        \midrule
        \multicolumn{11}{@{}c}{\textit{(a) Qwen3-Embedding-4B $\rightarrow$ BERT-base (109M)}} \\
        \midrule
        Teacher
        & 93.26
        & 71.04
        & 69.08
        & 84.80
        & 91.77
        & 66.79
        & 83.43
        & 82.55
        & 86.87
        & 81.07 \\
        Student (pre-KD)
        & 84.33
        & 67.08
        & 47.79
        & 77.36
        & 67.74
        & 59.22
        & 42.43
        & 21.54
        & 20.29
        & 54.20 \\
        \midrule
        RKD
        & \meanstdstacked{92.23}{0.15}
        & \meanstdstacked{71.96}{0.18}
        & \meanstdstacked{63.79}{0.40}
        & \meanstdstacked{85.00}{0.04}
        & \meanstdstacked{80.27}{0.38}
        & \meanstdstacked{66.31}{0.10}
        & \meanstdstacked{79.32}{0.02}
        & \meanstdstacked{71.72}{0.16}
        & \meanstdstacked{77.70}{0.20}
        & \meanstdstacked{76.48}{0.04} \\
        Jasper
        & \meanstdstacked{90.02}{0.15}
        & \meanstdstacked{71.90}{0.22}
        & \meanstdstacked{60.14}{0.45}
        & \meanstdstacked{\tablesecond{85.96}}{0.05}
        & \meanstdstacked{78.82}{0.27}
        & \meanstdstacked{\tablesecond{69.93}}{0.13}
        & \meanstdstacked{76.53}{0.23}
        & \meanstdstacked{69.79}{0.12}
        & \meanstdstacked{77.22}{0.16}
        & \meanstdstacked{75.59}{0.10} \\
        CDM
        & \meanstdstacked{89.16}{0.04}
        & \meanstdstacked{69.63}{0.23}
        & \meanstdstacked{53.74}{0.13}
        & \meanstdstacked{85.57}{0.08}
        & \meanstdstacked{71.22}{0.19}
        & \meanstdstacked{\tablebest{70.04}}{0.05}
        & \meanstdstacked{71.26}{0.29}
        & \meanstdstacked{66.97}{0.21}
        & \meanstdstacked{73.69}{0.38}
        & \meanstdstacked{72.36}{0.13} \\
        DSKD
        & \meanstdstacked{88.87}{0.07}
        & \meanstdstacked{69.05}{0.09}
        & \meanstdstacked{54.02}{0.56}
        & \meanstdstacked{85.90}{0.05}
        & \meanstdstacked{70.02}{0.31}
        & \meanstdstacked{69.63}{0.21}
        & \meanstdstacked{71.07}{0.10}
        & \meanstdstacked{66.52}{0.17}
        & \meanstdstacked{73.52}{0.01}
        & \meanstdstacked{72.07}{0.03} \\
        EMO
        & \meanstdstacked{84.96}{0.84}
        & \meanstdstacked{68.93}{0.65}
        & \meanstdstacked{54.80}{1.52}
        & \meanstdstacked{85.05}{0.04}
        & \meanstdstacked{65.75}{0.22}
        & \meanstdstacked{68.80}{0.13}
        & \meanstdstacked{62.00}{2.71}
        & \meanstdstacked{61.75}{1.85}
        & \meanstdstacked{69.54}{0.37}
        & \meanstdstacked{69.07}{0.89} \\
        Bhattarai et al.
        & \meanstdstacked{\tablesecond{93.29}}{0.14}
        & \meanstdstacked{\tablesecond{74.30}}{0.55}
        & \meanstdstacked{70.80}{1.03}
        & \meanstdstacked{84.96}{0.18}
        & \meanstdstacked{85.22}{0.29}
        & \meanstdstacked{65.36}{0.07}
        & \meanstdstacked{\tablesecond{81.28}}{0.28}
        & \meanstdstacked{74.31}{0.15}
        & \meanstdstacked{78.87}{0.24}
        & \meanstdstacked{78.71}{0.28} \\
        TALAS
        & \meanstdstacked{93.12}{0.13}
        & \meanstdstacked{\tablebest{74.67}}{0.38}
        & \meanstdstacked{\tablesecond{71.42}}{0.26}
        & \meanstdstacked{\tablebest{86.30}}{0.01}
        & \meanstdstacked{\tablesecond{87.06}}{0.12}
        & \meanstdstacked{68.09}{0.02}
        & \meanstdstacked{80.29}{0.03}
        & \meanstdstacked{\tablesecond{76.34}}{0.01}
        & \meanstdstacked{\tablesecond{82.26}}{0.05}
        & \meanstdstacked{\tablesecond{79.95}}{0.08} \\
        \midrule
        \tablebest{ORBIT-KD}
        & \meanstdstacked{\tablebest{93.47}}{0.12}
        & \meanstdstacked{74.18}{0.25}
        & \meanstdstacked{\tablebest{72.50}}{0.47}
        & \meanstdstacked{85.45}{0.08}
        & \meanstdstacked{\tablebest{87.24}}{0.12}
        & \meanstdstacked{66.57}{0.08}
        & \meanstdstacked{\tablebest{81.85}}{0.06}
        & \meanstdstacked{\tablebest{76.40}}{0.07}
        & \meanstdstacked{\tablebest{82.52}}{0.08}
        & \meanstdstacked{\tablebest{80.02}}{0.03} \\
        \midrule
        \multicolumn{11}{@{}c}{\textit{(b) BGE-M3 $\rightarrow$ MiniLMv2-H768 (66M)}} \\
        \midrule
        Teacher
        & 93.49
        & 73.75
        & 69.03
        & 85.80
        & 91.87
        & 61.46
        & 79.18
        & 78.74
        & 84.86
        & 79.80 \\
        Student (pre-KD)
        & 81.18
        & 71.30
        & 48.85
        & 79.66
        & 65.06
        & 60.89
        & 49.46
        & 26.76
        & 24.12
        & 56.36 \\
        \midrule
        RKD
        & \meanstdstacked{91.68}{0.06}
        & \meanstdstacked{74.57}{0.40}
        & \meanstdstacked{62.45}{0.75}
        & \meanstdstacked{85.81}{0.08}
        & \meanstdstacked{79.81}{0.17}
        & \meanstdstacked{63.57}{0.13}
        & \meanstdstacked{76.91}{0.05}
        & \meanstdstacked{69.54}{0.11}
        & \meanstdstacked{75.56}{0.09}
        & \meanstdstacked{75.54}{0.10} \\
        Jasper
        & \meanstdstacked{88.72}{0.41}
        & \meanstdstacked{73.43}{0.23}
        & \meanstdstacked{61.63}{0.29}
        & \meanstdstacked{86.39}{0.08}
        & \meanstdstacked{74.13}{0.31}
        & \meanstdstacked{\tablesecond{66.98}}{0.27}
        & \meanstdstacked{73.32}{0.07}
        & \meanstdstacked{68.30}{0.12}
        & \meanstdstacked{72.66}{0.14}
        & \meanstdstacked{73.95}{0.04} \\
        CDM
        & \meanstdstacked{87.64}{0.23}
        & \meanstdstacked{70.82}{0.14}
        & \meanstdstacked{56.37}{0.57}
        & \meanstdstacked{85.67}{0.08}
        & \meanstdstacked{67.69}{0.23}
        & \meanstdstacked{66.89}{0.20}
        & \meanstdstacked{70.15}{0.48}
        & \meanstdstacked{66.68}{0.26}
        & \meanstdstacked{69.49}{0.15}
        & \meanstdstacked{71.27}{0.10} \\
        DSKD
        & \meanstdstacked{86.69}{0.38}
        & \meanstdstacked{69.76}{0.22}
        & \meanstdstacked{56.98}{0.39}
        & \meanstdstacked{84.92}{0.07}
        & \meanstdstacked{66.75}{0.17}
        & \meanstdstacked{\tablebest{67.23}}{0.10}
        & \meanstdstacked{68.26}{0.45}
        & \meanstdstacked{66.28}{0.02}
        & \meanstdstacked{68.31}{0.35}
        & \meanstdstacked{70.58}{0.10} \\
        EMO
        & \meanstdstacked{87.17}{0.59}
        & \meanstdstacked{71.07}{0.22}
        & \meanstdstacked{59.32}{0.02}
        & \meanstdstacked{84.25}{0.41}
        & \meanstdstacked{67.89}{0.92}
        & \meanstdstacked{66.09}{0.18}
        & \meanstdstacked{69.04}{0.38}
        & \meanstdstacked{62.26}{1.77}
        & \meanstdstacked{66.47}{0.40}
        & \meanstdstacked{70.40}{0.35} \\
        Bhattarai et al.
        & \meanstdstacked{\tablebest{92.83}}{0.03}
        & \meanstdstacked{74.99}{0.27}
        & \meanstdstacked{\tablebest{65.97}}{0.25}
        & \meanstdstacked{85.84}{0.03}
        & \meanstdstacked{\tablesecond{85.71}}{0.10}
        & \meanstdstacked{62.51}{0.07}
        & \meanstdstacked{77.85}{0.11}
        & \meanstdstacked{70.32}{0.07}
        & \meanstdstacked{76.55}{0.08}
        & \meanstdstacked{76.95}{0.09} \\
        TALAS
        & \meanstdstacked{92.44}{0.10}
        & \meanstdstacked{\tablesecond{75.58}}{0.15}
        & \meanstdstacked{65.13}{0.21}
        & \meanstdstacked{\tablebest{87.09}}{0.09}
        & \meanstdstacked{85.39}{0.14}
        & \meanstdstacked{64.39}{0.12}
        & \meanstdstacked{\tablesecond{78.14}}{0.06}
        & \meanstdstacked{\tablesecond{72.56}}{0.13}
        & \meanstdstacked{\tablebest{81.03}}{0.05}
        & \meanstdstacked{\tablesecond{77.97}}{0.03} \\
        \midrule
        \tablebest{ORBIT-KD}
        & \meanstdstacked{\tablesecond{92.56}}{0.04}
        & \meanstdstacked{\tablebest{76.30}}{0.31}
        & \meanstdstacked{\tablesecond{65.62}}{0.29}
        & \meanstdstacked{\tablesecond{86.58}}{0.05}
        & \meanstdstacked{\tablebest{87.20}}{0.06}
        & \meanstdstacked{63.43}{0.02}
        & \meanstdstacked{\tablebest{79.23}}{0.03}
        & \meanstdstacked{\tablebest{72.69}}{0.05}
        & \meanstdstacked{\tablesecond{80.60}}{0.13}
        & \meanstdstacked{\tablebest{78.24}}{0.05} \\
        \midrule
        \multicolumn{11}{@{}c}{\textit{(c) Qwen3-Embedding-0.6B $\rightarrow$ MiniLMv2-H384 (22M)}} \\
        \midrule
        Teacher
        & 92.51
        & 71.28
        & 65.80
        & 83.38
        & 90.09
        & 66.84
        & 80.65
        & 77.11
        & 84.59
        & 79.14 \\
        Student (pre-KD)
        & 67.03
        & 69.45
        & 42.90
        & 78.39
        & 64.55
        & 59.58
        & 47.60
        & 21.96
        & 22.08
        & 52.62 \\
        \midrule
        RKD
        & \meanstdstacked{89.74}{0.04}
        & \meanstdstacked{72.34}{0.22}
        & \meanstdstacked{57.99}{0.52}
        & \meanstdstacked{84.13}{0.12}
        & \meanstdstacked{75.20}{0.14}
        & \meanstdstacked{\tablebest{67.49}}{0.06}
        & \meanstdstacked{74.48}{0.03}
        & \meanstdstacked{68.12}{0.15}
        & \meanstdstacked{72.55}{0.14}
        & \meanstdstacked{73.56}{0.09} \\
        Jasper
        & \meanstdstacked{85.74}{0.22}
        & \meanstdstacked{70.25}{0.07}
        & \meanstdstacked{53.48}{0.28}
        & \meanstdstacked{84.43}{0.04}
        & \meanstdstacked{71.23}{0.05}
        & \meanstdstacked{66.51}{0.14}
        & \meanstdstacked{70.96}{0.28}
        & \meanstdstacked{63.02}{0.04}
        & \meanstdstacked{67.42}{0.24}
        & \meanstdstacked{70.34}{0.02} \\
        CDM
        & \meanstdstacked{85.18}{0.08}
        & \meanstdstacked{69.14}{0.07}
        & \meanstdstacked{52.30}{0.26}
        & \meanstdstacked{84.02}{0.04}
        & \meanstdstacked{68.24}{0.23}
        & \meanstdstacked{66.57}{0.29}
        & \meanstdstacked{69.15}{0.13}
        & \meanstdstacked{63.05}{0.06}
        & \meanstdstacked{66.55}{0.10}
        & \meanstdstacked{69.36}{0.08} \\
        DSKD
        & \meanstdstacked{85.04}{0.14}
        & \meanstdstacked{69.21}{0.13}
        & \meanstdstacked{52.85}{0.36}
        & \meanstdstacked{84.34}{0.10}
        & \meanstdstacked{67.33}{0.24}
        & \meanstdstacked{65.98}{0.12}
        & \meanstdstacked{69.01}{0.13}
        & \meanstdstacked{63.46}{0.21}
        & \meanstdstacked{66.42}{0.09}
        & \meanstdstacked{69.29}{0.09} \\
        EMO
        & \meanstdstacked{85.08}{0.17}
        & \meanstdstacked{68.11}{0.10}
        & \meanstdstacked{53.96}{0.60}
        & \meanstdstacked{84.38}{0.16}
        & \meanstdstacked{65.48}{0.16}
        & \meanstdstacked{65.23}{0.17}
        & \meanstdstacked{68.61}{0.07}
        & \meanstdstacked{60.00}{0.82}
        & \meanstdstacked{65.38}{0.38}
        & \meanstdstacked{68.47}{0.15} \\
        Bhattarai et al.
        & \meanstdstacked{\tablesecond{91.24}}{0.08}
        & \meanstdstacked{\tablesecond{74.36}}{0.11}
        & \meanstdstacked{\tablebest{67.03}}{1.30}
        & \meanstdstacked{84.42}{0.16}
        & \meanstdstacked{82.06}{0.39}
        & \meanstdstacked{66.56}{0.21}
        & \meanstdstacked{\tablesecond{76.15}}{0.19}
        & \meanstdstacked{69.28}{0.13}
        & \meanstdstacked{74.88}{0.09}
        & \meanstdstacked{76.22}{0.18} \\
        TALAS
        & \meanstdstacked{89.79}{0.03}
        & \meanstdstacked{73.87}{0.17}
        & \meanstdstacked{61.75}{0.61}
        & \meanstdstacked{\tablebest{85.99}}{0.03}
        & \meanstdstacked{\tablesecond{82.07}}{0.09}
        & \meanstdstacked{65.79}{0.04}
        & \meanstdstacked{75.67}{0.05}
        & \meanstdstacked{\tablebest{73.91}}{0.03}
        & \meanstdstacked{\tablesecond{78.31}}{0.04}
        & \meanstdstacked{\tablesecond{76.35}}{0.08} \\
        \midrule
        \tablebest{ORBIT-KD}
        & \meanstdstacked{\tablebest{91.68}}{0.09}
        & \meanstdstacked{\tablebest{74.43}}{0.21}
        & \meanstdstacked{\tablesecond{66.88}}{0.36}
        & \meanstdstacked{\tablesecond{85.00}}{0.06}
        & \meanstdstacked{\tablebest{83.46}}{0.02}
        & \meanstdstacked{\tablesecond{67.44}}{0.04}
        & \meanstdstacked{\tablebest{77.94}}{0.06}
        & \meanstdstacked{\tablesecond{72.17}}{0.02}
        & \meanstdstacked{\tablebest{78.36}}{0.07}
        & \meanstdstacked{\tablebest{77.48}}{0.04} \\
        \bottomrule
    \end{tabular*}
\end{table}

\paragraph{The overall lead persists with broader task coverage.} ORBIT-KD again has the highest overall average for all three pairs, although its margin over TALAS narrows to $0.07$, $0.27$, and $1.13$ points. In configuration~(c), the larger corpus raises ORBIT-KD from $74.86$ to $77.48$ ($+2.62$) and TALAS from $73.20$ to $76.35$ ($+3.15$). Additional task-covering data thus benefits both methods and slightly narrows the gap, while the ordering remains unchanged. The Procrustes-distance loss ranks third in all three configurations, $1.26$--$1.31$ points below ORBIT-KD.

\subsection{Large Capacity Gaps}
\label{sec:appendix-large-capacity-gap}

\paragraph{Implementation Details.} Three teachers above 7B parameters with 4096-dimensional outputs, Qwen3-Embedding-8B, WeMM-Embedding-9B, and NV-Embed-v2, are each distilled into the same four-layer TinyBERT student with a 312-dimensional \texttt{[CLS]} embedding. Holding the student fixed isolates whether ORBIT-KD remains useful when capacity and width differ sharply. Qwen uses last-token pooling, and WeMM and NV-Embed-v2 use their default embedding interfaces. All methods train on the 15K corpus for five epochs with batch size 128, maximum length 256, and learning rate $5\times10^{-5}$. The four distillation methods (RKD, Jasper, TALAS, and ORBIT-KD) read cached sentence-level teacher embeddings, and SimCSE is a no-teacher control whose row is therefore shared across the three teachers. ORBIT-KD uses $\lambda_{H_0}=0.5$ with epoch-wise refresh.

\begin{table}[!htbp]
    \caption{Distillation from teachers above 7B parameters into TinyBERT-4L-312D. Results are mean $\pm$ standard deviation over three seeds. \textbf{Bold} and \underline{underlined} values denote the best and second-best methods within each teacher.}
    \label{tab:large-capacity-gap}
    \fulltablebody
    \begin{tabular*}{\linewidth}{@{\extracolsep{\fill}}lcccccccccc@{}}
        \toprule
        Method & Banking77 & Tweet & Emotion & MRPC & SciTail & WiC
        & SICK & STS12 & STS-B & Avg \\
        \midrule
        \multicolumn{11}{@{}c}{\textit{(a) Qwen3-Embedding-8B $\rightarrow$ TinyBERT}} \\
        \midrule
        SimCSE
        & \meanstdstacked{83.25}{0.12} & \meanstdstacked{67.81}{0.13}
        & \meanstdstacked{47.81}{0.94} & \meanstdstacked{81.61}{0.23}
        & \meanstdstacked{71.89}{0.71} & \meanstdstacked{\tablesecond{65.70}}{0.15}
        & \meanstdstacked{66.89}{0.51} & \meanstdstacked{62.66}{0.25}
        & \meanstdstacked{65.33}{0.06} & \meanstdstacked{68.10}{0.18} \\
        \midrule
        RKD
        & \meanstdstacked{\tablesecond{84.15}}{0.25} & \meanstdstacked{69.13}{0.03}
        & \meanstdstacked{51.12}{0.40} & \meanstdstacked{80.33}{0.20}
        & \meanstdstacked{71.16}{0.11} & \meanstdstacked{65.25}{0.12}
        & \meanstdstacked{66.47}{0.23} & \meanstdstacked{63.91}{0.21}
        & \meanstdstacked{66.39}{0.11} & \meanstdstacked{68.66}{0.06} \\
        Jasper
        & \meanstdstacked{82.28}{0.08} & \meanstdstacked{67.41}{0.28}
        & \meanstdstacked{44.81}{0.20} & \meanstdstacked{80.30}{0.22}
        & \meanstdstacked{71.19}{0.16} & \meanstdstacked{\tablebest{66.43}}{0.06}
        & \meanstdstacked{66.85}{0.18} & \meanstdstacked{61.65}{0.42}
        & \meanstdstacked{64.00}{0.24} & \meanstdstacked{67.21}{0.09} \\
        TALAS
        & \meanstdstacked{81.48}{0.25} & \meanstdstacked{\tablesecond{72.00}}{0.10}
        & \meanstdstacked{\tablesecond{57.47}}{0.50} & \meanstdstacked{\tablebest{85.44}}{0.06}
        & \meanstdstacked{\tablesecond{73.61}}{0.13} & \meanstdstacked{63.73}{0.15}
        & \meanstdstacked{\tablesecond{69.60}}{0.09} & \meanstdstacked{\tablesecond{66.07}}{0.22}
        & \meanstdstacked{\tablesecond{70.41}}{0.15} & \meanstdstacked{\tablesecond{71.09}}{0.02} \\
        \midrule
        \tablebest{ORBIT-KD}
        & \meanstdstacked{\tablebest{86.02}}{0.15} & \meanstdstacked{\tablebest{72.32}}{0.08}
        & \meanstdstacked{\tablebest{58.38}}{0.54} & \meanstdstacked{\tablesecond{84.94}}{0.19}
        & \meanstdstacked{\tablebest{76.80}}{0.17} & \meanstdstacked{65.62}{0.03}
        & \meanstdstacked{\tablebest{70.91}}{0.11} & \meanstdstacked{\tablebest{66.96}}{0.11}
        & \meanstdstacked{\tablebest{71.26}}{0.09} & \meanstdstacked{\tablebest{72.58}}{0.07} \\
        \midrule
        \multicolumn{11}{@{}c}{\textit{(b) WeMM-Embedding-9B $\rightarrow$ TinyBERT}} \\
        \midrule
        SimCSE
        & \meanstdstacked{\tablesecond{83.25}}{0.12} & \meanstdstacked{67.81}{0.13}
        & \meanstdstacked{47.81}{0.94} & \meanstdstacked{81.61}{0.23}
        & \meanstdstacked{71.89}{0.71} & \meanstdstacked{\tablesecond{65.70}}{0.15}
        & \meanstdstacked{66.89}{0.51} & \meanstdstacked{62.66}{0.25}
        & \meanstdstacked{65.33}{0.06} & \meanstdstacked{68.10}{0.18} \\
        \midrule
        RKD
        & \meanstdstacked{82.95}{0.05} & \meanstdstacked{69.16}{0.08}
        & \meanstdstacked{53.73}{0.52} & \meanstdstacked{80.46}{0.13}
        & \meanstdstacked{\tablesecond{72.40}}{0.05} & \meanstdstacked{64.48}{0.05}
        & \meanstdstacked{65.34}{0.20} & \meanstdstacked{\tablesecond{65.01}}{0.09}
        & \meanstdstacked{66.09}{0.04} & \meanstdstacked{68.85}{0.06} \\
        Jasper
        & \meanstdstacked{82.27}{0.35} & \meanstdstacked{67.34}{0.32}
        & \meanstdstacked{45.14}{0.58} & \meanstdstacked{80.39}{0.25}
        & \meanstdstacked{71.41}{0.08} & \meanstdstacked{\tablebest{66.35}}{0.06}
        & \meanstdstacked{66.48}{0.19} & \meanstdstacked{62.10}{0.45}
        & \meanstdstacked{64.07}{0.33} & \meanstdstacked{67.28}{0.19} \\
        TALAS
        & \meanstdstacked{80.09}{0.32} & \meanstdstacked{\tablesecond{71.90}}{0.16}
        & \meanstdstacked{\tablesecond{64.45}}{0.25} & \meanstdstacked{\tablebest{83.17}}{0.17}
        & \meanstdstacked{71.77}{0.19} & \meanstdstacked{63.88}{0.13}
        & \meanstdstacked{\tablesecond{67.67}}{0.07} & \meanstdstacked{63.89}{0.50}
        & \meanstdstacked{\tablesecond{68.45}}{0.09} & \meanstdstacked{\tablesecond{70.58}}{0.07} \\
        \midrule
        \tablebest{ORBIT-KD}
        & \meanstdstacked{\tablebest{84.54}}{0.04} & \meanstdstacked{\tablebest{72.25}}{0.06}
        & \meanstdstacked{\tablebest{65.66}}{0.28} & \meanstdstacked{\tablesecond{82.80}}{0.09}
        & \meanstdstacked{\tablebest{75.16}}{0.11} & \meanstdstacked{65.41}{0.03}
        & \meanstdstacked{\tablebest{68.47}}{0.07} & \meanstdstacked{\tablebest{65.31}}{0.09}
        & \meanstdstacked{\tablebest{69.00}}{0.14} & \meanstdstacked{\tablebest{72.07}}{0.05} \\
        \midrule
        \multicolumn{11}{@{}c}{\textit{(c) NV-Embed-v2 $\rightarrow$ TinyBERT}} \\
        \midrule
        SimCSE
        & \meanstdstacked{\tablesecond{83.25}}{0.12} & \meanstdstacked{67.81}{0.13}
        & \meanstdstacked{47.81}{0.94} & \meanstdstacked{81.61}{0.23}
        & \meanstdstacked{71.89}{0.71} & \meanstdstacked{\tablesecond{65.70}}{0.15}
        & \meanstdstacked{66.89}{0.51} & \meanstdstacked{62.66}{0.25}
        & \meanstdstacked{65.33}{0.06} & \meanstdstacked{68.10}{0.18} \\
        \midrule
        RKD
        & \meanstdstacked{82.94}{0.13} & \meanstdstacked{68.16}{0.13}
        & \meanstdstacked{48.62}{0.47} & \meanstdstacked{80.18}{0.24}
        & \meanstdstacked{71.09}{0.26} & \meanstdstacked{64.21}{0.13}
        & \meanstdstacked{66.33}{0.11} & \meanstdstacked{63.42}{0.07}
        & \meanstdstacked{64.59}{0.24} & \meanstdstacked{67.73}{0.08} \\
        Jasper
        & \meanstdstacked{82.17}{0.16} & \meanstdstacked{67.98}{0.21}
        & \meanstdstacked{44.86}{0.25} & \meanstdstacked{79.87}{0.03}
        & \meanstdstacked{71.26}{0.11} & \meanstdstacked{\tablebest{66.34}}{0.18}
        & \meanstdstacked{66.89}{0.09} & \meanstdstacked{62.27}{0.23}
        & \meanstdstacked{64.15}{0.14} & \meanstdstacked{67.31}{0.07} \\
        TALAS
        & \meanstdstacked{80.76}{0.17} & \meanstdstacked{\tablesecond{72.06}}{0.14}
        & \meanstdstacked{\tablesecond{58.16}}{0.48} & \meanstdstacked{\tablebest{85.03}}{0.08}
        & \meanstdstacked{\tablesecond{73.80}}{0.18} & \meanstdstacked{62.01}{0.02}
        & \meanstdstacked{\tablebest{68.63}}{0.05} & \meanstdstacked{\tablebest{66.85}}{0.22}
        & \meanstdstacked{\tablebest{68.00}}{0.19} & \meanstdstacked{\tablesecond{70.59}}{0.02} \\
        \midrule
        \tablebest{ORBIT-KD}
        & \meanstdstacked{\tablebest{85.07}}{0.13} & \meanstdstacked{\tablebest{72.52}}{0.27}
        & \meanstdstacked{\tablebest{58.59}}{0.06} & \meanstdstacked{\tablesecond{82.99}}{0.03}
        & \meanstdstacked{\tablebest{75.70}}{0.12} & \meanstdstacked{62.74}{0.11}
        & \meanstdstacked{\tablesecond{68.55}}{0.09} & \meanstdstacked{\tablesecond{66.33}}{0.14}
        & \meanstdstacked{\tablesecond{66.67}}{0.18} & \meanstdstacked{\tablebest{71.02}}{0.02} \\
        \bottomrule
    \end{tabular*}
\end{table}

\paragraph{ORBIT-KD remains effective across extreme capacity gaps.} Table~\ref{tab:large-capacity-gap} shows the highest nine-task average for all three teachers. Relative to the strongest competitor, TALAS, ORBIT-KD improves by $1.49$ points with Qwen3-Embedding-8B, $1.49$ with WeMM-Embedding-9B, and $0.43$ with NV-Embed-v2, and it leads on seven, seven, and four of the nine tasks. Aligned targets therefore stay competitive even when a 4096-dimensional, multi-billion-parameter teacher supervises a 312-dimensional student.

\paragraph{The distribution of the gain depends on the teacher.} With NV-Embed-v2 the margin is narrower, and TALAS remains stronger on MRPC and the three STS benchmarks; with the Qwen and WeMM teachers, ORBIT-KD wins most tasks. The consistent average ordering supports robustness to teacher scale, while the task-level variation cautions against treating the capacity gap alone as an explanation of the gain.

\subsection{General-Purpose Transfer}
\label{sec:appendix-general-purpose-transfer}

\paragraph{Implementation Details.} We replace the task-adapted corpus with the Wiki20K corpus of 20{,}000 unlabeled Wikipedia sentences (Table~\ref{tab:training-data}), so no text from the benchmark training splits enters distillation. Qwen3-Embedding-0.6B is distilled into MiniLMv2-H384 for five epochs with batch size 128; baselines keep their main-experiment learning rates, and ORBIT-KD uses $\lambda_{H_0}=0.5$ and epoch-wise refresh. 

\begin{table}[!htbp]
    \caption{General-purpose embedding transfer from Qwen3-Embedding-0.6B to MiniLMv2-H384 using 20K unlabeled Wikipedia sentences. Results are mean $\pm$ standard deviation over three seeds. \textbf{Bold} and \underline{underlined} values denote the best and second-best methods.}
    \label{tab:general-purpose-transfer}
    \fulltablebody
    \begin{tabular*}{\linewidth}{@{\extracolsep{\fill}}lcccccccccc@{}}
        \toprule
        Method & Banking77 & Tweet & Emotion & MRPC & SciTail & WiC
        & SICK & STS12 & STS-B & Avg \\
        \midrule
        SimCSE
        & \meanstdstacked{83.97}{0.30} & \meanstdstacked{69.96}{0.23}
        & \meanstdstacked{52.75}{0.75} & \meanstdstacked{80.14}{0.06}
        & \meanstdstacked{72.02}{0.22} & \meanstdstacked{64.43}{0.33}
        & \meanstdstacked{61.42}{0.16} & \meanstdstacked{47.20}{2.20}
        & \meanstdstacked{53.22}{0.71} & \meanstdstacked{65.01}{0.40} \\
        \midrule
        RKD
        & \meanstdstacked{\tablesecond{86.97}}{0.17} & \meanstdstacked{69.85}{0.09}
        & \meanstdstacked{\tablesecond{52.98}}{0.70} & \meanstdstacked{83.07}{0.04}
        & \meanstdstacked{76.14}{0.20} & \meanstdstacked{66.50}{0.01}
        & \meanstdstacked{63.28}{0.33} & \meanstdstacked{51.86}{0.48}
        & \meanstdstacked{58.60}{0.42} & \meanstdstacked{67.69}{0.11} \\
        Jasper
        & \meanstdstacked{83.53}{0.04} & \meanstdstacked{68.16}{0.34}
        & \meanstdstacked{50.61}{0.36} & \meanstdstacked{80.85}{0.34}
        & \meanstdstacked{71.51}{0.47} & \meanstdstacked{\tablebest{66.97}}{0.27}
        & \meanstdstacked{63.04}{0.11} & \meanstdstacked{51.34}{0.27}
        & \meanstdstacked{57.67}{0.46} & \meanstdstacked{65.96}{0.09} \\
        TALAS
        & \meanstdstacked{86.22}{0.25} & \meanstdstacked{\tablesecond{70.88}}{0.08}
        & \meanstdstacked{51.66}{0.52} & \meanstdstacked{\tablesecond{84.77}}{0.08}
        & \meanstdstacked{\tablesecond{79.85}}{0.12} & \meanstdstacked{66.64}{0.06}
        & \meanstdstacked{\tablesecond{69.53}}{0.02} & \meanstdstacked{\tablebest{64.32}}{0.26}
        & \meanstdstacked{\tablesecond{69.82}}{0.18} & \meanstdstacked{\tablesecond{71.52}}{0.02} \\
        \midrule
        \tablebest{ORBIT-KD}
        & \meanstdstacked{\tablebest{88.12}}{0.11} & \meanstdstacked{\tablebest{71.35}}{0.26}
        & \meanstdstacked{\tablebest{55.44}}{0.78} & \meanstdstacked{\tablebest{84.80}}{0.05}
        & \meanstdstacked{\tablebest{81.76}}{0.05} & \meanstdstacked{\tablesecond{66.78}}{0.06}
        & \meanstdstacked{\tablebest{69.66}}{0.17} & \meanstdstacked{\tablesecond{63.74}}{0.27}
        & \meanstdstacked{\tablebest{70.53}}{0.22} & \meanstdstacked{\tablebest{72.46}}{0.16} \\
        \bottomrule
    \end{tabular*}
\end{table}

\paragraph{Coordinate resolution transfers beyond task-adapted text.} ORBIT-KD reaches a $72.46$ nine-task average in Table~\ref{tab:general-purpose-transfer}, $0.94$ points above TALAS, and leads on seven of nine benchmarks across classification, pair classification, and semantic similarity. The aggregate result is therefore not carried by one task family.

\subsection{Retrieval}
\label{sec:appendix-retrieval}

\paragraph{Benchmarks.} We use the ten retrieval tasks of MTEB(eng, v2) \citep{muennighoff2023mteb}: ArguAna, FiQA2018, SCIDOCS, TREC-COVID, Climate-FEVER, CQADupStack Gaming and Unix, FEVER, HotpotQA, and Touch\'e2020 v3. Climate-FEVER, FEVER, and HotpotQA are used in their hard-negative versions.

\paragraph{Implementation Details.} We evaluate the students of Table~\ref{tab:main-results} without retraining, using cosine similarity between frozen embeddings and reporting nDCG@10 ($\times100$). Table~\ref{tab:retrieval-mteb} gives the mean over the ten tasks, and Tables~\ref{tab:retrieval-mteb-15k} and~\ref{tab:retrieval-mteb-100k} report the per-task breakdown for the 15K and 100K corpora, respectively.

\begin{table}[!htbp]
    \caption{Zero-shot retrieval on MTEB(eng, v2): mean nDCG@10 over the ten tasks. Best and second-best distilled students are bold and underlined.}
    \label{tab:retrieval-mteb}
    \tablebody
    \begin{tabular*}{\linewidth}{@{\extracolsep{\fill}}lcccccc@{}}
        \toprule
        & \multicolumn{3}{c}{15K corpus} & \multicolumn{3}{c}{100K corpus} \\
        \cmidrule(lr){2-4}\cmidrule(lr){5-7}
        Method & (a) 109M & (b) 66M & (c) 22M & (a) 109M & (b) 66M & (c) 22M \\
        \midrule
        Teacher & 58.56 & 49.65 & 51.92 & 58.56 & 49.65 & 51.92 \\
        Student (pre-KD) & 2.02 & 1.53 & 1.36 & 2.02 & 1.53 & 1.36 \\
        \midrule
        RKD & \meanstd{10.63}{0.08} & \meanstd{7.89}{0.13} & \meanstd{7.78}{0.27} & \meanstd{13.29}{0.20} & \meanstd{12.96}{0.18} & \meanstd{10.61}{0.02} \\
        Jasper & \meanstd{14.04}{0.17} & \meanstd{6.23}{0.16} & \meanstd{6.00}{0.17} & \meanstd{17.04}{0.13} & \meanstd{9.18}{0.04} & \meanstd{7.69}{0.06} \\
        CDM & \meanstd{12.42}{0.10} & \meanstd{5.58}{0.21} & \meanstd{5.19}{0.02} & \meanstd{12.11}{0.26} & \meanstd{7.20}{0.19} & \meanstd{6.64}{0.06} \\
        DSKD & \meanstd{12.81}{0.18} & \meanstd{6.08}{0.07} & \meanstd{5.38}{0.14} & \meanstd{11.27}{0.10} & \meanstd{6.54}{0.14} & \meanstd{5.96}{0.04} \\
        EMO & \meanstd{7.28}{0.18} & \meanstd{4.36}{0.16} & \meanstd{4.32}{0.11} & \meanstd{5.93}{0.16} & \meanstd{4.75}{0.34} & \meanstd{5.74}{0.12} \\
        Bhattarai et al. & \meanstd{12.89}{0.48} & \meanstd{\tablesecond{10.28}}{0.17} & \meanstd{7.60}{0.17} & \meanstd{18.27}{0.27} & \meanstd{\tablesecond{19.21}}{0.21} & \meanstd{\tablesecond{14.78}}{0.06} \\
        TALAS & \meanstd{\tablebest{16.91}}{0.09} & \meanstd{9.99}{0.16} & \meanstd{\tablesecond{8.85}}{0.10} & \meanstd{\tablebest{22.06}}{0.06} & \meanstd{16.52}{0.14} & \meanstd{14.32}{0.01} \\
        \midrule
        \tablebest{ORBIT-KD} & \meanstd{\tablesecond{15.21}}{0.29} & \meanstd{\tablebest{11.76}}{0.17} & \meanstd{\tablebest{12.15}}{0.03} & \meanstd{\tablesecond{20.66}}{0.16} & \meanstd{\tablebest{20.71}}{0.22} & \meanstd{\tablebest{17.75}}{0.14} \\
        \bottomrule
    \end{tabular*}
\end{table}

\begin{table}[!htbp]
    \caption{Per-task zero-shot retrieval (nDCG@10) of the students trained on the 15K corpus. Pre-KD is the student before distillation; best and second-best distilled students are bold and underlined.}
    \label{tab:retrieval-mteb-15k}
    \fulltablebody
    \begin{tabular*}{\linewidth}{@{\extracolsep{\fill}}lccccccccccc@{}}
        \toprule
        Method & Argu & FiQA & SciD & TREC & C-FEV & CQA-G & CQA-U & FEV & HotQA & Touch\'e & Avg. \\
        \midrule
        \multicolumn{12}{@{}c}{\textit{(a) Qwen3-Embedding-4B $\rightarrow$ BERT-base (109M)}} \\
        \midrule
        Teacher & 74.43 & 50.15 & 25.69 & 63.50 & 40.49 & 62.92 & 53.89 & 89.34 & 68.92 & 56.23 & 58.56 \\
        Pre-KD & 12.66 & 0.05 & 0.38 & 3.74 & 0.82 & 0.27 & 0.41 & 1.55 & 0.31 & 0.00 & 2.02 \\
        \midrule
        RKD
        & \meanstdstacked{39.55}{0.29} & \meanstdstacked{2.78}{0.10} & \meanstdstacked{1.17}{0.05} & \meanstdstacked{14.60}{0.88} & \meanstdstacked{6.99}{0.37} & \meanstdstacked{11.38}{0.15} & \meanstdstacked{4.26}{0.14} & \meanstdstacked{5.16}{0.14} & \meanstdstacked{6.37}{0.39} & \meanstdstacked{14.07}{0.38} & \meanstdstacked{10.63}{0.08} \\
        Jasper
        & \meanstdstacked{38.89}{0.04} & \meanstdstacked{5.54}{0.06} & \meanstdstacked{\tablesecond{3.73}}{0.22} & \meanstdstacked{19.49}{0.25} & \meanstdstacked{10.18}{0.21} & \meanstdstacked{14.03}{0.15} & \meanstdstacked{5.43}{0.16} & \meanstdstacked{8.65}{0.39} & \meanstdstacked{\tablesecond{10.00}}{0.30} & \meanstdstacked{\tablesecond{24.46}}{0.58} & \meanstdstacked{14.04}{0.17} \\
        CDM
        & \meanstdstacked{33.51}{0.27} & \meanstdstacked{5.05}{0.18} & \meanstdstacked{3.29}{0.10} & \meanstdstacked{16.36}{0.36} & \meanstdstacked{8.94}{0.10} & \meanstdstacked{11.63}{0.34} & \meanstdstacked{4.62}{0.17} & \meanstdstacked{10.18}{0.12} & \meanstdstacked{7.89}{0.23} & \meanstdstacked{22.77}{0.27} & \meanstdstacked{12.42}{0.10} \\
        DSKD
        & \meanstdstacked{34.01}{0.18} & \meanstdstacked{5.30}{0.22} & \meanstdstacked{3.41}{0.08} & \meanstdstacked{17.18}{0.77} & \meanstdstacked{9.39}{0.28} & \meanstdstacked{12.09}{0.24} & \meanstdstacked{4.94}{0.34} & \meanstdstacked{\tablebest{10.88}}{0.63} & \meanstdstacked{8.14}{0.08} & \meanstdstacked{22.78}{0.61} & \meanstdstacked{12.81}{0.18} \\
        EMO
        & \meanstdstacked{21.97}{0.09} & \meanstdstacked{2.08}{0.04} & \meanstdstacked{1.89}{0.08} & \meanstdstacked{5.97}{0.69} & \meanstdstacked{5.93}{0.37} & \meanstdstacked{7.06}{0.19} & \meanstdstacked{3.16}{0.13} & \meanstdstacked{8.73}{0.08} & \meanstdstacked{3.96}{0.19} & \meanstdstacked{12.04}{0.40} & \meanstdstacked{7.28}{0.18} \\
        Bhattarai et al.
        & \meanstdstacked{43.85}{0.39} & \meanstdstacked{3.34}{0.19} & \meanstdstacked{1.84}{0.14} & \meanstdstacked{16.44}{1.43} & \meanstdstacked{8.11}{0.33} & \meanstdstacked{18.13}{0.82} & \meanstdstacked{7.21}{0.69} & \meanstdstacked{6.94}{0.37} & \meanstdstacked{7.47}{0.27} & \meanstdstacked{15.61}{1.44} & \meanstdstacked{12.89}{0.48} \\
        TALAS
        & \meanstdstacked{\tablebest{48.90}}{0.11} & \meanstdstacked{\tablebest{8.14}}{0.08} & \meanstdstacked{\tablebest{5.73}}{0.12} & \meanstdstacked{\tablebest{25.36}}{0.21} & \meanstdstacked{\tablebest{12.66}}{0.09} & \meanstdstacked{\tablebest{26.79}}{0.17} & \meanstdstacked{\tablebest{11.23}}{0.16} & \meanstdstacked{\tablesecond{10.39}}{0.18} & \meanstdstacked{\tablebest{12.15}}{0.17} & \meanstdstacked{\tablebest{27.71}}{0.19} & \meanstdstacked{\tablebest{18.91}}{0.09} \\
        \midrule
        \tablebest{ORBIT-KD}
        & \meanstdstacked{\tablesecond{45.26}}{0.31} & \meanstdstacked{\tablesecond{6.14}}{0.25} & \meanstdstacked{2.35}{0.08} & \meanstdstacked{\tablesecond{21.56}}{0.60} & \meanstdstacked{\tablesecond{11.45}}{0.19} & \meanstdstacked{\tablesecond{22.52}}{0.25} & \meanstdstacked{\tablesecond{8.62}}{0.24} & \meanstdstacked{8.00}{0.16} & \meanstdstacked{9.18}{0.27} & \meanstdstacked{17.00}{0.84} & \meanstdstacked{\tablesecond{15.21}}{0.29} \\
        \midrule
        \multicolumn{12}{@{}c}{\textit{(b) BGE-M3 $\rightarrow$ MiniLMv2-H768 (66M)}} \\
        \midrule
        Teacher & 53.92 & 41.12 & 16.37 & 54.95 & 29.85 & 55.25 & 39.15 & 81.24 & 69.38 & 55.25 & 49.65 \\
        Pre-KD & 9.23 & 0.08 & 0.44 & 3.08 & 0.68 & 0.56 & 0.53 & 0.60 & 0.00 & 0.07 & 1.53 \\
        \midrule
        RKD
        & \meanstdstacked{21.25}{0.21} & \meanstdstacked{2.26}{0.03} & \meanstdstacked{1.96}{0.05} & \meanstdstacked{7.61}{0.56} & \meanstdstacked{\tablebest{7.50}}{0.06} & \meanstdstacked{10.28}{0.09} & \meanstdstacked{5.50}{0.16} & \meanstdstacked{\tablesecond{4.81}}{0.19} & \meanstdstacked{8.42}{0.21} & \meanstdstacked{9.33}{0.31} & \meanstdstacked{7.89}{0.13} \\
        Jasper
        & \meanstdstacked{18.38}{0.35} & \meanstdstacked{1.65}{0.07} & \meanstdstacked{1.25}{0.07} & \meanstdstacked{8.66}{0.42} & \meanstdstacked{\tablesecond{5.69}}{0.16} & \meanstdstacked{5.42}{0.19} & \meanstdstacked{2.74}{0.06} & \meanstdstacked{4.04}{0.06} & \meanstdstacked{6.04}{0.06} & \meanstdstacked{8.46}{0.63} & \meanstdstacked{6.23}{0.16} \\
        CDM
        & \meanstdstacked{15.79}{0.22} & \meanstdstacked{1.41}{0.21} & \meanstdstacked{0.88}{0.02} & \meanstdstacked{7.54}{0.33} & \meanstdstacked{4.88}{0.19} & \meanstdstacked{4.72}{0.27} & \meanstdstacked{2.84}{0.23} & \meanstdstacked{3.31}{0.12} & \meanstdstacked{4.66}{0.04} & \meanstdstacked{9.76}{0.97} & \meanstdstacked{5.58}{0.21} \\
        DSKD
        & \meanstdstacked{16.24}{0.15} & \meanstdstacked{1.60}{0.07} & \meanstdstacked{0.88}{0.03} & \meanstdstacked{8.45}{0.41} & \meanstdstacked{5.68}{0.08} & \meanstdstacked{4.78}{0.14} & \meanstdstacked{2.95}{0.09} & \meanstdstacked{4.11}{0.10} & \meanstdstacked{5.31}{0.08} & \meanstdstacked{10.81}{0.26} & \meanstdstacked{6.08}{0.07} \\
        EMO
        & \meanstdstacked{13.16}{0.26} & \meanstdstacked{0.85}{0.09} & \meanstdstacked{0.71}{0.04} & \meanstdstacked{5.67}{0.60} & \meanstdstacked{4.03}{0.13} & \meanstdstacked{3.08}{0.07} & \meanstdstacked{2.20}{0.10} & \meanstdstacked{2.65}{0.06} & \meanstdstacked{3.88}{0.09} & \meanstdstacked{7.36}{0.67} & \meanstdstacked{4.36}{0.16} \\
        Bhattarai et al.
        & \meanstdstacked{23.91}{0.40} & \meanstdstacked{\tablesecond{3.44}}{0.07} & \meanstdstacked{\tablesecond{2.45}}{0.06} & \meanstdstacked{14.87}{0.76} & \meanstdstacked{5.59}{0.17} & \meanstdstacked{16.09}{0.14} & \meanstdstacked{\tablesecond{7.29}}{0.08} & \meanstdstacked{3.91}{0.02} & \meanstdstacked{\tablesecond{12.15}}{0.28} & \meanstdstacked{\tablesecond{13.09}}{1.04} & \meanstdstacked{\tablesecond{10.28}}{0.17} \\
        TALAS
        & \meanstdstacked{\tablebest{30.06}}{0.38} & \meanstdstacked{2.84}{0.07} & \meanstdstacked{1.90}{0.07} & \meanstdstacked{\tablebest{17.18}}{0.40} & \meanstdstacked{2.72}{0.20} & \meanstdstacked{\tablesecond{16.42}}{0.39} & \meanstdstacked{6.13}{0.17} & \meanstdstacked{2.19}{0.03} & \meanstdstacked{8.96}{0.12} & \meanstdstacked{11.53}{0.67} & \meanstdstacked{9.99}{0.16} \\
        \midrule
        \tablebest{ORBIT-KD}
        & \meanstdstacked{\tablesecond{25.33}}{0.07} & \meanstdstacked{\tablebest{4.77}}{0.14} & \meanstdstacked{\tablebest{3.09}}{0.03} & \meanstdstacked{\tablesecond{16.57}}{0.69} & \meanstdstacked{5.32}{0.20} & \meanstdstacked{\tablebest{20.67}}{0.18} & \meanstdstacked{\tablebest{8.01}}{0.10} & \meanstdstacked{\tablebest{5.13}}{0.06} & \meanstdstacked{\tablebest{14.43}}{0.14} & \meanstdstacked{\tablebest{14.24}}{0.46} & \meanstdstacked{\tablebest{11.76}}{0.17} \\
        \midrule
        \multicolumn{12}{@{}c}{\textit{(c) Qwen3-Embedding-0.6B $\rightarrow$ MiniLMv2-H384 (22M)}} \\
        \midrule
        Teacher & 67.92 & 38.71 & 15.72 & 58.13 & 38.44 & 58.58 & 46.28 & 85.19 & 62.91 & 47.30 & 51.92 \\
        Pre-KD & 9.88 & 0.05 & 0.32 & 2.49 & 0.25 & 0.11 & 0.07 & 0.33 & 0.10 & 0.00 & 1.36 \\
        \midrule
        RKD
        & \meanstdstacked{30.12}{0.83} & \meanstdstacked{\tablesecond{1.88}}{0.06} & \meanstdstacked{\tablesecond{1.77}}{0.12} & \meanstdstacked{9.53}{0.47} & \meanstdstacked{\tablesecond{3.64}}{0.26} & \meanstdstacked{8.50}{0.38} & \meanstdstacked{3.07}{0.11} & \meanstdstacked{\tablesecond{3.20}}{0.18} & \meanstdstacked{\tablesecond{6.98}}{0.05} & \meanstdstacked{\tablesecond{9.13}}{0.48} & \meanstdstacked{7.78}{0.27} \\
        Jasper
        & \meanstdstacked{24.40}{0.44} & \meanstdstacked{1.01}{0.11} & \meanstdstacked{1.09}{0.07} & \meanstdstacked{9.60}{0.28} & \meanstdstacked{3.00}{0.24} & \meanstdstacked{5.14}{0.16} & \meanstdstacked{1.94}{0.06} & \meanstdstacked{2.74}{0.14} & \meanstdstacked{4.54}{0.09} & \meanstdstacked{6.54}{0.50} & \meanstdstacked{6.00}{0.17} \\
        CDM
        & \meanstdstacked{21.10}{0.31} & \meanstdstacked{0.89}{0.02} & \meanstdstacked{1.13}{0.03} & \meanstdstacked{9.05}{0.22} & \meanstdstacked{2.27}{0.02} & \meanstdstacked{4.52}{0.06} & \meanstdstacked{1.72}{0.06} & \meanstdstacked{2.18}{0.07} & \meanstdstacked{3.87}{0.16} & \meanstdstacked{5.23}{0.13} & \meanstdstacked{5.19}{0.02} \\
        DSKD
        & \meanstdstacked{21.53}{0.39} & \meanstdstacked{0.89}{0.07} & \meanstdstacked{1.19}{0.06} & \meanstdstacked{9.53}{0.12} & \meanstdstacked{2.45}{0.10} & \meanstdstacked{4.64}{0.15} & \meanstdstacked{1.80}{0.10} & \meanstdstacked{2.41}{0.05} & \meanstdstacked{4.10}{0.16} & \meanstdstacked{5.29}{0.27} & \meanstdstacked{5.38}{0.14} \\
        EMO
        & \meanstdstacked{17.21}{0.14} & \meanstdstacked{0.70}{0.03} & \meanstdstacked{0.92}{0.01} & \meanstdstacked{8.27}{0.56} & \meanstdstacked{1.84}{0.07} & \meanstdstacked{3.57}{0.14} & \meanstdstacked{1.40}{0.04} & \meanstdstacked{1.63}{0.07} & \meanstdstacked{3.29}{0.05} & \meanstdstacked{4.34}{0.47} & \meanstdstacked{4.32}{0.11} \\
        Bhattarai et al.
        & \meanstdstacked{30.43}{0.33} & \meanstdstacked{1.78}{0.07} & \meanstdstacked{1.21}{0.05} & \meanstdstacked{11.75}{0.46} & \meanstdstacked{2.66}{0.11} & \meanstdstacked{9.30}{0.06} & \meanstdstacked{3.21}{0.09} & \meanstdstacked{2.22}{0.09} & \meanstdstacked{6.61}{0.23} & \meanstdstacked{6.81}{0.40} & \meanstdstacked{7.60}{0.17} \\
        TALAS
        & \meanstdstacked{\tablesecond{35.14}}{0.50} & \meanstdstacked{\tablesecond{1.88}}{0.09} & \meanstdstacked{1.44}{0.04} & \meanstdstacked{\tablesecond{15.98}}{0.21} & \meanstdstacked{1.84}{0.08} & \meanstdstacked{\tablesecond{12.70}}{0.10} & \meanstdstacked{\tablesecond{4.32}}{0.06} & \meanstdstacked{2.24}{0.08} & \meanstdstacked{5.45}{0.13} & \meanstdstacked{7.51}{0.15} & \meanstdstacked{\tablesecond{8.85}}{0.10} \\
        \midrule
        \tablebest{ORBIT-KD}
        & \meanstdstacked{\tablebest{36.71}}{0.13} & \meanstdstacked{\tablebest{3.59}}{0.13} & \meanstdstacked{\tablebest{3.21}}{0.03} & \meanstdstacked{\tablebest{17.12}}{0.53} & \meanstdstacked{\tablebest{6.69}}{0.06} & \meanstdstacked{\tablebest{19.37}}{0.23} & \meanstdstacked{\tablebest{7.35}}{0.09} & \meanstdstacked{\tablebest{4.45}}{0.10} & \meanstdstacked{\tablebest{9.58}}{0.13} & \meanstdstacked{\tablebest{13.47}}{0.41} & \meanstdstacked{\tablebest{12.15}}{0.03} \\
        \bottomrule
    \end{tabular*}
\end{table}

\begin{table}[!htbp]
    \caption{Per-task zero-shot retrieval (nDCG@10) of the students trained on the 100K corpus, with the conventions of Table~\ref{tab:retrieval-mteb-15k}.}
    \label{tab:retrieval-mteb-100k}
    \fulltablebody
    \begin{tabular*}{\linewidth}{@{\extracolsep{\fill}}lccccccccccc@{}}
        \toprule
        Method & Argu & FiQA & SciD & TREC & C-FEV & CQA-G & CQA-U & FEV & HotQA & Touch\'e & Avg. \\
        \midrule
        \multicolumn{12}{@{}c}{\textit{(a) Qwen3-Embedding-4B $\rightarrow$ BERT-base (109M)}} \\
        \midrule
        Teacher & 74.43 & 50.15 & 25.69 & 63.50 & 40.49 & 62.92 & 53.89 & 89.34 & 68.92 & 56.23 & 58.56 \\
        Pre-KD & 12.66 & 0.05 & 0.38 & 3.74 & 0.82 & 0.27 & 0.41 & 1.55 & 0.31 & 0.00 & 2.02 \\
        \midrule
        RKD
        & \meanstdstacked{44.15}{0.35} & \meanstdstacked{3.97}{0.25} & \meanstdstacked{0.86}{0.03} & \meanstdstacked{19.23}{0.32} & \meanstdstacked{8.61}{0.10} & \meanstdstacked{17.26}{0.82} & \meanstdstacked{8.51}{0.27} & \meanstdstacked{5.55}{0.20} & \meanstdstacked{10.03}{0.27} & \meanstdstacked{14.77}{0.56} & \meanstdstacked{13.29}{0.20} \\
        Jasper
        & \meanstdstacked{43.63}{0.06} & \meanstdstacked{7.97}{0.21} & \meanstdstacked{\tablesecond{4.20}}{0.07} & \meanstdstacked{23.42}{0.41} & \meanstdstacked{12.09}{0.13} & \meanstdstacked{21.90}{0.03} & \meanstdstacked{10.13}{0.20} & \meanstdstacked{8.67}{0.18} & \meanstdstacked{12.79}{0.03} & \meanstdstacked{\tablesecond{25.61}}{0.52} & \meanstdstacked{17.04}{0.13} \\
        CDM
        & \meanstdstacked{34.45}{0.44} & \meanstdstacked{5.19}{0.18} & \meanstdstacked{2.77}{0.07} & \meanstdstacked{16.78}{0.41} & \meanstdstacked{7.49}{0.18} & \meanstdstacked{14.75}{0.20} & \meanstdstacked{6.97}{0.24} & \meanstdstacked{7.14}{0.03} & \meanstdstacked{8.71}{0.24} & \meanstdstacked{16.87}{0.85} & \meanstdstacked{12.11}{0.26} \\
        DSKD
        & \meanstdstacked{33.15}{0.36} & \meanstdstacked{4.31}{0.15} & \meanstdstacked{2.18}{0.02} & \meanstdstacked{15.75}{0.89} & \meanstdstacked{6.84}{0.05} & \meanstdstacked{12.99}{0.26} & \meanstdstacked{5.92}{0.13} & \meanstdstacked{7.04}{0.32} & \meanstdstacked{8.56}{0.34} & \meanstdstacked{15.94}{0.36} & \meanstdstacked{11.27}{0.10} \\
        EMO
        & \meanstdstacked{17.37}{0.65} & \meanstdstacked{2.21}{0.14} & \meanstdstacked{1.62}{0.09} & \meanstdstacked{15.43}{0.95} & \meanstdstacked{1.73}{0.07} & \meanstdstacked{5.97}{0.59} & \meanstdstacked{2.67}{0.13} & \meanstdstacked{1.75}{0.06} & \meanstdstacked{6.24}{0.21} & \meanstdstacked{4.30}{0.23} & \meanstdstacked{5.93}{0.16} \\
        Bhattarai et al.
        & \meanstdstacked{48.50}{0.94} & \meanstdstacked{6.57}{0.24} & \meanstdstacked{1.24}{0.07} & \meanstdstacked{27.09}{1.61} & \meanstdstacked{\tablesecond{12.24}}{0.63} & \meanstdstacked{27.29}{0.26} & \meanstdstacked{13.87}{0.51} & \meanstdstacked{\tablesecond{9.20}}{0.17} & \meanstdstacked{16.02}{0.06} & \meanstdstacked{20.73}{0.69} & \meanstdstacked{18.27}{0.27} \\
        TALAS
        & \meanstdstacked{\tablebest{52.17}}{0.08} & \meanstdstacked{\tablebest{14.77}}{0.19} & \meanstdstacked{\tablebest{7.81}}{0.11} & \meanstdstacked{\tablebest{35.79}}{0.73} & \meanstdstacked{\tablebest{15.29}}{0.19} & \meanstdstacked{\tablebest{36.27}}{0.20} & \meanstdstacked{\tablebest{17.97}}{0.20} & \meanstdstacked{\tablebest{17.04}}{0.07} & \meanstdstacked{\tablebest{20.35}}{0.21} & \meanstdstacked{\tablebest{33.16}}{0.31} & \meanstdstacked{\tablebest{25.06}}{0.06} \\
        \midrule
        \tablebest{ORBIT-KD}
        & \meanstdstacked{\tablesecond{51.64}}{0.24} & \meanstdstacked{\tablesecond{9.66}}{0.30} & \meanstdstacked{2.26}{0.04} & \meanstdstacked{\tablesecond{31.15}}{0.26} & \meanstdstacked{12.08}{0.20} & \meanstdstacked{\tablesecond{33.40}}{0.17} & \meanstdstacked{\tablesecond{16.17}}{0.26} & \meanstdstacked{9.17}{0.33} & \meanstdstacked{\tablesecond{19.35}}{0.06} & \meanstdstacked{21.75}{0.71} & \meanstdstacked{\tablesecond{20.66}}{0.16} \\
        \midrule
        \multicolumn{12}{@{}c}{\textit{(b) BGE-M3 $\rightarrow$ MiniLMv2-H768 (66M)}} \\
        \midrule
        Teacher & 53.92 & 41.12 & 16.37 & 54.95 & 29.85 & 55.25 & 39.15 & 81.24 & 69.38 & 55.25 & 49.65 \\
        Pre-KD & 9.23 & 0.08 & 0.44 & 3.08 & 0.68 & 0.56 & 0.53 & 0.60 & 0.00 & 0.07 & 1.53 \\
        \midrule
        RKD
        & \meanstdstacked{30.52}{0.08} & \meanstdstacked{5.05}{0.09} & \meanstdstacked{2.65}{0.06} & \meanstdstacked{17.60}{1.02} & \meanstdstacked{10.36}{0.27} & \meanstdstacked{20.89}{0.17} & \meanstdstacked{10.34}{0.13} & \meanstdstacked{6.16}{0.05} & \meanstdstacked{11.28}{0.23} & \meanstdstacked{14.76}{0.44} & \meanstdstacked{12.96}{0.18} \\
        Jasper
        & \meanstdstacked{27.78}{0.31} & \meanstdstacked{2.53}{0.14} & \meanstdstacked{1.97}{0.07} & \meanstdstacked{13.36}{0.33} & \meanstdstacked{5.78}{0.05} & \meanstdstacked{11.57}{0.43} & \meanstdstacked{5.60}{0.14} & \meanstdstacked{3.15}{0.11} & \meanstdstacked{7.20}{0.23} & \meanstdstacked{12.84}{0.35} & \meanstdstacked{9.18}{0.04} \\
        CDM
        & \meanstdstacked{18.93}{0.61} & \meanstdstacked{2.19}{0.13} & \meanstdstacked{1.18}{0.07} & \meanstdstacked{12.11}{0.60} & \meanstdstacked{4.58}{0.19} & \meanstdstacked{7.38}{0.27} & \meanstdstacked{4.53}{0.08} & \meanstdstacked{2.72}{0.06} & \meanstdstacked{5.46}{0.13} & \meanstdstacked{12.88}{0.52} & \meanstdstacked{7.20}{0.19} \\
        DSKD
        & \meanstdstacked{17.27}{0.31} & \meanstdstacked{1.57}{0.07} & \meanstdstacked{0.89}{0.03} & \meanstdstacked{11.40}{0.91} & \meanstdstacked{4.48}{0.08} & \meanstdstacked{5.83}{0.22} & \meanstdstacked{3.76}{0.04} & \meanstdstacked{2.95}{0.02} & \meanstdstacked{5.45}{0.09} & \meanstdstacked{11.84}{0.25} & \meanstdstacked{6.54}{0.14} \\
        EMO
        & \meanstdstacked{13.26}{0.27} & \meanstdstacked{1.38}{0.21} & \meanstdstacked{0.73}{0.03} & \meanstdstacked{9.51}{0.53} & \meanstdstacked{2.45}{0.47} & \meanstdstacked{4.51}{0.48} & \meanstdstacked{2.91}{0.56} & \meanstdstacked{1.27}{0.43} & \meanstdstacked{3.29}{0.71} & \meanstdstacked{8.24}{0.88} & \meanstdstacked{4.75}{0.34} \\
        Bhattarai et al.
        & \meanstdstacked{36.99}{0.55} & \meanstdstacked{\tablesecond{9.49}}{0.10} & \meanstdstacked{\tablesecond{5.07}}{0.18} & \meanstdstacked{\tablesecond{24.18}}{0.63} & \meanstdstacked{\tablebest{12.92}}{0.43} & \meanstdstacked{\tablesecond{33.93}}{0.29} & \meanstdstacked{\tablesecond{16.79}}{0.15} & \meanstdstacked{\tablesecond{11.23}}{0.48} & \meanstdstacked{\tablesecond{18.60}}{0.32} & \meanstdstacked{\tablesecond{22.89}}{1.46} & \meanstdstacked{\tablesecond{19.21}}{0.21} \\
        TALAS
        & \meanstdstacked{\tablebest{40.34}}{0.10} & \meanstdstacked{7.36}{0.27} & \meanstdstacked{2.97}{0.05} & \meanstdstacked{24.05}{0.10} & \meanstdstacked{4.22}{0.25} & \meanstdstacked{30.54}{0.30} & \meanstdstacked{13.77}{0.09} & \meanstdstacked{3.74}{0.11} & \meanstdstacked{18.16}{0.18} & \meanstdstacked{20.02}{0.63} & \meanstdstacked{16.52}{0.14} \\
        \midrule
        \tablebest{ORBIT-KD}
        & \meanstdstacked{\tablesecond{38.40}}{0.13} & \meanstdstacked{\tablebest{11.13}}{0.22} & \meanstdstacked{\tablebest{5.58}}{0.07} & \meanstdstacked{\tablebest{24.59}}{0.66} & \meanstdstacked{\tablesecond{11.24}}{0.26} & \meanstdstacked{\tablebest{36.20}}{0.34} & \meanstdstacked{\tablebest{18.19}}{0.26} & \meanstdstacked{\tablebest{12.69}}{0.22} & \meanstdstacked{\tablebest{23.00}}{0.28} & \meanstdstacked{\tablebest{26.08}}{0.56} & \meanstdstacked{\tablebest{20.71}}{0.22} \\
        \midrule
        \multicolumn{12}{@{}c}{\textit{(c) Qwen3-Embedding-0.6B $\rightarrow$ MiniLMv2-H384 (22M)}} \\
        \midrule
        Teacher & 67.92 & 38.71 & 15.72 & 58.13 & 38.44 & 58.58 & 46.28 & 85.19 & 62.91 & 47.30 & 51.92 \\
        Pre-KD & 9.88 & 0.05 & 0.32 & 2.49 & 0.25 & 0.11 & 0.07 & 0.33 & 0.10 & 0.00 & 1.36 \\
        \midrule
        RKD
        & \meanstdstacked{34.04}{0.22} & \meanstdstacked{3.29}{0.16} & \meanstdstacked{1.22}{0.01} & \meanstdstacked{16.44}{0.28} & \meanstdstacked{5.22}{0.11} & \meanstdstacked{16.21}{0.16} & \meanstdstacked{6.41}{0.19} & \meanstdstacked{3.73}{0.14} & \meanstdstacked{7.20}{0.14} & \meanstdstacked{12.39}{0.26} & \meanstdstacked{10.61}{0.02} \\
        Jasper
        & \meanstdstacked{29.43}{0.40} & \meanstdstacked{1.49}{0.09} & \meanstdstacked{1.26}{0.02} & \meanstdstacked{12.40}{0.90} & \meanstdstacked{4.07}{0.10} & \meanstdstacked{9.23}{0.19} & \meanstdstacked{3.66}{0.21} & \meanstdstacked{2.52}{0.09} & \meanstdstacked{4.57}{0.23} & \meanstdstacked{8.32}{0.29} & \meanstdstacked{7.69}{0.06} \\
        CDM
        & \meanstdstacked{24.64}{0.20} & \meanstdstacked{1.59}{0.04} & \meanstdstacked{1.23}{0.08} & \meanstdstacked{10.99}{0.41} & \meanstdstacked{2.29}{0.05} & \meanstdstacked{7.30}{0.20} & \meanstdstacked{3.33}{0.07} & \meanstdstacked{2.66}{0.00} & \meanstdstacked{4.90}{0.06} & \meanstdstacked{7.49}{0.06} & \meanstdstacked{6.64}{0.06} \\
        DSKD
        & \meanstdstacked{23.13}{0.09} & \meanstdstacked{1.56}{0.07} & \meanstdstacked{0.97}{0.02} & \meanstdstacked{9.62}{0.31} & \meanstdstacked{2.10}{0.04} & \meanstdstacked{6.12}{0.07} & \meanstdstacked{3.16}{0.09} & \meanstdstacked{2.30}{0.05} & \meanstdstacked{4.54}{0.12} & \meanstdstacked{6.07}{0.23} & \meanstdstacked{5.96}{0.04} \\
        EMO
        & \meanstdstacked{21.02}{0.15} & \meanstdstacked{1.15}{0.08} & \meanstdstacked{1.07}{0.04} & \meanstdstacked{12.57}{0.10} & \meanstdstacked{1.36}{0.06} & \meanstdstacked{6.23}{0.43} & \meanstdstacked{3.26}{0.36} & \meanstdstacked{1.71}{0.16} & \meanstdstacked{4.76}{0.13} & \meanstdstacked{4.25}{0.35} & \meanstdstacked{5.74}{0.12} \\
        Bhattarai et al.
        & \meanstdstacked{40.93}{0.42} & \meanstdstacked{\tablesecond{5.56}}{0.12} & \meanstdstacked{1.84}{0.05} & \meanstdstacked{\tablesecond{24.55}}{0.26} & \meanstdstacked{\tablesecond{7.78}}{0.29} & \meanstdstacked{\tablesecond{25.06}}{0.20} & \meanstdstacked{\tablesecond{10.14}}{0.15} & \meanstdstacked{\tablesecond{5.43}}{0.20} & \meanstdstacked{\tablesecond{11.21}}{0.14} & \meanstdstacked{\tablesecond{15.31}}{0.39} & \meanstdstacked{\tablesecond{14.78}}{0.06} \\
        TALAS
        & \meanstdstacked{\tablesecond{44.74}}{0.22} & \meanstdstacked{5.12}{0.10} & \meanstdstacked{\tablesecond{2.45}}{0.07} & \meanstdstacked{22.79}{0.24} & \meanstdstacked{4.74}{0.06} & \meanstdstacked{24.05}{0.23} & \meanstdstacked{9.92}{0.12} & \meanstdstacked{3.87}{0.07} & \meanstdstacked{10.64}{0.08} & \meanstdstacked{14.88}{0.09} & \meanstdstacked{14.32}{0.01} \\
        \midrule
        \tablebest{ORBIT-KD}
        & \meanstdstacked{\tablebest{45.13}}{0.13} & \meanstdstacked{\tablebest{8.08}}{0.09} & \meanstdstacked{\tablebest{3.76}}{0.11} & \meanstdstacked{\tablebest{27.69}}{0.52} & \meanstdstacked{\tablebest{9.13}}{0.09} & \meanstdstacked{\tablebest{31.36}}{0.07} & \meanstdstacked{\tablebest{14.20}}{0.06} & \meanstdstacked{\tablebest{6.39}}{0.29} & \meanstdstacked{\tablebest{14.45}}{0.18} & \meanstdstacked{\tablebest{17.33}}{0.43} & \meanstdstacked{\tablebest{17.75}}{0.14} \\
        \bottomrule
    \end{tabular*}
\end{table}

\paragraph{ORBIT-KD is the best distilled student in four of six settings.} It leads with configurations (b) and (c) on both corpora, by $1.48$--$3.30$ points over the next method, outperforms \citet{bhattarai2025knowledge} in all six settings ($+1.48$ to $+4.55$ points), and is first or second in every setting. TALAS leads with the BERT-base student of configuration (a), by $1.70$ points on the 15K corpus and $1.40$ on the 100K corpus. All distilled students remain far below the teacher, as expected without query--document pairs in the distillation corpora, so the comparison is between objectives rather than against the teacher.

\subsection{Training Efficiency}
\label{sec:appendix-efficiency}

\paragraph{Implementation Details.} All timings use one NVIDIA H200 GPU per run. Table~\ref{tab:training-efficiency-full} reports the optimization loop of the 15K runs with batch size 128: step time without the first ten warm-up steps, throughput and minutes over the same steps, and peak allocated memory. It excludes teacher caching, loading, refreshes, checkpointing, and evaluation. Table~\ref{tab:end-to-end-efficiency} instead times each job end to end on both corpora, from model loading to the end of the final evaluation.

\begin{table}[!htbp]
    \caption{Optimization-loop cost per run on the 15K corpus. Best values are bold.}
    \label{tab:training-efficiency-full}
    \tablebody
    \begin{tabular*}{\linewidth}{@{\extracolsep{\fill}}lccccc@{}}
        \toprule
        Method & Overall $\uparrow$ & ms/step $\downarrow$ & samples/s $\uparrow$
        & Minutes $\downarrow$ & Peak GiB $\downarrow$ \\
        \midrule
        \multicolumn{6}{@{}c}{\textit{(a) Qwen3-Embedding-4B $\rightarrow$ BERT-base (109M)}} \\
        \midrule
        RKD & \meanstd{73.52}{0.06} & \meanstd{119.7}{18.3} & \meanstd{1081.0}{179.8} & \meanstd{1.20}{0.18} & \meanstd{1.72}{0.00} \\
        Jasper & \meanstd{71.95}{0.06} & \meanstd{130.7}{8.1} & \meanstd{975.9}{58.8} & \meanstd{1.27}{0.08} & \meanstd{1.78}{0.01} \\
        CDM & \meanstd{71.12}{0.18} & \meanstd{340.4}{13.6} & \meanstd{374.2}{15.3} & \meanstd{3.38}{0.12} & \meanstd{9.31}{0.01} \\
        DSKD & \meanstd{71.14}{0.10} & \meanstd{290.9}{9.0} & \meanstd{437.7}{13.3} & \meanstd{2.88}{0.09} & \meanstd{9.45}{0.00} \\
        EMO & \meanstd{69.17}{0.24} & \meanstd{721.1}{12.9} & \meanstd{176.5}{3.1} & \meanstd{7.02}{0.12} & \meanstd{9.30}{0.00} \\
        TALAS & \meanstd{77.29}{0.04} & \meanstd{329.0}{12.5} & \meanstd{387.1}{15.0} & \meanstd{3.23}{0.11} & \meanstd{1.43}{0.00} \\
        TALAS (AdamW) & \meanstd{77.35}{0.05} & \meanstd{165.2}{7.9} & \meanstd{388.2}{14.2} & \meanstd{1.62}{0.18} & \meanstd{\tablebest{1.26}}{0.00} \\
        \midrule
        \tablebest{ORBIT-KD} & \meanstd{\tablebest{77.67}}{0.03} & \meanstd{\tablebest{83.4}}{3.8} & \meanstd{\tablebest{1527.2}}{70.8} & \meanstd{\tablebest{0.84}}{0.04} & \meanstd{1.72}{0.00} \\
        \midrule
        \multicolumn{6}{@{}c}{\textit{(b) BGE-M3 $\rightarrow$ MiniLMv2-H768 (66M)}} \\
        \midrule
        RKD & \meanstd{73.66}{0.04} & \meanstd{77.5}{8.8} & \meanstd{1656.4}{201.2} & \meanstd{0.79}{0.09} & \meanstd{1.07}{0.00} \\
        Jasper & \meanstd{71.13}{0.11} & \meanstd{152.8}{30.8} & \meanstd{859.1}{195.6} & \meanstd{1.49}{0.30} & \meanstd{1.09}{0.00} \\
        CDM & \meanstd{70.77}{0.02} & \meanstd{127.5}{13.8} & \meanstd{1006.4}{115.8} & \meanstd{1.30}{0.12} & \meanstd{2.15}{0.01} \\
        DSKD & \meanstd{70.83}{0.11} & \meanstd{115.0}{21.9} & \meanstd{1137.2}{241.0} & \meanstd{1.14}{0.20} & \meanstd{2.22}{0.01} \\
        EMO & \meanstd{69.59}{0.12} & \meanstd{394.6}{33.4} & \meanstd{324.0}{28.3} & \meanstd{3.87}{0.35} & \meanstd{2.15}{0.01} \\
        TALAS & \meanstd{75.55}{0.06} & \meanstd{184.4}{4.6} & \meanstd{690.2}{17.3} & \meanstd{1.82}{0.03} & \meanstd{0.85}{0.00} \\
        TALAS (AdamW) & \meanstd{75.66}{0.05} & \meanstd{93.3}{6.1} & \meanstd{691.7}{18.4} & \meanstd{0.91}{0.03} & \meanstd{\tablebest{0.65}}{0.00} \\
        \midrule
        \tablebest{ORBIT-KD} & \meanstd{\tablebest{76.03}}{0.11} & \meanstd{\tablebest{56.5}}{7.7} & \meanstd{\tablebest{2281.6}}{310.0} & \meanstd{\tablebest{0.57}}{0.07} & \meanstd{1.07}{0.00} \\
        \midrule
        \multicolumn{6}{@{}c}{\textit{(c) Qwen3-Embedding-0.6B $\rightarrow$ MiniLMv2-H384 (22M)}} \\
        \midrule
        RKD & \meanstd{71.44}{0.10} & \meanstd{64.8}{13.7} & \meanstd{2012.3}{488.6} & \meanstd{0.68}{0.14} & \meanstd{0.41}{0.00} \\
        Jasper & \meanstd{68.57}{0.10} & \meanstd{150.7}{15.3} & \meanstd{850.0}{81.5} & \meanstd{1.47}{0.13} & \meanstd{0.42}{0.00} \\
        CDM & \meanstd{68.69}{0.27} & \meanstd{161.8}{21.6} & \meanstd{796.3}{113.1} & \meanstd{1.65}{0.20} & \meanstd{1.53}{0.00} \\
        DSKD & \meanstd{68.59}{0.04} & \meanstd{175.4}{8.2} & \meanstd{726.4}{33.5} & \meanstd{1.78}{0.06} & \meanstd{1.56}{0.00} \\
        EMO & \meanstd{67.62}{0.02} & \meanstd{499.3}{1.4} & \meanstd{254.8}{0.7} & \meanstd{4.90}{0.01} & \meanstd{1.53}{0.00} \\
        TALAS & \meanstd{73.20}{0.06} & \meanstd{169.8}{15.4} & \meanstd{753.7}{71.4} & \meanstd{1.69}{0.14} & \meanstd{0.34}{0.00} \\
        TALAS (AdamW) & \meanstd{73.23}{0.04} & \meanstd{87.0}{4.7} & \meanstd{750.4}{73.6} & \meanstd{0.84}{0.06} & \meanstd{\tablebest{0.27}}{0.00} \\
        \midrule
        \tablebest{ORBIT-KD} & \meanstd{\tablebest{74.86}}{0.06} & \meanstd{\tablebest{62.9}}{3.1} & \meanstd{\tablebest{2025.2}}{98.3} & \meanstd{\tablebest{0.64}}{0.04} & \meanstd{0.41}{0.00} \\
        \bottomrule
    \end{tabular*}
\end{table}

\begin{table}[!htbp]
    \caption{End-to-end time per job (seconds), mean over three seeds. The shared teacher cache is listed separately and not added to the totals. Best values are bold; the last row gives ORBIT-KD's speedup.}
    \label{tab:end-to-end-efficiency}
    \tablebody
    \setlength{\tabcolsep}{4pt}
    \begin{tabular*}{\linewidth}{@{\extracolsep{\fill}}lcccccc@{}}
        \toprule
        & \multicolumn{3}{c}{15K corpus} & \multicolumn{3}{c}{100K corpus} \\
        \cmidrule(lr){2-4}\cmidrule(lr){5-7}
        Phase & (a) 109M & (b) 66M & (c) 22M & (a) 109M & (b) 66M & (c) 22M \\
        \midrule
        Teacher cache (shared, built once) & 14 & 4 & 9 & 99 & 25 & 45 \\
        \midrule
        \multicolumn{7}{@{}l}{\textit{ORBIT-KD}} \\
        \quad PCA + Procrustes fit & 7.6 & 4.2 & 2.4 & 18.2 & 6.9 & 4.9 \\
        \quad Coordinate refreshes (4) & 19.0 & 15.3 & 8.3 & 29.2 & 21.2 & 13.4 \\
        \quad Optimization (5 epochs) & 25.9 & 22.8 & 19.7 & 212.3 & 145.3 & 147.3 \\
        \quad Final evaluation & 12.6 & 12.8 & 10.3 & 13.7 & 11.8 & 9.7 \\
        \quad Other (loading, checkpoint, logging) & 1.8 & 1.7 & 0.8 & 3.7 & 2.2 & 1.6 \\
        \quad Total & \tablebest{66.9} & 56.8 & \tablebest{41.5} & \tablebest{277.1} & \tablebest{187.4} & \tablebest{176.9} \\
        \midrule
        \multicolumn{7}{@{}l}{\textit{TALAS, adaptive SAM (as published)}} \\
        \quad Optimization (5 epochs) & 119.3 & 79.0 & 78.2 & 872.5 & 517.2 & 494.7 \\
        \quad Final evaluation & 13.9 & 13.8 & 11.2 & 13.7 & 13.7 & 10.0 \\
        \quad Other (loading, logging) & 1.5 & 1.2 & 0.4 & 2.3 & 1.2 & 0.6 \\
        \quad Total & 134.7 & 94.0 & 89.8 & 888.5 & 532.1 & 505.3 \\
        \midrule
        \multicolumn{7}{@{}l}{\textit{TALAS, AdamW}} \\
        \quad Optimization (5 epochs) & 52.2 & 36.4 & 31.7 & 436.7 & 258.7 & 250.9 \\
        \quad Final evaluation & 13.8 & 13.5 & 9.6 & 13.4 & 13.5 & 11.5 \\
        \quad Other (loading, logging) & 1.7 & 1.2 & 0.3 & 2.5 & 1.3 & 0.7 \\
        \quad Total & 67.7 & \tablebest{51.1} & 41.6 & 452.6 & 273.5 & 263.1 \\
        \midrule
        Speedup vs.\ TALAS (SAM / AdamW) & 2.0 / 1.01 & 1.7 / 0.90 & 2.2 / 1.00 & 3.2 / 1.6 & 2.8 / 1.5 & 2.9 / 1.5 \\
        \bottomrule
    \end{tabular*}
\end{table}

\end{document}